%% file: main.tex
\pdfoutput=1
\PassOptionsToPackage{table,dvipsnames}{xcolor}
\PassOptionsToPackage{capitalize}{cleveref}
\PassOptionsToPackage{headheight=13.5mm,headsep=3mm}{geometry}   %
\documentclass[11pt]{cosmos_preprint}

\usepackage{xspace}
\usepackage[shortlabels,inline]{enumitem}
\setlist[itemize]{noitemsep,leftmargin=*,topsep=0em}
\setlist[enumerate]{noitemsep,leftmargin=*,topsep=0em}
\AtBeginEnvironment{tabular}{\renewcommand{\textbf}[1]{{\bfseries #1}}}
\AtBeginEnvironment{tabular*}{\renewcommand{\textbf}[1]{{\bfseries #1}}}
\makeatletter
\DeclareRobustCommand\onedot{\futurelet\@let@token\@onedot}
\def\@onedot{\ifx\@let@token.\else.\null\fi\xspace}
\def\eg{\emph{e.g}\onedot}
\makeatother
\definecolor{headink}{HTML}{002147}   %
\usepackage{needspace}
\usepackage{wrapfig}   %
\pretocmd{\section}{\ifnum\value{section}>0 \needspace{6\baselineskip}\fi}{}{\PackageWarning{main}{could not patch section}}
\pretocmd{\subsection}{\needspace{5\baselineskip}}{}{\PackageWarning{main}{could not patch subsection}}

\usepackage{url}
\usepackage{xurl}
\usepackage{booktabs}
\usepackage{multirow}
\usepackage{longtable}  %
\usepackage{siunitx}   %
\usepackage{placeins}

\newif\ifshownotes
\shownotestrue
\ifshownotes\newcommand{\kevin}[1]{\textcolor{blue}{#1}}\else\newcommand{\kevin}[1]{\ignorespaces}\fi

\usepackage{graphicx}
\usepackage{tikz}
\usetikzlibrary{arrows.meta,positioning,calc}
\usepackage{pifont}
\usepackage{fontawesome5}
\usepackage{twemojis}   %
\usepackage{colortbl}
\usepackage{dblfloatfix}
\usepackage{amsmath}
\usepackage{amssymb}
\usepackage{listings}  %
\tcbuselibrary{listings,breakable,skins}

\lstdefinestyle{prompt}{basicstyle=\ttfamily\scriptsize,
  columns=fullflexible, keepspaces=true, breaklines=true,
  breakatwhitespace=true, escapechar=`, aboveskip=0pt, belowskip=0pt,
  upquote=true,
  literate={—}{{\rmfamily\textemdash}}1 {■}{{$\blacksquare$}}1
    {→}{{$\rightarrow$}}1 {°}{{\textdegree}}1}
\newtcblisting[auto counter]{promptbox}[2][]{%
  listing only, listing options={style=prompt}, breakable, enhanced,
  colback=black!5, colframe=white!40!black, coltitle=white,
  fonttitle=\small\bfseries, halign title=flush left, left=1mm, right=1mm,
  title={Prompt~\thetcbcounter: #2}, #1}

\makeatletter\renewcommand\NAT@spacechar{~}\makeatother

\input{macros.tex}

\newcommand{\headlogo}[2]{\raisebox{\dimexpr(10mm-#1)/2\relax}{\includegraphics[height=#1]{figures/logos/#2.pdf}}}
\fancypagestyle{firststyle}{%
  \fancyhead[R]{}%
  \fancyhead[L]{\makebox[\textwidth][l]{%
    \headlogo{10mm}{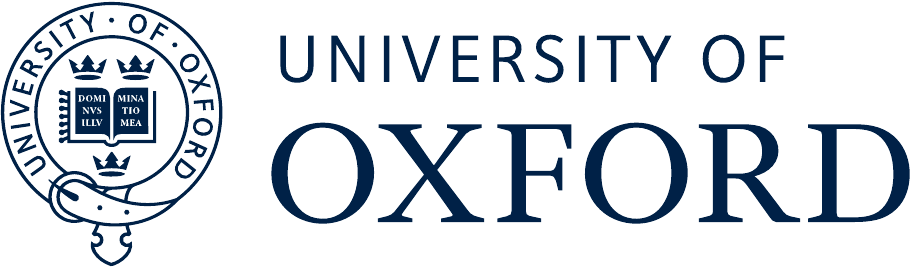}\hfill\headlogo{10mm}{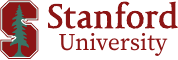}\hfill
    \headlogo{8mm}{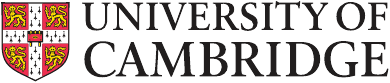}\hfill\headlogo{8mm}{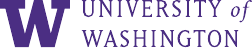}}}%
}

\title{\raisebox{-0.42\height}{\includegraphics[height=2.5em]{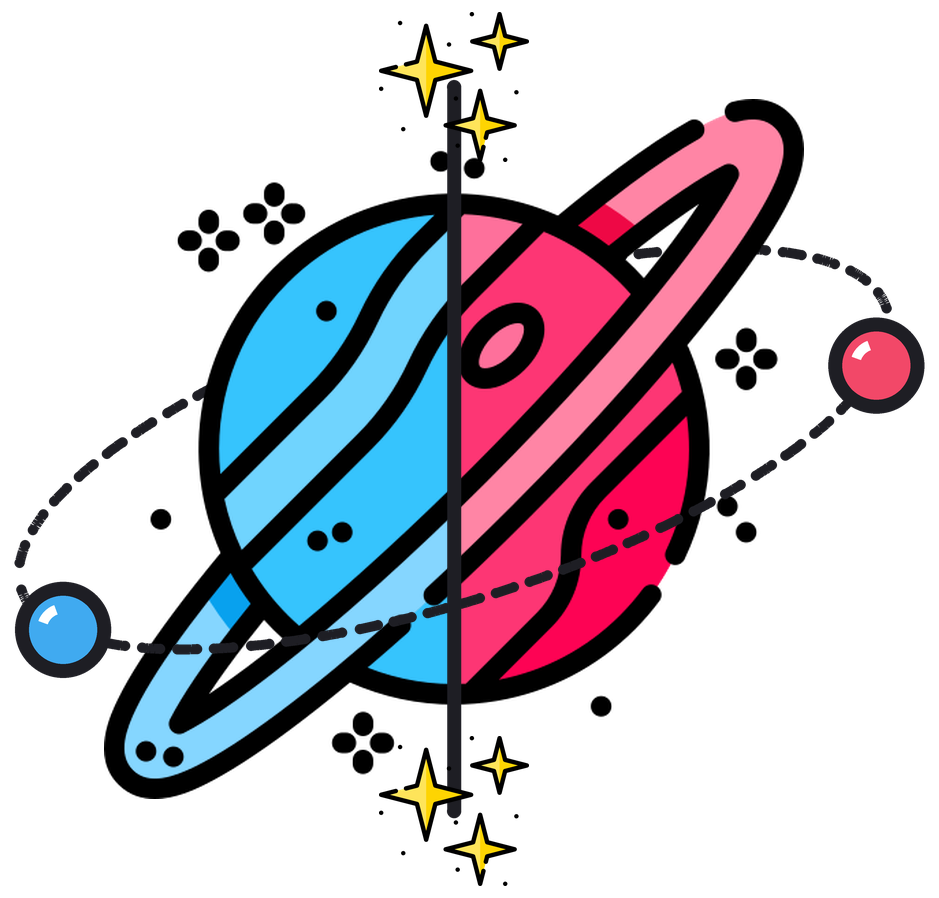}}\hspace{0.5em}%
\raisebox{-3.2pt}[\height][\depth]{\begin{tabular}[c]{@{}c@{}}Can AI Do Visually Grounded Scientific Reasoning\\in Counterfactual Worlds?\end{tabular}}}%
\hypersetup{pdftitle={Can AI Do Visually Grounded Scientific Reasoning in Counterfactual Worlds?}}

\renewcommand\authorlist{%
  \authorformat[1]{Yuhong Shi}\quad\authorformat[2]{Sean Wu}\quad\authorformat[1]{Junchi Yu}\quad\authorformat[3]{Su Liu}\\[2pt]
  \authorformat[1]{Yupeng Chen}\quad\authorformat[4]{Linjie Li}\quad\authorformat[1]{Philip Torr}\quad
  \authorformat[{1,\mbox{\scriptsize\faEnvelope[regular]}}]{Kevin Qinghong Lin}}

\renewcommand\affiliationfont{\fontsize{10.5}{13}\selectfont}%
\definecolor{linkrow}{HTML}{2E5AA8}
\newcommand{\rowlink}[3]{\href{#2}{#1\,\,{\color{linkrow}#3}}}
\renewcommand\contributionlist{{\fontsize{10.5}{13}\selectfont\sffamily
  \rowlink{\raisebox{-0.2em}{\twemoji[height=1.15em]{globe with meridians}}}{\websiteurl}{Project Page}\hspace{2.8em}%
  \rowlink{\faGithub}{\codeurl}{Code}\hspace{2.8em}%
  \rowlink{\raisebox{-0.17em}{\includegraphics[height=1.1em]{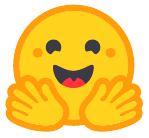}}}{\dataseturl}{Datasets}}}
\renewcommand\affiliationlist{\makebox[0pt][c]{%
  \affiliationformat[1]{University of Oxford}\quad\affiliationformat[2]{Stanford University}\quad
  \affiliationformat[3]{University of Cambridge}\quad\affiliationformat[4]{University of Washington}}}

\abstract{%
Most scientific discoveries begin with abduction---identifying an anomaly and then formulating a hypothesis to explain it.
Humans observe such anomalies most naturally through vision, as when 
the positron was discovered in a cloud-chamber photograph. 
However, testing whether vision-language models (VLMs) can reason in this way poses two obstacles: familiar phenomena can be explained from \textbf{memorized} knowledge, and arbitrary visual anomalies are not scientifically \textbf{explainable}.
Motivated by this, we introduce the \textbf{\sysnamefull{} (\sysname{})}, a testbed for visually grounded scientific reasoning with \prov{4,923} questions on \prov{1,641} real and counterfactual images across five natural sciences. 
\sysname{} is built by ``\lawmod{}'': 
first modifying a scientific law (e.g., letting the refractive index of water increase with wavelength), then inferring how the modified law would manifest in real-world images (a rainbow whose colors appear in reverse order), 
making the resulting anomalies explainable yet impossible to resolve through memorization alone. 
To fully diagnose VLMs' capabilities, we ask three separate questions about every image: \textup{``\qVD{}''} (whether the scene obeys real-world laws), \textup{``\qLA{}''} (which law has changed), and \textup{``\qFI{}''} (what form it has taken). Across nineteen VLMs, we find that 
(i) scientific reasoning in counterfactual worlds is substantially {harder} than in the real world, 
(ii) VLMs' scientific reasoning is {biased} toward real-world priors: most of their wrong answers on counterfactual images give the real-world answer, and 
(iii) VLMs struggle to recognize and accept anomalies in images.
{The main bottleneck lies in grounding scientific reasoning in visual perception.}
}

\checkdata[{\faEnvelope[regular]}\ Correspondence]{\email{kevin.qh.lin@gmail.com}}

\usepackage{XCharter}
\usepackage[xcharter]{newtxmath}
\renewcommand{\sectionfont}{\fontsize{13.2}{15}\selectfont}
\renewcommand{\subsectionfont}{\fontsize{12.1}{14}\selectfont}
\renewcommand{\bffont}{\fontsize{9.7}{11}\selectfont}
\titleformat*{\paragraph}{\bffont\sffamily\bfseries}

\begin{document}

\maketitle

\begin{figure}[!h]
\centering
\includegraphics[width=\textwidth]{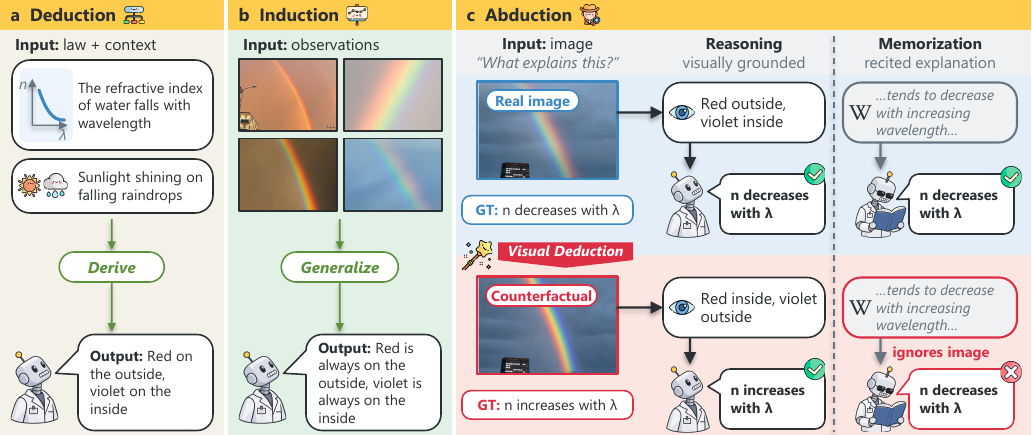}
\caption{\textbf{\sysname{} disentangles scientific reasoning from memorization.} An illustration of three representative forms of scientific reasoning (deduction, induction, and abduction) on one rainbow, whose colors are ordered by wavelength. We test VLMs by asking them to explain what an image shows. On the real image, memorization and reasoning from the image give the same answer. To avoid this, our ``\lawmod{}'' constructs the counterfactual image by reversing the color order, as if the refractive index of water increased with wavelength, so that memorization fails and only reasoning from the image succeeds. GT denotes the ground-truth law that each image depicts.}
\label{fig:reasoning}
\end{figure}

\input{sections/intro.tex}

\input{sections/related-table.tex}
\input{sections/related.tex}
\input{sections/method.tex}
\input{sections/experiments.tex}
\ifarxiv\input{sections/acknowledgment}\fi
    
\FloatBarrier

\section*{LLM Usage Statement}
We employ Large Language Models (LLMs) and an AIGC model in our method. We also use LLMs for minor linguistic refinement during manuscript preparation, such as correcting grammatical errors, and to generate code under careful human review.

{
\small
\bibliographystyle{ieeenat_fullname_citeorder}
\bibliography{references}
}

\clearpage
\input{sections/appendix/appendix.tex}

\end{document}

%% file: macros.tex
\newif\ifdraft
\drafttrue                      %
\newif\ifarxiv
\arxivtrue                      %

\newcommand{\sysname}{\textsc{COSMOS}}
\newcommand{\sysnamefull}{Counterfactual Scientific Multimodal Space}

\newcommand{\qVD}{Anomaly}
\newcommand{\qLA}{Law}
\newcommand{\qFI}{Form}

\newcommand{\micon}[1]{\makebox[1.1em][c]{\raisebox{-0.17em}{\includegraphics[height=0.95em]{figures/icons/#1.pdf}}}\hspace{0.3em}}

\ifdraft
  \newcommand{\prov}[1]{#1}
  \newcommand{\tent}[1]{\textcolor{orange}{#1}}
  \newcommand{\todo}[1]{\textcolor{red}{\textsf{\footnotesize[TODO: #1]}}}
\else
  \newcommand{\prov}[1]{#1}
  \newcommand{\tent}[1]{\PackageError{macros}{Unresolved \string\tent\space in camera-ready}{}}
  \newcommand{\todo}[1]{\PackageError{macros}{Unresolved \string\todo\space in camera-ready}{}}
\fi

\newcommand{\websiteurl}{https://cosmos-sci.github.io}
\newcommand{\codeurl}{https://github.com/Silasshi/COSMOS}
\newcommand{\dataseturl}{https://huggingface.co/datasets/Yuhongshi/COSMOS}

\definecolor{svwInk}{HTML}{292F33}     %
\definecolor{svwInkTwo}{HTML}{66757F}  %
\definecolor{svwReal}{HTML}{3B88C3}    %
\definecolor{svwCf}{HTML}{DD2E44}      %
\definecolor{svwGood}{HTML}{5C913B}    %
\definecolor{svwTagTint}{HTML}{FFF5DB} %

\newif\ifshowrev
\showrevfalse                   %
\definecolor{revNew}{HTML}{7B2FBE}
\ifshowrev
  
  \newcommand{\revold}[1]{\textcolor{svwInkTwo}{[\emph{old:} #1]}}
  \newcommand{\linjie}[1]{\textcolor{revNew}{[linjie: #1]}}
  \newcommand{\linjieref}[1]{\textcolor{revNew}{[linjie: \faFlask\ \textbf{#1}]}}
  \newcommand{\linjiecard}[3]{\begin{figure*}[tp]\begin{tcolorbox}[enhanced,colframe=revNew,colback=revNew!5,coltext=revNew,boxrule=0.8pt,arc=2pt,left=5pt,right=5pt,top=3pt,bottom=3pt,fonttitle=\bfseries\small,colbacktitle=revNew,title={[linjie] \faFlask\ Suggested experiments: reasoning failure vs.\ visual hallucination}]\footnotesize #1\par\smallskip\begin{minipage}[t]{0.485\linewidth}#2\end{minipage}\hfill\begin{minipage}[t]{0.485\linewidth}#3\end{minipage}\end{tcolorbox}\end{figure*}}
\else
  
  \newcommand{\revold}[1]{}
  \newcommand{\linjie}[1]{}
  \newcommand{\linjieref}[1]{}
  \newcommand{\linjiecard}[3]{}
\fi

\newif\ifshowapprefs
\showapprefsfalse              %

\newcommand{\appref}[1]{\ifshowapprefs#1\fi}
\newcommand{\cmark}{{\color{svwGood}\ding{51}}}
\newcommand{\xmark}{{\color{svwInkTwo}\ding{55}}}

\makeatletter
\newcommand{\tabcite}[1]{{\@fileswfalse\citep{#1}}}
\makeatother

\newcommand{\lawmod}{Visual Deduction}

%% file: sections/intro.tex
\section{Introduction}
\label{sec:intro}

From Newtonian mechanics to Darwinian evolution, scientific discoveries have guided humankind through the mists of the unknown. Such discoveries are underpinned by scientific reasoning, which encompasses three paradigmatic forms~\citep{peirce1878,douven2025sep,zheng2025logidynamics} (Figure~\ref{fig:reasoning}). \emph{(a) Deduction} starts from a law and derives the observation that it predicts: since water's refractive index decreases with wavelength, red lies outermost in a rainbow. \emph{(b) Induction} starts from many observations and generalizes them into a law, concluding from many rainbows that red always lies outermost. \emph{(c) Abduction} reasons backward from a single observation to a hypothesis that would explain it~\citep{peirce1934}, inferring from a rainbow whose outermost band is red that water's refractive index decreases with wavelength. 
Abduction holds a distinctive place in discovery~\citep{hanson1958,hanson1960,zahavy2026}, which begins with an anomaly that known laws cannot explain.

Humans become aware of such anomalies most naturally through vision: In 1932, while examining a cloud-chamber photograph, Carl Anderson found an anomalous track for which physicists had no explanation. Drawing on his experience and background knowledge, he concluded that it belonged to a new particle: the positron, the first antimatter particle ever discovered. Testing whether a model can reason abductively in this way therefore requires suitable testbeds. 
Such testbeds must be natively multimodal, so that a model has to notice the anomaly in the image itself. However, constructing such testbeds is difficult and poses two challenges. 
First, testbeds of known phenomena are susceptible to \textbf{memorization}. Performance on a familiar scene such as the rainbow therefore cannot disentangle reasoning from a memorized explanation (Figure~\ref{fig:reasoning}c, top). Second, the anomaly that a scene poses must be \textbf{scientifically explainable}, meaning that it must follow from a specific modified law. 
An arbitrary violation, such as a rainbow whose colors are scrambled from patch to patch (see Figure~\ref{fig:family}, Wrong column), is readily noticed but follows from no law. No dependence of refraction on wavelength can bend light of one wavelength by different angles within the same bow. Such an anomaly therefore leaves abduction no ground-truth hypothesis to arrive at.\looseness=-1

To address the challenges, we introduce the \textbf{\sysnamefull{}} (\textbf{\sysname{}}), a testbed of scientific reasoning for vision-language models (VLMs). It is built with a method we call ``\emph{\lawmod{}}'', which modifies the form of a scientific law and deduces its consequences step by step until they appear in the image. For the rainbow, letting water's refractive index increase with wavelength makes red light bend more strongly, and the color order of the entire bow is thereby reversed (Figure~\ref{fig:reasoning}c, bottom). 
To diagnose where VLMs fail (\eg, in perception or knowledge), \sysname{} poses three multiple-choice questions on every image: \textbf{(a) Anomaly detection}: \emph{``Is this rainbow consistent with real-world laws?''}; \textbf{(b) Law detection}: \emph{``If not, which law must differ?''}; and \textbf{(c) Form detection}: \emph{``What form does that law take in the world shown?''}\looseness=-1

We evaluate nineteen VLMs on \sysname{} and find that 
it is challenging even for the strongest proprietary models: the best of them, Fable 5.2, answers all three questions correctly on both images of only \prov{55.1\%} of the pairs. And models show great inconsistency across real and counterfactual settings. On a subset of \prov{215} pairs, human participants answer all three questions correctly on both images of \prov{89.3\%} of the pairs and still lead the best model, Fable 5.2, by \prov{5.1} percentage points when the questions come in one conversation.
Analyzing these failures, we find that \textit{the models' reasoning is biased toward ``{real-world priors}''}: when a model errs on a counterfactual image, it most often falls back on the real-world answer. 
The models also \textit{struggle to recognize and accept anomalies in images}: our ablation analysis shows that most wrong answers miss the change, although the models nearly always know how each scene should look in the real world without seeing the image. 
When they misread the image, they mostly read this real-world appearance into it. Even when they see the change, they sometimes explain it away as consistent with the real law. 
Occasionally, they conclude that the law works differently in the scene, yet their answer does not follow. 
The difficulty lies in grounding scientific reasoning in visual perception: replacing the image with a textual description allows these models to recognize most anomalies. 
Even with text, however, they identify the form of the law less often on counterfactual descriptions than on real ones.\looseness=-1

%% file: sections/related-table.tex
\definecolor{domkphys}{HTML}{3949AB}
\definecolor{domkchem}{HTML}{00897B}
\definecolor{domkbio}{HTML}{827717}
\definecolor{domkearth}{HTML}{6D4C41}
\definecolor{domkastro}{HTML}{7E57C2}
\definecolor{domkcs}{HTML}{C58A00}
\definecolor{domkmath}{HTML}{66757F}
\newcommand{\kphys}{\textcolor{domkphys}{\faAtom}}
\newcommand{\kchem}{\textcolor{domkchem}{\faFlask}}
\newcommand{\kbio}{\textcolor{domkbio}{\faDna}}
\newcommand{\kearth}{\textcolor{domkearth}{\faGlobeAmericas}}
\DeclareRobustCommand{\kastro}{\tikz[baseline=0.10em,x=1em,y=1em,color=domkastro]{%
  \begin{scope}[rotate around={28:(0.52,0.62)}]
    \fill (0.02,0.52) -- (0.02,0.70) -- (0.92,0.76) -- (0.92,0.46) -- cycle;
    \fill (0.92,0.42) rectangle (1.02,0.80);
    \fill (-0.06,0.55) rectangle (0.02,0.67);
  \end{scope}
  \draw[line width=0.09em,line cap=round] (0.50,0.52) -- (0.26,-0.06);
  \draw[line width=0.09em,line cap=round] (0.50,0.52) -- (0.74,-0.06);
  \draw[line width=0.09em,line cap=round] (0.50,0.52) -- (0.50,-0.06);
}}
\newcommand{\kcs}{\textcolor{domkcs}{\faLightbulb}}
\newcommand{\kmath}{\textcolor{domkmath}{\scalebox{1.2}{\boldmath$\Sigma$}}}

\begin{table*}[!t]
  \centering
  \caption{\textbf{Comparison of \sysname{} with benchmarks for scientific reasoning (top) and multimodal perception (bottom).} \emph{Domain}: what the answer rests on (\kphys{} physics, \kchem{} chemistry, \kbio{} biology, \kearth{} earth science, \kastro{} astronomy, \kcs{} common sense, or \kmath{} mathematics). \emph{Reasoning}: the kind of reasoning the questions require (Ded.\ deduction, Ind.\ induction, Abd.\ abduction). \emph{\textbf{Counterfactual}}: whether a real law or rule is changed (not a changed fact or a single violating event). \emph{Modality}: the input the models reason from; \emph{Real}, \emph{Synthetic}: whether images or videos are camera-captured, or generated or rendered. \emph{\textbf{Evaluation}}: whether the questions ask if a scene contains an anomaly, without naming or locating it (Anomaly), which law or rule it violates (Law), and what form that law or rule takes (Form). Only \sysname{} changes a law in camera-captured images and asks all three questions.}
  \label{tab:related}
  \footnotesize
  \setlength{\tabcolsep}{2.4pt}
  \renewcommand{\arraystretch}{1.15}%
  \begin{tabular}{@{}l r c c c c c c c c c@{}}
    \toprule
    \multirow{2}{*}{Benchmark} & \multicolumn{1}{c}{\multirow{2}{*}{Size}} & \multirow{2}{*}{Domain} & \multirow{2}{*}{Reasoning}
      & \multirow{2}{*}{{\renewcommand{\arraystretch}{0.95}\begin{tabular}[c]{@{}c@{}}\textbf{Counter-}\\\textbf{factual}\end{tabular}}}
      & \multirow{2}{*}{Modality} & \multirow{2}{*}{Real} & \multirow{2}{*}{Synthetic} & \multicolumn{3}{c@{}}{\textbf{Evaluation}} \\
    \cmidrule(l){9-11}
    & & & & & & & & Anomaly & Law & Form \\
    \midrule
    \multicolumn{11}{@{}l}{\textcolor{svwInkTwo}{\textit{Scientific reasoning}}} \\
    GPQA~\tabcite{gpqa} & 448 & \kphys\,\kchem\,\kbio\,\kastro & Ded. & \xmark & Text & \xmark & \xmark & \xmark & \xmark & \xmark \\
    CF-World~\tabcite{cfworld} & 3,276 & \kphys\,\kchem\,\kbio\,\kastro & Ded. & \cmark & Text & \xmark & \xmark & \xmark & \xmark & \xmark \\
    NewtonBench~\tabcite{newtonbench} & 324 & \kphys & Ind. & \cmark & Text & \xmark & \xmark & \xmark & \xmark & \cmark \\
    MolQuest~\tabcite{molquest} & 530 & \kchem & Abd. & \xmark & Text & \xmark & \xmark & \xmark & \xmark & \xmark \\
    SciR~\tabcite{scir} & 1,200 & \kmath & Ded. \& Ind. \& Abd. & \xmark & Text & \xmark & \xmark & \xmark & \xmark & \xmark \\
    Elenchos~\tabcite{elenchos} & 28 & \kmath & Abd. & \cmark & Text & \xmark & \xmark & \cmark & \cmark & \cmark \\
    \midrule
    \multicolumn{11}{@{}l}{\textcolor{svwInkTwo}{\textit{Multimodal perception}}} \\
    InPhyRe~\tabcite{inphyre} & 20,000 & \kphys & Ind. & \cmark & Video & \xmark & \cmark & \xmark & \xmark & \xmark \\
    PhysVista~\tabcite{physvista} & 2,060 & \kphys & Ded. & \xmark & Video & \cmark & \cmark & \cmark & \cmark & \xmark \\
    IPV-Bench~\tabcite{impossiblevideos} & 902 & \kphys\,\kbio\,\kearth\,\kcs & Ded. & \xmark & Video & \cmark & \cmark & \xmark & \xmark & \xmark \\
    WHOOPS!~\tabcite{whoops} & 500 & \kcs & Ded. & \xmark & Image & \xmark & \cmark & \cmark & \cmark & \xmark \\
    NL-Eye~\tabcite{nleye} & 350 & \kcs & Abd. & \xmark & Image & \xmark & \cmark & \xmark & \xmark & \xmark \\
    CAVE~\tabcite{cave} & 361 & \kcs & Abd. & \xmark & Image & \cmark & \xmark & \cmark & \cmark & \xmark \\
    \specialrule{\lightrulewidth}{\aboverulesep}{0pt}
    \rowcolor{svwTagTint}
    \rule[-4.32pt]{0pt}{13.92pt}\textbf{\sysname{} (ours)} & 4,923 & \kphys\,\kchem\,\kbio\,\kearth\,\kastro & {Abd.} & \cmark & {Image} & \cmark & \cmark & \cmark & \cmark & \cmark \\
    \specialrule{\heavyrulewidth}{0pt}{\belowbottomsep}
  \end{tabular}
\end{table*}

%% file: sections/related.tex
\section{Related Work}
\label{sec:related}

\paragraph{Scientific Reasoning.}
Benchmarks for scientific reasoning span all three forms (Table~\ref{tab:related}). Some test \textbf{(i) deduction} from established science~\citep{gpqa,scibench,phyx} or from rules modified in the problem~\citep{cfworld}, as in counterfactual tasks for general reasoning~\citep{reasoningreciting} and in world models that predict what an alternative action would have produced~\citep{balestriero2026cwm}. Others test the \textbf{(ii) induction} of laws from measurements~\citep{llmsrbench,scilaws,madphysics,newtonbench} or from synthetic videos~\citep{inphyre}, including laws modified in simulated environments~\citep{scigame,longchang}. Among them, NewtonBench~\citep{newtonbench} hides a modified law in a simulator that a model probes by repeated measurement. Benchmarks for \textbf{(iii) abduction} give a model the material to explain, such as spectra~\citep{molquest,molpuzzle} or tables of simulated concentrations~\citep{scir}, and those for hypothesis generation supply examples, data or the literature~\citep{hypobench,mechhypobench,moosechem,researchbench}. Elenchos~\citep{elenchos} asks whether a formal system has been altered and by which cataloged modifications. 
\sysname{} draws on all three forms. Its items are built by deduction, as \lawmod{} derives the appearance of a scene from a modified law, and its questions test models on abduction, as a model must infer the modified law and its form from a single image. It also resists memorization, since a model cannot answer by induction from what the real law has always produced.\looseness=-1

\paragraph{Multimodal Perception.}
Multimodal benchmarks ask VLMs to read a scene from visual observations, including its physical and causal relations~\citep{chow2025physbench,causalvqa}. However, many of their questions can be answered without perception~\citep{mmstar,naturalbench,cambrian1}. Even with the image in view, VLMs often answer from their priors rather than from what it shows~\citep{vlmbias,lee2025vlind,hallusionbench}. Benchmarks for \textbf{visual anomalies} ask whether a scene in an image or video is possible or plausible, judged against physical laws~\citep{intphys2,phydetex,shadowbench} or commonsense~\citep{whoops,cave}. Some further ask which principle an anomaly violates~\citep{whoops,physvista,cave}, or what makes an event impossible~\citep{impossiblevideos}. Benchmarks for \textbf{visual reasoning} go further and ask a model to select the most plausible commonsense hypothesis about a scene~\citep{sherlock,nleye} or to explain how an anomaly arose~\citep{cave}. \sysname{} connects and grounds both in science: its \qVD{} question is visual detection, whether an image departs from established science, and its \qLA{} and \qFI{} questions are visual reasoning, which law has changed and into what form. These questions facilitate a rigorous evaluation of VLMs' ability in visually grounded scientific reasoning.\looseness=-1

%% file: sections/method.tex
\section{\sysname{}}
\label{sec:method}

\subsection{Problem Formulations}
Let $\pi$ denote the evaluated VLM. Each sample in \sysname{} consists of an image ${I}$ of a scene (a particular instance of a natural phenomenon), a context ${C}$ that states the conditions of the scene that the image does not show, and a question ${Q}$. 
The model should return an answer ${A}$ from the scientific knowledge space:
\begin{equation}
  {A} \leftarrow \pi({I}, {C}, {Q}).
  \label{eq:task}
\end{equation}

\begin{figure}[t]
\centering
\includegraphics[width=\columnwidth]{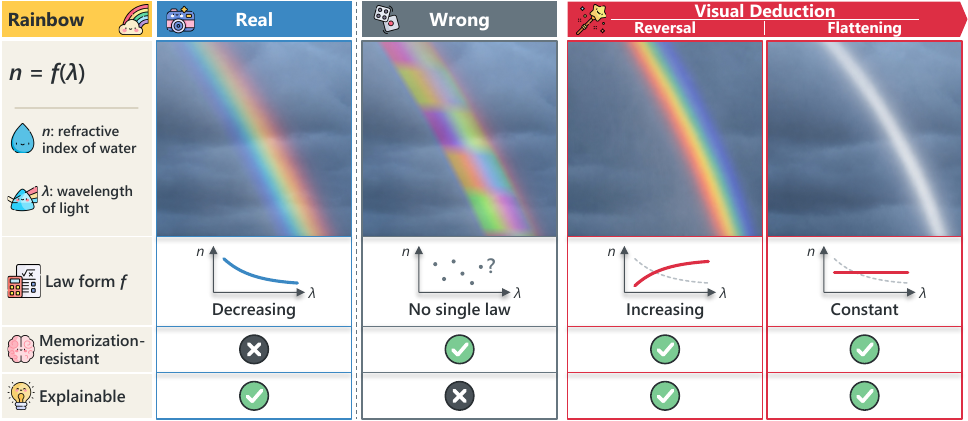}
\caption{\textbf{One phenomenon under \lawmod{}.} The real image and two counterfactual images of a rainbow, beside an arbitrary anomaly (Wrong) that follows from no law. Only the counterfactual images are both memorization-resistant and explainable by a modified law.
}
\label{fig:family}
\end{figure}

A natural phenomenon is usually recognized by its \emph{characteristic feature}, a visible property of the scene such as the band of spectral colors that identifies an arc in the sky as a rainbow. 
The scientific \emph{law} ${L}$ that governs this feature expresses a \emph{dependent variable} $y$ as a function $y = f(x)$ of an \emph{independent variable} $x$ on which the feature depends, and we call $f$ the \emph{form} of the law. 
For the rainbow example, $x$ is the wavelength of light and $y$ the refractive index of water (Figure~\ref{fig:family}). 
We denote the law as it holds in reality by ${L}_{\text{real}}$ and test the model on images governed by ${L}_{\text{cf}}$, the \emph{modified law} in which $f$ is changed into another form. 
We construct items by a \textbf{deduction} process ${D} (\cdot)$, which derives from a law and the context ${C}$
of a scene how the scene should appear and renders that appearance as an image, $I \leftarrow {D}({L}, {C})$.
Deduction thus yields a \emph{real image} $I_{\text{real}} \leftarrow {D}(L_{\text{real}}, {C})$ and a
\emph{counterfactual image} $I_{\text{cf}} \leftarrow {D}(L_{\text{cf}}, {C})$.\looseness=-1

We aim to benchmark VLMs' \textbf{abduction} capabilities---inference from the image back to the law: whether the scene obeys the real laws and, if not,
which law has changed and into what form.
The model can reach its answer by two routes (Figure~\ref{fig:reasoning}c). \emph{Memorization} derives the answer by retrieving memorized knowledge
$\mathcal{M}$ (\eg~the explanation of the phenomenon on Wikipedia) without using $I$, whereas
{reasoning} performs this abduction on what $I$ shows:
\begin{align*}
  \text{\xmark\ \textit{Memorization}:}\quad & ({C}, {Q}) \rightarrow \mathcal{M} \rightarrow L_{\text{real}} \rightarrow {A},\\
  \text{\cmark\ \textit{Abduction}:}\quad & (I_{\text{cf}}, {C}, {Q}) \rightarrow L_{\text{cf}} \rightarrow {A}.
\end{align*}
\textbf{Counterfactual images prevent memorization hacking.} A model that answers correctly on an image of a known phenomenon may merely have memorized the explanation of that phenomenon rather than inferred the answer from the image. On
$I_{\text{real}}$, both routes yield the answer that is correct in reality, which we call the \emph{real-world answer}, so accuracy on $I_{\text{real}}$ cannot disentangle reasoning from memorization. On $I_{\text{cf}}$, visually grounded reasoning gives the correct answer, whereas memorization gives the real-world answer, which is wrong.\looseness=-1

\begin{figure*}[t]
\centering
\includegraphics[width=\textwidth]{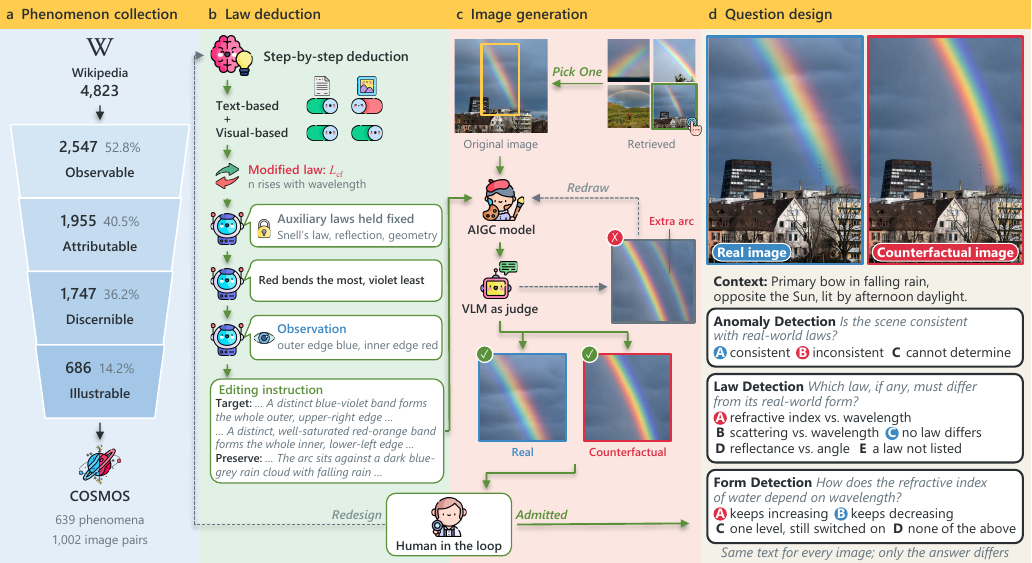}
\caption{\textbf{Illustration of the \sysname{} construction.} \textbf{(a) Phenomenon collection} (\S\ref{sec:curation}): phenomena from Wikipedia are kept only if they are observable, attributable, discernible, and illustrable. \textbf{(b) Law deduction} (\S\ref{sec:curation}): a model modifies the law of each phenomenon and deduces step by step how the scene should appear, once from text alone and once from a retrieved image, and the result is written as an \textbf{editing instruction} only when the two agree. \textbf{(c) Image generation} (\S\ref{sec:curation}): from the original image that a human picks, the \textbf{AIGC model} renders the real and the counterfactual images. The \textit{VLM as judge} has an image redrawn when the image does not show the change as designed or also alters other parts of the image, and the \textit{human in the loop} admits the phenomenon or sends its design back to (b). \textbf{(d) Question design} (\S\ref{sec:questions}): every image of a phenomenon receives the same context and three questions, which differ only in their correct answers.
}
\label{fig:construction}
\end{figure*}

\subsection{\lawmod{}}
\label{sec:modification}
We construct each counterfactual image through \lawmod{} to ensure scientific explainability: it first modifies one law, then derives the visible consequences of the modification step by step, and renders them into an image of a real scene. 
For the rainbow, $L_{\text{real}}$ states that the refractive index of water decreases as the wavelength of light increases, and reversing this relation gives $L_{\text{cf}}$ (Figure~\ref{fig:construction}, panel~b). With auxiliary laws held fixed, red light is now refracted most and violet light least, so red moves to the inner arc and violet to the outer arc. The modification of one law thus becomes a testable color order in the image, so that the anomaly in $I_{\text{cf}}$ can be traced back to this single modification through abduction.\looseness=-1  

Applying the technique at scale raises two challenges. \textbf{First, the answer must be unambiguous.} Ambiguity can arise from three sources: the modified appearance may also occur in reality, another law or another modification of the same law may yield the same appearance, or the edit may change the image beyond the intended modification. Curation guards against each by requiring at least one derived detail that cannot occur in reality, constraining answer options so that only one is correct, and checking every image with a VLM and a human\appref{ (Appendix~\ref{app:modification})}.
\textbf{Second, the answer must be scientifically valid.} Laws rarely stand alone, and making water's refractive index increase with wavelength may require changing deeper laws such as Maxwell's equations. Such changes could yield a wholly different world, so we treat the modification as local and keep every auxiliary law in its real form. We claim only that the characteristic feature and its direct visual consequences follow the modified law, not that the depicted world as a whole is consistent with it.\looseness=-1

\subsection{Benchmark Curation}
\label{sec:curation}
To curate \sysname{}, as shown in Figure~\ref{fig:construction}, we first collect phenomena (a), deduce the appearance of each phenomenon under a modified law (b), and generate images (c), while Section~\ref{sec:metrics} describes how we design the three questions (d).

\paragraph{a.\ Phenomenon collection.}
We collect phenomena from Wikipedia and require each to satisfy three conditions (Figure~\ref{fig:construction}, panel~a\appref{; Appendix~\ref{app:phenomena}}).
\emph{(i) Observable}: the phenomenon can be perceived directly in an image (a rainbow can, a gravitational wave cannot).
\emph{(ii) Attributable}: its characteristic feature depends on a quantity $x$ through a law $y = f(x)$ whose form can be modified, and its Wikipedia page states $x$ explicitly (the color order of a rainbow depends on wavelength through the refractive index of water).
\emph{(iii) Discernible}: modifying the law produces a visible change that cannot occur in reality.
The fourth condition in Figure~\ref{fig:construction}, \emph{illustrable}, is assessed during image generation (c).\looseness=-1

\paragraph{b.\ Law deduction.}
We describe a law only by its \emph{qualitative form}~\citep{forbus1984qualitative,kuipers1986}, which falls into ten types. A real form is turned into another through four kinds of modification (Table~\ref{tab:forms}). For the rainbow, reversal swaps the color order, while flattening leaves an undispersed white arc (Figure~\ref{fig:family}). From the modified law, a model deduces the consequences in two settings: the \emph{text-based} derivation uses textual information alone, and the \emph{visual-based} derivation starts from both the text and an image of the scene (Figure~\ref{fig:construction}, panel~b). Once the two derivations agree on every item of the derived appearance, these items are written into an \emph{editing instruction}, which consists of two parts: the \emph{Target} part states the intended changes, and the \emph{Preserve} part lists what must remain unchanged.\looseness=-1

\paragraph{c.\ Image generation.}
Images of phenomena under modified laws cannot be photographed, so we use an image-editing model, \texttt{gpt-image-2.5} (the \emph{AIGC model}), to modify images at scale according to our editing instructions. Since a text-to-image model cannot reliably reproduce every detail of a scene, we reduce the chance of error by starting from real photographs retrieved from the web, which serve as \emph{original images}. From the retrieved images, a human selects one original image by judging whether it is \emph{illustrable}, namely whether it shows the characteristic feature clearly. Following the editing instruction, the AIGC model generates both the real and the counterfactual image, so that the two carry the same editing artifacts (Section~\ref{sec:cfanalysis}, Counterfactual analysis). A \emph{VLM as judge} compares the generated image with the original image to check that every instruction was executed correctly. A \emph{human in the loop} then reviews all derivations and generated images. Incorrectly drawn images and incorrect derivations are sent back (Figure~\ref{fig:construction}, panel~c).\looseness=-1

\paragraph{Counterfactual analysis.}\phantomsection\label{sec:cfanalysis}
A model might identify the counterfactual image by the traces that editing leaves rather than by its anomaly. For this
reason, the real image is also generated by the same AIGC model, and every image of a phenomenon carries the
same kind of trace. We tested this with SPAI~\citep{spai}, a publicly available detector of AI-generated images,
which distinguished the original images from the real images generated from them (AUC \prov{0.756}) but barely
distinguished real images from counterfactual images (AUC \prov{0.521}\appref{; Figure~\ref{fig:controls}a in Appendix~\ref{app:setup}}). On the original images of \prov{639}
phenomena, the accuracies of Claude Opus 5.5, GPT-6 Luna, and Qwen3.8-27B differed from those on the real images by at most \prov{1.4} percentage points\appref{ (Figure~\ref{fig:controls}b)}, so editing traces barely affect the answers.\looseness=-1

\begin{table*}[t]
\centering
\caption{\textbf{Main results (\%).} Nineteen VLMs on all pairs of \sysname{}. $\text{Acc}_{\text{real}}$ and $\text{Acc}_{\text{cf}}$ are the accuracy of a question on the real and on the counterfactual images, $\text{Acc}_{\text{both}}$ is the share of pairs on which it is answered correctly on both images, and $\text{Acc}_{\text{all}}$ is the share of pairs on which all three questions are answered correctly on both images. $\Delta = \text{Acc}_{\text{real}} - \text{Acc}_{\text{cf}}$: a large $\Delta$ means a model falls back on the real-world answer, and a negative $\Delta$ that it readily calls scenes anomalous. The best model of each column is in bold. }
\label{tab:main}
\footnotesize
\setlength{\tabcolsep}{2pt}
\renewcommand{\arraystretch}{0.9}
\begin{tabular*}{\textwidth}{@{\extracolsep{\fill}}l S[table-format=2.1]S[table-format=2.1]S[table-format=-2.1]S[table-format=2.1]@{\hskip 5pt}S[table-format=2.1]S[table-format=2.1]S[table-format=-2.1]S[table-format=2.1]@{\hskip 5pt}S[table-format=2.1]S[table-format=2.1]S[table-format=2.1]S[table-format=2.1]@{\hskip 5pt}S[table-format=2.1]@{}}
\toprule
\multirow{2}{*}{Model} & \multicolumn{4}{c}{\qVD{}} & \multicolumn{4}{c}{\qLA{}} & \multicolumn{4}{c}{\qFI{}} & {\multirow{2}{*}{$\text{Acc}_{\text{all}}$}} \\
\cmidrule(lr){2-5}\cmidrule(lr){6-9}\cmidrule(lr){10-13}
 & {$\text{Acc}_{\text{real}}$} & {$\text{Acc}_{\text{cf}}$} & {$\Delta$} & {$\text{Acc}_{\text{both}}$} & {$\text{Acc}_{\text{real}}$} & {$\text{Acc}_{\text{cf}}$} & {$\Delta$} & {$\text{Acc}_{\text{both}}$} & {$\text{Acc}_{\text{real}}$} & {$\text{Acc}_{\text{cf}}$} & {$\Delta$} & {$\text{Acc}_{\text{both}}$} &  \\
\midrule
\multicolumn{14}{@{}l}{\textit{Proprietary models}} \\
\micon{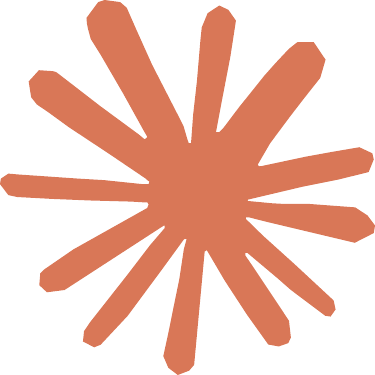}Claude Fable 5.2 & \bfseries 92.0 & 80.5 & 11.5 & \bfseries 73.3 & 90.5 & 81.0 & 9.5 & \bfseries 72.2 & 90.9 & 73.0 & 17.9 & 66.5 & \bfseries 55.1 \\
\micon{claude}Claude Opus 5.5 & 82.9 & 82.4 & 0.5 & 66.2 & 79.3 & \bfseries 83.2 & -3.9 & 63.3 & 90.3 & 61.9 & 28.4 & 56.1 & 39.1 \\
\micon{claude}Claude Haiku 5.5 & 91.9 & 42.3 & 49.6 & 36.3 & \bfseries 91.4 & 42.0 & 49.4 & 36.5 & 83.3 & 20.5 & 62.8 & 15.5 & 10.0 \\
\micon{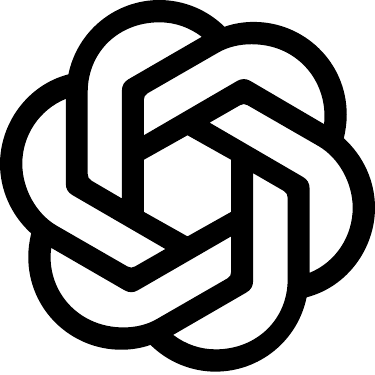}GPT-6 Astra & 87.8 & 60.4 & 27.4 & 51.7 & 84.7 & 75.0 & 9.7 & 60.5 & 87.8 & 53.3 & 34.5 & 47.4 & 32.5 \\
\micon{openai}GPT-6.1 Sol & 87.5 & 60.3 & 27.2 & 52.0 & 86.1 & 73.5 & 12.6 & 61.4 & 89.5 & 51.1 & 38.4 & 46.5 & 33.1 \\
\micon{openai}GPT-6 Luna & 87.8 & 49.0 & 38.8 & 40.5 & 79.5 & 64.6 & 14.9 & 49.2 & 92.0 & 26.5 & 65.5 & 23.8 & 14.5 \\
\micon{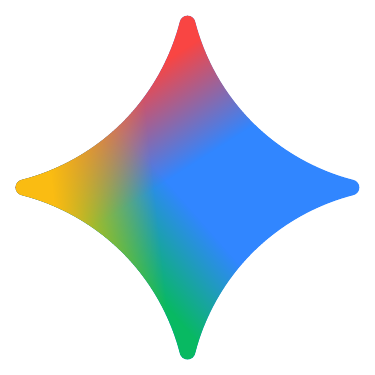}Gemini 4 Carbon & 73.1 & \bfseries 87.7 & -14.6 & 61.5 & 72.1 & 80.2 & -8.1 & 54.8 & 82.9 & 74.1 & 8.8 & 61.9 & 39.2 \\
\micon{gemini}Gemini 4 Argon & 81.5 & 85.9 & -4.4 & 68.3 & 82.3 & 81.8 & 0.5 & 65.5 & 87.8 & \bfseries 76.8 & 11.0 & \bfseries 66.7 & 48.8 \\
\micon{gemini}Gemini 3.8 Flash & 68.9 & 83.6 & -14.7 & 53.7 & 77.2 & 78.8 & -1.6 & 56.2 & 90.5 & 55.8 & 34.7 & 49.1 & 29.3 \\
\addlinespace
\multicolumn{14}{@{}l}{\textit{Open-source models}} \\
\micon{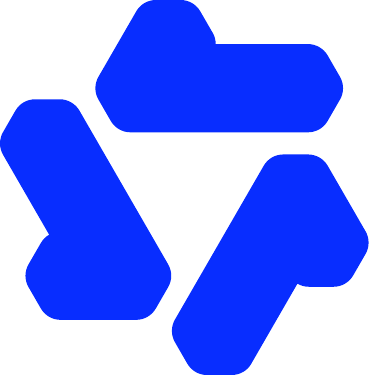}Qwen3.8 Max & 77.9 & 73.8 & 4.1 & 54.5 & 76.1 & 73.1 & 3.0 & 51.5 & 88.7 & 55.6 & 33.1 & 48.6 & 28.2 \\
\micon{qwen}Qwen3.8 Flash & 67.8 & 75.0 & -7.2 & 47.0 & 58.4 & 73.1 & -14.7 & 38.7 & 85.8 & 52.1 & 33.7 & 43.6 & 18.1 \\
\micon{qwen}Qwen3.8-27B & 67.0 & 71.6 & -4.6 & 45.2 & 61.8 & 71.5 & -9.7 & 41.9 & 87.8 & 32.5 & 55.3 & 27.0 & 12.1 \\
\micon{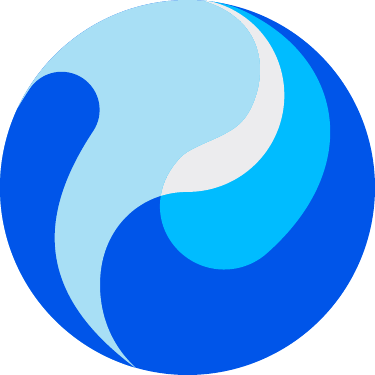}Hy4 & 88.1 & 52.9 & 35.2 & 44.4 & 75.7 & 70.6 & 5.1 & 51.0 & 92.3 & 46.1 & 46.2 & 42.5 & 25.3 \\
\micon{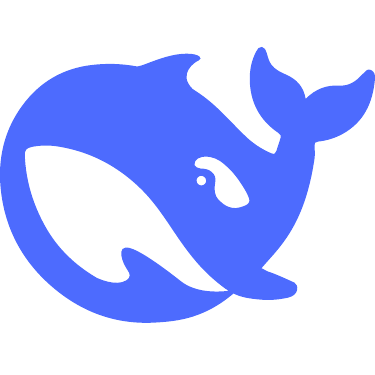}DeepSeek V4.1 Flash & 90.0 & 50.2 & 39.8 & 41.8 & 88.4 & 52.9 & 35.5 & 44.0 & \bfseries 93.6 & 36.8 & 56.8 & 32.7 & 19.6 \\
\micon{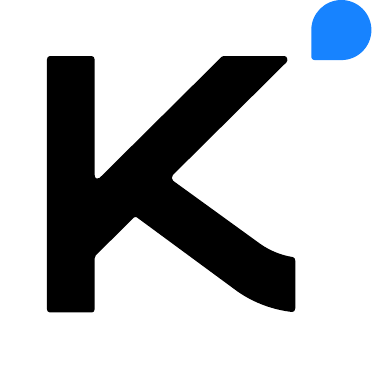}Kimi K3 & 79.5 & 63.5 & 16.0 & 45.5 & 68.7 & 74.0 & -5.3 & 45.5 & 90.8 & 31.0 & 59.8 & 27.5 & 15.2 \\
\micon{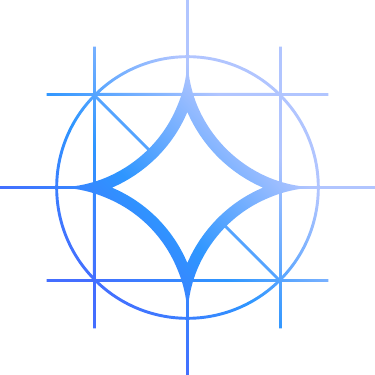}Gemma 4 31B & 71.2 & 66.5 & 4.7 & 42.1 & 62.3 & 65.6 & -3.3 & 37.6 & 90.8 & 31.7 & 59.1 & 27.6 & 13.1 \\
\micon{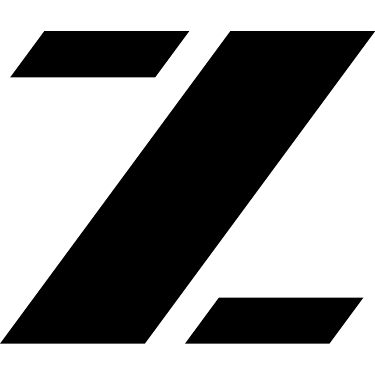}GLM-5.3-Flash & 86.9 & 52.3 & 34.6 & 42.9 & 76.4 & 62.6 & 13.8 & 44.3 & 89.8 & 25.5 & 64.3 & 21.0 & 11.2 \\
\micon{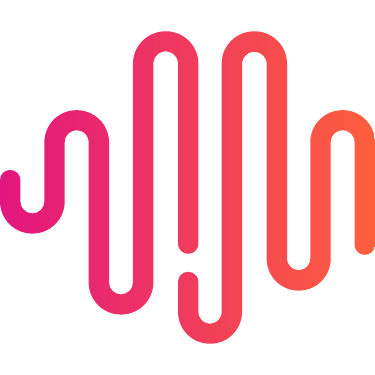}MiniMax M3.1 Flash & 90.5 & 39.8 & 50.7 & 33.4 & 83.4 & 50.8 & 32.6 & 40.8 & 91.5 & 25.5 & 66.0 & 21.9 & 10.2 \\
\micon{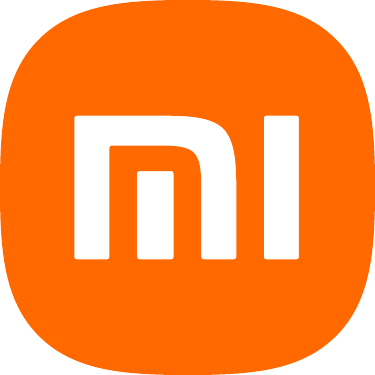}MiMo-V2.6-Flash & 76.8 & 54.6 & 22.2 & 39.3 & 63.8 & 58.9 & 4.9 & 36.1 & 86.4 & 23.8 & 62.6 & 19.6 & 7.9 \\
\bottomrule
\end{tabular*}
\end{table*}

\subsection{Question and Metric Design}
\label{sec:metrics}

\paragraph{d.\ Question design.}\label{sec:questions}
Each pair of images shares the same context and questions, which differ only in their correct answers, so a model needs visually grounded scientific reasoning to answer correctly on both images (Figure~\ref{fig:construction}, panel~d). Three questions are posed following the process of abduction: whether the scene holds an anomaly, which law explains it, and how that law has changed. \textbf{Anomaly detection} asks whether the scene is consistent with the real world. \textbf{Law detection} asks which law, if any, must differ from its real form for the depicted world to be possible. Besides the law $L$, its options include two \emph{distractor laws} from the same physical system, which a non-specialist may blame for the anomaly. \textbf{Form detection} asks which form $f$ the law $L$ takes in the depicted world. Its options are drawn from the ten qualitative forms and always include the real form.\looseness=-1

\textit{Ensuring the question is \textbf{solvable}.}
The image, the context, the question stem, and the options together narrow the scientific knowledge space to a single answer. (i) The image alone does not suffice, since there are conditions of this depicted world which are not contained in the image (e.g., the rainbow shown in the image is a primary bow, since in the real world a secondary bow has the color order reversed relative to the primary bow). We state such conditions, and only these, in the context. (ii) The stem of Form detection names both the dependent variable $y$ and the independent variable $x$, so that a model cannot take the question to concern another variable. (iii) We pose multiple-choice questions, since we are not able to reliably verify for every hypothesis that a model generates whether ${D}(L, {C})$ would match $I$~\citep{salimi2026wiring}, and we constrain the options so that only one of them is correct. We thus measure how a model selects among hypotheses~\citep{poole1988,poole1989} rather than how it generates them.\looseness=-1

\paragraph{Metric design.}
Scoring each image on its own rewards a model that gives the same kind of answer whatever the image depicts. A model that always relies on memorization answers every real image correctly, and a model that always reports an anomaly likewise answers every counterfactual image correctly on \qVD{}. We therefore pair each counterfactual image with the real image of its phenomenon and score the two jointly. $\text{Acc}_{\text{both}}$ counts a pair as correct on a question only if that question is answered correctly on both images~\citep{naturalbench}. The overall score $\text{Acc}_{\text{all}}$ counts a pair as correct only if all three questions are answered correctly on both images, and it thus requires every step of the abduction to succeed on the same pair.\looseness=-1

%% file: sections/experiments.tex
\section{Experiments}\label{sec:experiments}

\paragraph{Baselines and settings.} We evaluated \prov{nineteen} VLMs of varying scales and families (Table~\ref{tab:main}): \prov{nine} proprietary and \prov{ten} open-source models.
For models that offer a reasoning-effort setting, we set it to \texttt{high}. Each question was posed independently on each image, \textit{without} an agent loop, tools, or retrieval\appref{ (Appendix~\ref{app:main})}. Models answered with one option letter followed by a brief explanation.\looseness=-1

\begin{figure}[t]
\centering
\includegraphics[width=\linewidth]{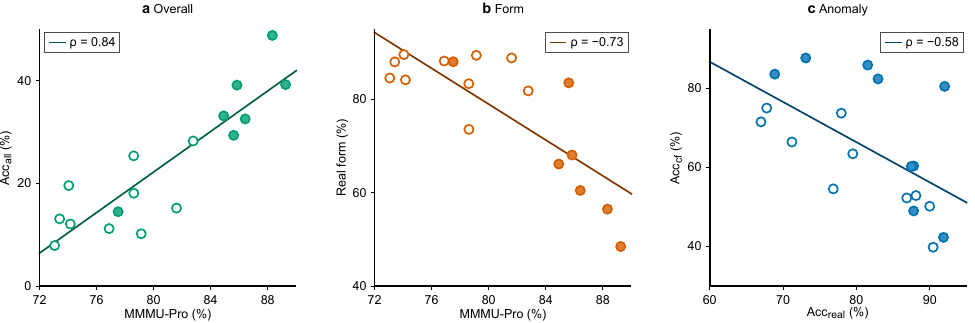}
\caption{\textbf{How the models' results relate.} (a) MMMU-Pro against $\text{Acc}_{\text{all}}$ for the seventeen models with a published score. (b) MMMU-Pro against the share of the real form among each model's wrong \qFI{} answers on counterfactual images, for the same seventeen models. (c) $\text{Acc}_{\text{real}}$ against $\text{Acc}_{\text{cf}}$ on \qVD{} for the nineteen models. Solid markers are proprietary models, and hollow markers are open-source models. Each line is a least-squares fit. $\rho$ is Spearman's rank correlation.
}
\label{fig:scatter}
\end{figure}

\subsection{Main Results}\label{sec:results}

\paragraph{VLMs are more accurate on real images than on counterfactual images.} Table~\ref{tab:main} shows that most models were less accurate on counterfactual images: \prov{fourteen} of the \prov{nineteen} on \qVD{}, \prov{twelve} on \qLA{}, and all on \qFI{}. Even the best-performing model, Claude Fable 5.2, achieved an $\text{Acc}_{\text{all}}$ of only \prov{55.1\%}.
\textit{Moreover, models with stronger general ability also perform better on \sysname{}.} To measure general reasoning ability, we used each model's score on MMMU-Pro~\citep{yue2025mmmu}, an external benchmark of multimodal understanding. Among the \prov{seventeen} models with an MMMU-Pro score\appref{ (Table~\ref{tab:mmmu-pro})}, those with higher scores achieved higher $\text{Acc}_{\text{all}}$ (Figure~\ref{fig:scatter}a). Among the wrong \qFI{} answers on counterfactual images, the share of the real form was larger for models with lower MMMU-Pro scores (Figure~\ref{fig:scatter}b). These results suggest that models with higher MMMU-Pro scores more often reasoned from the provided image, whereas models with lower scores were more likely to fall back on the real-world answer.\looseness=-1

\paragraph{VLMs that score higher on counterfactual images also call more real images anomalous.} \prov{Five} models on \qVD{} and \prov{seven} on \qLA{} were more accurate on counterfactual images than on real ones (Table~\ref{tab:main}). 
A model that readily calls a scene inconsistent gains accuracy on counterfactual images at the expense of accuracy on real images. Higher $\text{Acc}_{\text{cf}}$ on \qVD{} was associated with lower $\text{Acc}_{\text{real}}$ (Figure~\ref{fig:scatter}c). Flaws in the generated real images did not account for these false alarms: the three ablation models (Claude Opus 5.5, GPT-6 Luna, and Qwen3.8-27B) called about as many unedited original images anomalous when asked \qVD{}\appref{ (Figure~\ref{fig:controls}b)}. Therefore, per-image accuracy varies with this readiness, and only $\text{Acc}_{\text{both}}$ and $\text{Acc}_{\text{all}}$ show whether a model distinguishes between the two images.\looseness=-1

\subsection{Failure Analysis}\label{sec:know}
\begin{figure}[t]
\centering
\includegraphics[width=\columnwidth]{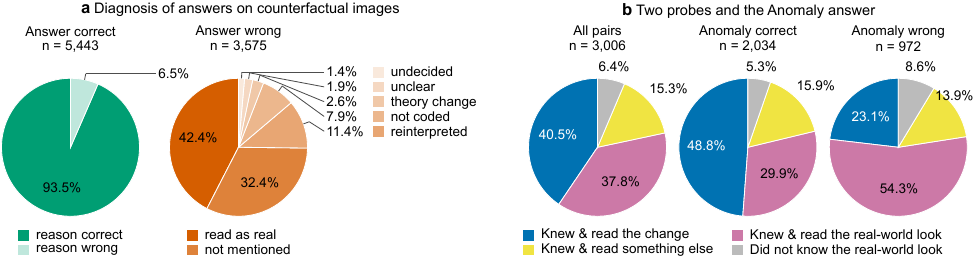}
\caption{\textbf{Diagnosis of the ablation models' answers on counterfactual images.} (a) The answers to the three questions, pooled over the models and split by whether the answer and its explanation are correct\appref{ (Appendix~\ref{app:explanations})}. Not coded marks the wrong answers that chose neither the correct nor the real-world option, whose explanations were not judged. (b) The pairs by the two probes\appref{ (Appendix~\ref{app:probes})}: all pairs, and those answered correctly and incorrectly on \qVD{}. 
}
\label{fig:failure}
\end{figure}

To locate where the scientific reasoning of VLMs breaks down, we examined the ablation models' answers and explanations on counterfactual images. We then probed what they knew and what they read from the image, and finally replaced each image with a text description (Figure~\ref{fig:failure}).

\paragraph{Do correct answers reflect visually grounded scientific reasoning?} A strong judge model, Fable 5.2\appref{ (Appendix~\ref{app:explanations}, Explanation analysis)}, compared the explanations that the ablation models wrote for counterfactual images with the appearance derived for each image during law deduction (Section~\ref{sec:curation}, step~b; Figure~\ref{fig:failure}a). Of the explanations of correct answers, the vast majority relied on the modified characteristic feature without misdescribing it or contradicting the scene, so a correct answer mostly rested on reading the image rather than on chance.\looseness=-1

\paragraph{Why do VLMs fail?} Across diverse models, most wrong answers on counterfactual images gave the real-world answer on each of the three questions, far more often than chance would predict\appref{ (Figure~\ref{fig:errors})}. To trace how far the ablation models got before erring, the judge also classified explanations of wrong answers that gave the real-world answer or abstained (Figure~\ref{fig:failure}a\appref{; See more in Appendix~\ref{app:explanations}, Explanation analysis}). Most showed no sign of the change, describing the characteristic feature as it looks in the real world or omitting it. In about one in eight, the model saw the change but explained it away as consistent with the real law, for instance by attributing it to another cause. This rose to nearly one in five on \qVD{} and \qLA{}.
In a few, the model concluded that the law worked differently in the scene, yet its answer kept the real form or chose ``None of the above (NOTA)''. Most failures thus appear to arise before the anomaly is noticed. \looseness=-1

\paragraph{Do VLMs read what the image shows?} A model can miss the change for two reasons: (i) it may not know how the scene looks in the real world, or (ii) it may not read what the image shows. We tested these with two probes on the items of the derived appearance: the \emph{knowledge probe} asks how each item looks in the real world, without the image, and the \emph{observation probe} asks how it looks in the image alone (Section~\ref{sec:curation}, step~b\appref{; Appendix~\ref{app:probes}, Probes}). The models did not lack knowledge, answering the knowledge probe correctly on nearly all pairs (Figure~\ref{fig:failure}b). Noticing the anomaly was instead associated with how they read the image. On pairs where they noticed it, they more often read the change than read the real appearance into the image, with the reverse holding on pairs they missed. When they misread a counterfactual image, they mostly read the real-world appearance into it, far more often than chance would predict, consistent with the prior bias reported for VLMs~\citep{vlmbias}.    \looseness=-1

\paragraph{Is the bottleneck in perception?} To test this, we replaced each image with an \emph{oracle description}, a text that states the appearance derived for the image during law deduction (Section~\ref{sec:curation}, step~b\appref{; Appendix~\ref{app:caption}, Oracle descriptions}). With oracle descriptions, the ablation models recognized most anomalies, and the $\text{Acc}_{\text{all}}$ of every ablation model more than doubled (Table~\ref{tab:caption}). The gain came mostly from counterfactual images, on which $\text{Acc}_{\text{cf}}$ closed most of its gap to $\text{Acc}_{\text{real}}$. Most of the failure therefore arises in reading the image. However, part of the failure survives without any image and cannot be explained by misreading one. With oracle descriptions, every ablation model still identified the form less often on counterfactual descriptions than on real ones.\looseness=-1

\begin{table}[!t]
\centering
\caption{\textbf{Image against oracle description (\%).} Accuracy of the ablation models with the image (Image) and with the image replaced by its oracle description (Oracle). $\Delta$ is Oracle minus Image, in percentage points.
}
\label{tab:caption}
\sisetup{retain-explicit-plus}   %
\footnotesize
\setlength{\tabcolsep}{1pt}
\renewcommand{\arraystretch}{0.9}
\begin{tabular*}{\columnwidth}{@{\extracolsep{\fill}}lS[table-format=+2.1]S[table-format=+2.1]S[table-format=+2.1]S[table-format=+2.1]S[table-format=+2.1]S[table-format=+2.1]S[table-format=+2.1]S[table-format=+2.1]S[table-format=+2.1]S[table-format=+2.1]@{}}
\toprule
\multirow{2}{*}{Setting} & \multicolumn{3}{c}{\qVD{}} & \multicolumn{3}{c}{\qLA{}} & \multicolumn{3}{c}{\qFI{}} & {\multirow{2}{*}{\scriptsize$\text{Acc}_{\text{all}}$}} \\
\cmidrule(lr){2-4}\cmidrule(lr){5-7}\cmidrule(lr){8-10}
 & {\scriptsize$\text{Acc}_{\text{real}}$} & {\scriptsize$\text{Acc}_{\text{cf}}$} & {\scriptsize$\text{Acc}_{\text{both}}$} & {\scriptsize$\text{Acc}_{\text{real}}$} & {\scriptsize$\text{Acc}_{\text{cf}}$} & {\scriptsize$\text{Acc}_{\text{both}}$} & {\scriptsize$\text{Acc}_{\text{real}}$} & {\scriptsize$\text{Acc}_{\text{cf}}$} & {\scriptsize$\text{Acc}_{\text{both}}$} & \\
\midrule
\multicolumn{11}{@{}l}{\micon{claude}\textit{Claude Opus 5.5}} \\
\micon{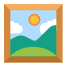}Image & 82.9 & 82.4 & 66.2 & 79.3 & 83.2 & 63.3 & 90.3 & 61.9 & 56.1 & 39.1 \\
\micon{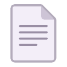}Oracle & 92.3 & 98.8 & 91.8 & 93.7 & 97.6 & 92.2 & 94.4 & 89.9 & 86.0 & 79.9 \\
\makebox[1.1em][c]{\textcolor{svwInkTwo}{$\Delta$}} & \color{svwInkTwo}+9.4 & \color{svwInkTwo}+16.4 & \color{svwInkTwo}+25.6 & \color{svwInkTwo}+14.4 & \color{svwInkTwo}+14.4 & \color{svwInkTwo}+28.9 & \color{svwInkTwo}+4.1 & \color{svwInkTwo}+28.0 & \color{svwInkTwo}+29.9 & \color{svwInkTwo}+40.8 \\
\addlinespace
\multicolumn{11}{@{}l}{\micon{openai}\textit{GPT-6 Luna}} \\
\micon{image}Image & 87.8 & 49.0 & 40.5 & 79.5 & 64.6 & 49.2 & 92.0 & 26.5 & 23.8 & 14.5 \\
\micon{caption}Oracle & 88.4 & 92.6 & 83.9 & 88.7 & 96.9 & 86.4 & 92.3 & 80.8 & 76.3 & 62.1 \\
\makebox[1.1em][c]{\textcolor{svwInkTwo}{$\Delta$}} & \color{svwInkTwo}+0.6 & \color{svwInkTwo}+43.6 & \color{svwInkTwo}+43.4 & \color{svwInkTwo}+9.2 & \color{svwInkTwo}+32.3 & \color{svwInkTwo}+37.2 & \color{svwInkTwo}+0.3 & \color{svwInkTwo}+54.3 & \color{svwInkTwo}+52.5 & \color{svwInkTwo}+47.6 \\
\addlinespace
\multicolumn{11}{@{}l}{\micon{qwen}\textit{Qwen3.8-27B}} \\
\micon{image}Image & 67.0 & 71.6 & 45.2 & 61.8 & 71.5 & 41.9 & 87.8 & 32.5 & 27.0 & 12.1 \\
\micon{caption}Oracle & 88.9 & 92.4 & 84.3 & 90.0 & 93.2 & 84.9 & 93.4 & 78.1 & 74.3 & 60.0 \\
\makebox[1.1em][c]{\textcolor{svwInkTwo}{$\Delta$}} & \color{svwInkTwo}+21.9 & \color{svwInkTwo}+20.8 & \color{svwInkTwo}+39.1 & \color{svwInkTwo}+28.2 & \color{svwInkTwo}+21.7 & \color{svwInkTwo}+43.0 & \color{svwInkTwo}+5.6 & \color{svwInkTwo}+45.6 & \color{svwInkTwo}+47.3 & \color{svwInkTwo}+47.9 \\
\bottomrule
\end{tabular*}
\end{table}

\begin{figure}[!b]
\centering
\includegraphics[width=\linewidth]{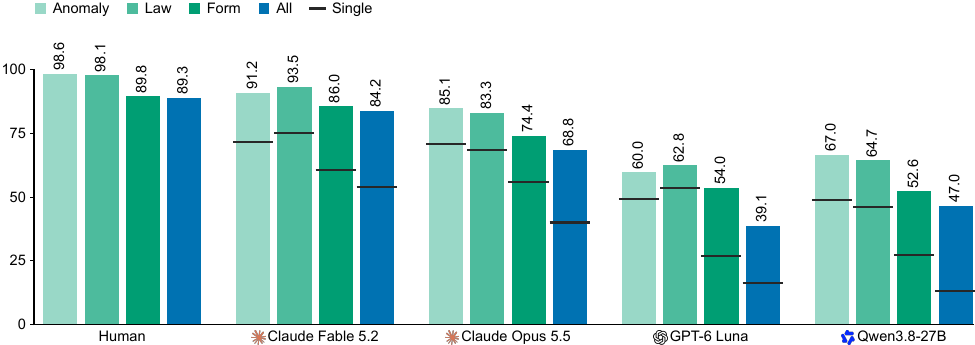}
\caption{\textbf{Humans against the VLMs (\%).} $\text{Acc}_{\text{both}}$ on each question and $\text{Acc}_{\text{all}}$ (All) of the participants, Claude Fable 5.2 and the ablation models on the 215 questionnaires the participants completed. Each model's bars show it answering a whole questionnaire in one conversation (multi-turn), and the tick on each bar shows it answering each question in a separate call (single-turn).
}
\label{fig:human}
\end{figure}

\paragraph{Human study: how do VLMs compare with undergraduates?} 
We conducted a human study (Figure~\ref{fig:human}).
Each questionnaire held the two images of one pair, and we gave the questionnaires to participants with an undergraduate-level STEM background, mostly in physics and engineering\appref{ (Appendix~\ref{app:human}, Human study)}. The participants completed \prov{215} questionnaires, and Fable 5.2 and the ablation models answered the same \prov{215}. Since a participant still remembered the first image when answering the second, we designed a \emph{multi-turn} setup to ensure that this memory gave the participants no advantage over the models: each model answered a whole questionnaire in one conversation that followed the participants' page order. We compared this setup with the \emph{single-turn} setup of Table~\ref{tab:main}, in which each question was posed in a separate call.
\begin{figure}[t]
\centering
\includegraphics[width=\columnwidth]{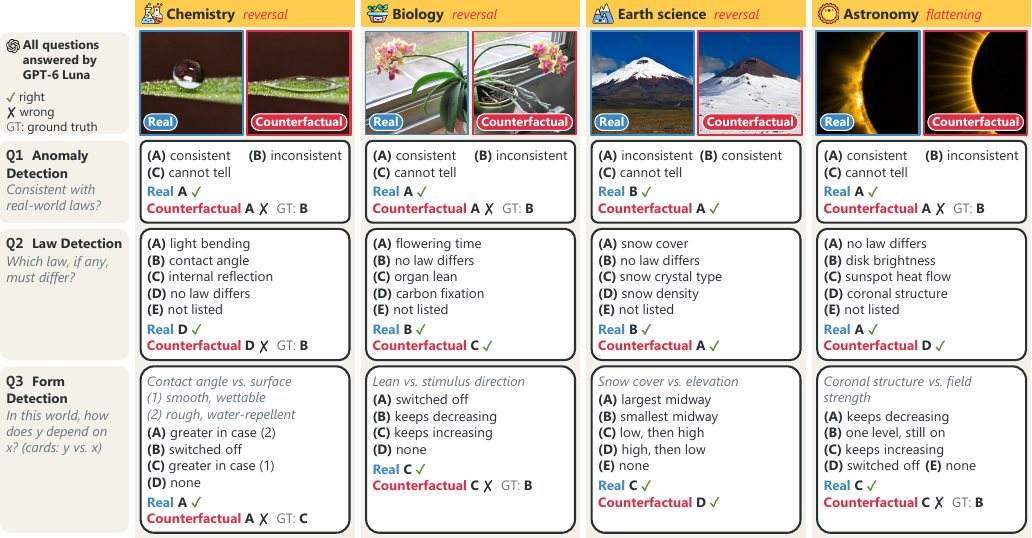}
\caption{\textbf{Examples from four natural sciences.} One phenomenon each from chemistry, biology, earth science, and astronomy, with its real and counterfactual images and GPT-6 Luna's answers to the three questions. The questions are simplified slightly for clarity and brevity.
}
\label{fig:examples}
\end{figure}
The participants answered most questionnaires correctly, with an $\text{Acc}_{\text{all}}$ of \prov{89.3\%}, so the changes in the counterfactual images are visible to people and the questions answerable. They almost never missed the anomaly or the modified law, and most of their errors fell on \qFI{} (Figure~\ref{fig:human}). Among their wrong forms on counterfactual images, the real form appeared only about as often as chance would predict, whereas most wrong forms chosen by the models were the real form\appref{ (Figure~\ref{fig:errors}; Appendix~\ref{app:human}, Human study)}. 

Every model did better in the multi-turn setup, yet the participants still led the best of them, Claude Fable 5.2, by \prov{5.1} percentage points. The ablation models' multi-turn gains on \qVD{} and \qLA{} fell mostly, though not only, on the second image of each questionnaire. This suggests that the gains came from comparing the two images. On the counterfactual image, accuracy on \qFI{} improved regardless of which image came first. In the multi-turn setup, an ablation model that answered \qVD{} correctly on a counterfactual image also answered \qLA{} and \qFI{} correctly far more often than in the single-turn setup.\looseness=-1

\subsection{Qualitative Examples}\label{sec:examples}
Figure~\ref{fig:examples} shows one phenomenon each from chemistry, biology, earth science, and astronomy. GPT-6 Luna answered every question correctly on the real images but \prov{7} of the \prov{12} questions incorrectly on the counterfactual images. The judge's classifications of its explanations illustrated the failures described in Section~\ref{sec:know}. On the chemistry example, the counterfactual image showed low flattened drops instead of round beads. However, its \qVD{} explanation described the real-world appearance as ``A still, stable drop suspended among the hairs'', while its \qLA{} explanation recognized the flattened drop but explained it away: ``Ordinary surface tension, gravity, and wetting can produce a shallow droplet''. 
On tropism, it recognized the change on \qLA{} but gave the real-world answer on the other two questions. 
It wrote ``The pictured spike arches sideways rather than toward the window's light'' on \qLA{} but ``It curves toward the window'' on \qFI{}. 
For the corona, it noted the nearly symmetric rays on \qLA{} but described the quiet region as less structured on \qFI{}, as in the real world. 
These examples suggest that what the model read in an image did not carry from one question to the next, in line with the comparison of single-turn and multi-turn answers in the human study (Section~\ref{sec:know}).\looseness=-1

\section{Conclusion and Discussion}\label{sec:discussion}
Can VLMs do visually grounded scientific reasoning in counterfactual worlds? \textbf{Not yet}: even the best of the \prov{nineteen} models answers all three questions correctly on both images of only \prov{55.1\%} of the pairs. We also find that, once the observations are given in text, the ablation models mostly reason correctly, so the bottleneck lies at the start of abduction, in recognizing and accepting the anomaly in the image. Identifying the modified form of a law nevertheless remains harder than identifying its real form. The gap is therefore unlikely to close through more scientific knowledge or better reasoning in text alone. Models need to improve how they read scientific images, especially images that contradict their expectations. \lawmod{} can generate such images at scale for training, with \sysname{} measuring how well that training works.\looseness=-1

\paragraph{Limitations.}
The counterfactual images are locally coherent: each modifies one law and redraws its consequences in the scene, without depicting a complete alternative world.
Thus, the images serve as scientifically grounded tests of reasoning without claiming to depict such a world in every respect.
All edited images come from a single AIGC model, and whether the conclusions hold with other AIGC models remains to be tested. 
The deductions and checks of Sec.~\ref{sec:curation} may still miss a faint consequence elsewhere in a scene. 

%% file: sections/acknowledgment.tex
\section*{Acknowledgments}
We are especially grateful to Prof. James Zou for his valuable feedback on this work. 
We thank Yuheng Fu, Yucheng Liu, and Hanyuan Zhou for their help with data collection and for answering the questionnaires of the human study.

%% file: sections/appendix/appendix.tex
\appendix
\raggedbottom
\nocite{fu2024blink,tong2024eyes,harada2025instructions,saha2024branch,iapws1997refractive,gebru2021gebru}

\lstdefinestyle{promptserif}{basicstyle=\rmfamily\scriptsize, columns=fullflexible, keepspaces=true,
  breaklines=true, breakatwhitespace=true, breakindent=1.5em, escapechar=`, aboveskip=0pt, belowskip=0pt,
  literate={<}{{\textless}}1 {>}{{\textgreater\gdef\cosmosbreak{t}}}1 {|}{{\textbar}}1 {_}{{\textunderscore}}1
    {\{}{{\textbraceleft}}1 {\}}{{\textbraceright}}1 {\\}{{\textbackslash}}1 {~}{{\textasciitilde}}1
    {^}{{\textasciicircum}}1 {"}{{\texttt{\char34}}}1 {-}{{\mbox{-}}}1 {—}{{\textemdash}}1
    {■}{{$\blacksquare$}}1 {→}{{$\rightarrow$}}1 {°}{{\textdegree}}1}
\makeatletter
\gdef\cosmosbreak{}
\gdef\lst@discretionary{\lst@ifbreakatwhitespace
    \lst@ifwhitespace \lst@@discretionary
    \else \ifx\cosmosbreak\@empty\else \lst@@discretionary\gdef\cosmosbreak{}\fi
    \fi
  \else \lst@@discretionary \fi}
\makeatother
\newcommand{\promptpart}[1]{{\sffamily\bfseries\color{headink}#1}}
\newtcblisting[auto counter]{promptcard}[2][]{%
  listing only, listing options={style=promptserif}, breakable, enhanced,
  colback=black!5, colframe=black, boxrule=0.5pt, arc=2mm, colbacktitle=black, coltitle=white,
  fonttitle=\small\bfseries, halign title=flush left, left=1.5mm, right=1.5mm, top=1mm, bottom=1mm,
  title={Prompt~\thetcbcounter: #2}, title after break={Prompt~\thetcbcounter: #2 (continued)}, #1}

\newcommand{\appextends}[1]{\par\noindent{\small\sffamily\color{svwInkTwo}Extends #1.}\par}
\newcommand{\apponly}{\par\noindent{\small\sffamily\color{svwInkTwo}Not in the main text.}\par}

\pretocmd{\subsection}{\needspace{8\baselineskip}}{}{}
\pretocmd{\section}{\needspace{16\baselineskip}}{}{}   %

\definecolor{cardbar}{HTML}{FFCC4D}
\tcbset{cardsent/.style={enhanced, colback=black!5, colframe=black!5, boxrule=0pt, arc=1mm, left=4pt, right=4pt,
          top=3pt, bottom=3pt, fontupper=\footnotesize, before skip=2pt, after skip=4pt},
        cardreply/.style={enhanced, boxrule=0pt, leftrule=1.8pt, sharp corners, left=5pt, right=4pt,
          top=3pt, bottom=3pt, fontupper={\footnotesize\raggedright\hyphenpenalty=10000\exhyphenpenalty=10000},
          before skip=0pt, after skip=0pt}}
\newtcolorbox{casecard}[1]{enhanced, breakable, colback=white, colframe=svwInk!40, boxrule=0.4pt, arc=1.5mm,
  left=2.5mm, right=2.5mm, top=2mm, bottom=2mm, colbacktitle=cardbar, coltitle=svwInk, fonttitle=\sffamily\bfseries\small,
  title={#1\hfill{\mdseries\footnotesize\micon{openai}Answers by GPT-6 Luna}}, before skip=4pt, after skip=11pt}
\newcommand{\cardsep}{\ \textcolor{svwInk!50}{\textbullet}\ }
\newcommand{\cardicon}[1]{\raisebox{-0.2em}{\includegraphics[height=1.1em]{#1}}\hspace{0.4em}}
\newcommand{\cardtag}[2]{{\setlength{\fboxsep}{1.5pt}\colorbox{#1}{\sffamily\bfseries\scriptsize\color{white}#2}}}
\newcommand{\cardimages}[2]{\par\noindent
  \begin{minipage}[t]{0.495\linewidth}\includegraphics[width=\linewidth]{#1}\par\vspace{2pt}\cardtag{svwReal}{Real image}\end{minipage}\hfill
  \begin{minipage}[t]{0.495\linewidth}\includegraphics[width=\linewidth]{#2}\par\vspace{2pt}\cardtag{svwCf}{Counterfactual image}\end{minipage}\par\medskip}
\newlength{\cardlabelw}\setlength{\cardlabelw}{5.4em}
\newcommand{\cardlabel}[1]{\tcbox[on line, colback=headink!12, colframe=headink!12, boxrule=0pt, arc=2pt, left=3pt, right=3pt,
  top=1pt, bottom=1pt, fontupper=\sffamily\bfseries\scriptsize\color{headink}]{#1}}
\newcommand{\cardfield}[2]{\par\noindent\begin{minipage}[t]{\cardlabelw}\vspace{0pt}\cardlabel{#1}\end{minipage}%
  \begin{minipage}[t]{\dimexpr\linewidth-\cardlabelw\relax}\vspace{0pt}#2\end{minipage}\par\vspace{3pt}}
\newcommand{\cardoptions}[1]{\begin{tcolorbox}[enhanced, colback=white, colframe=white, boxrule=0pt, arc=1mm,
  left=3pt, right=3pt, top=2pt, bottom=2pt, before skip=0pt, after skip=0pt]#1\end{tcolorbox}}
\newcommand{\cardletter}[1]{\tikz[baseline=(c.base)]\node[circle, fill=headink, text=white, inner sep=0pt,
  minimum size=1.2em, font=\sffamily\bfseries\scriptsize](c){#1};}
\newcommand{\cardopt}[2]{\par\noindent\hangindent=1.7em\hangafter=1\makebox[1.7em][l]{\cardletter{#1}}#2\par\vspace{1pt}}
\newcommand{\cardcontext}[1]{\begin{tcolorbox}[cardsent]\cardfield{Context}{#1}\end{tcolorbox}}
\newenvironment{cardblock}{\par\vspace{5pt}}{\par\vspace{3pt}}
\newcommand{\cardq}[3]{{\setlength{\fboxsep}{2pt}\colorbox{headink}{\sffamily\bfseries\footnotesize\color{white}\,#1\,}}%
  \hspace{0.5em}{\sffamily\bfseries\small\color{headink}#2}\par\nobreak\vspace{2pt}%
  \begin{tcolorbox}[cardsent]#3\end{tcolorbox}}
\newcommand{\replyhead}[4]{{\sffamily\bfseries\footnotesize\color{#2}#1}\hfill{\sffamily\footnotesize Answer \textbf{#3}\ #4}\par\vspace{3pt}}
\newcommand{\cardreplies}[2]{\par
  \begin{tcbraster}[raster columns=2, raster equal height, raster column skip=6pt, raster before skip=0pt, raster after skip=2pt]
  \begin{tcolorbox}[cardreply, colframe=svwReal, colback=svwReal!7]#1\end{tcolorbox}
  \begin{tcolorbox}[cardreply, colframe=svwCf, colback=svwCf!6]#2\end{tcolorbox}
  \end{tcbraster}}

\makeatletter
\newcommand\wrapfill{\par
  \ifx\parshape\WF@fudgeparshape
    \nobreak\vskip-\baselineskip\vskip\c@WF@wrappedlines\baselineskip\allowbreak\WFclear
  \fi}
\makeatother

\makeatletter
\let\cosmos@addcontentsline\addcontentsline
\renewcommand*{\addcontentsline}[3]{\cosmos@addcontentsline{#1}{#2}{#3}%
  \def\cosmos@a{#1}\def\cosmos@b{toc}\ifx\cosmos@a\cosmos@b\cosmos@addcontentsline{atc}{#2}{#3}\fi}
\begingroup
\small   %
\renewcommand*{\l@section}[2]{\addvspace{0.35em}{\bfseries\@dottedtocline{1}{0em}{1.8em}{#1}{#2}}}
\renewcommand*{\l@subsection}[2]{{\@dottedtocline{2}{1.8em}{2.6em}{#1}{#2}}}
\newcommand{\atcgroup}[1]{\addvspace{0.8em}\noindent{\sffamily\bfseries\footnotesize\color{svwInkTwo}\MakeUppercase{#1}}\par\nobreak\addvspace{0.05em}}
{\centering\Large\bfseries\sffamily\color{headink}\hypertarget{appx-contents}{Appendix}\par}
\vspace{0.4em}
\@starttoc{atc}
\endgroup
\makeatother
\vspace{0.6em}
\noindent\begin{minipage}{\textwidth}\footnotesize\renewcommand{\arraystretch}{0.95}
{\small\sffamily\bfseries\color{headink}Where the main text continues}\par\smallskip
\begin{tabular*}{\textwidth}{@{\extracolsep{\fill}}>{\raggedright\arraybackslash}p{0.4\textwidth}>{\raggedright\arraybackslash}p{0.57\textwidth}@{}}
\toprule
In the main text & In this appendix \\
\midrule
Visual Deduction, Figure~\ref{fig:family} & \ref{app:forms} Forms of Scientific Laws \\
Benchmark Curation, Figure~\ref{fig:construction} & \ref{app:curation} Construction Pipeline; \ref{app:review} Human Review \\
Counterfactual analysis (Section~\ref{sec:curation}) & \ref{app:setup-sub} Editing Artifacts \\
Question and Metric Design (Section~\ref{sec:metrics}) & \ref{app:questions} Question Design; \ref{app:statistics} Statistics \\
Main Results, Table~\ref{tab:main} and Figure~\ref{fig:scatter} & \ref{app:evalsetup} Evaluation Protocol; \ref{app:main-results} Main Results \\
Failure Analysis, Figure~\ref{fig:failure} & \ref{app:explanations-sub} Answers and Explanations (a); \ref{app:probes-sub} Probes (b) \\
Failure Analysis, Table~\ref{tab:caption} & \ref{app:oracle} Oracle Descriptions and Knowledge Cueing \\
Human study, Figure~\ref{fig:human} & \ref{app:human} Human Study \\
Qualitative Examples, Figure~\ref{fig:examples} & \ref{app:qualitative} Qualitative Examples \\
Limitations (Section~\ref{sec:discussion}) & \ref{app:limitations} Limitations \\
\bottomrule
\end{tabular*}
\end{minipage}
\par\vspace{1.5em}   %
\fancypagestyle{appx}{\fancyhf{}\fancyfoot[C]{\hyperlink{appx-contents}{\color{black}\thepage}}}
\pagestyle{appx}

\addtocontents{atc}{\protect\atcgroup{The benchmark}}
\input{sections/appendix/a-benchmark.tex}\FloatBarrier
\input{sections/appendix/b-construction.tex}\FloatBarrier
\addtocontents{atc}{\protect\atcgroup{Evaluation and findings}}
\input{sections/appendix/c-evaluation-setup.tex}\FloatBarrier
\input{sections/appendix/d-additional-results.tex}\FloatBarrier
\input{sections/appendix/e-human-study.tex}\FloatBarrier
\input{sections/appendix/f-qualitative-examples.tex}\FloatBarrier
\input{sections/appendix/h-limitations.tex}\FloatBarrier
\addtocontents{atc}{\protect\atcgroup{Reference}}
\input{sections/appendix/i-data-release.tex}\FloatBarrier
\input{sections/appendix/g-prompts.tex}\FloatBarrier

%% file: sections/appendix/a-benchmark.tex
\section{Benchmark Details}
\label{app:benchmark}

\subsection{Forms of Scientific Laws}
\label{app:forms}

A law is described by its qualitative form, and we modify a law by turning its real form into another through one of four kinds of modification (Tables~\ref{tab:forms} and~\ref{tab:statements}): (i) \emph{reversal} makes $y$ change with $x$ in the opposite direction, (ii) \emph{flattening} holds $y$ at one intermediate value for every $x$, (iii) \emph{switching off} holds $y$ at the value that $y$ takes when the law has no effect, and (iv) a \emph{single turning point} makes $y$ largest or smallest at an intermediate value of $x$. A single turning point is applied only to a continuous $x$, since a binary $x$ has no intermediate value.

\begin{table}[!htbp]
\centering
\caption{\textbf{The counterfactual form that each kind of modification produces.} Each row is a real form, and each column a kind of modification.}
\label{tab:forms}
\footnotesize
\renewcommand{\arraystretch}{0.9}
\begin{tabular*}{\textwidth}{@{\extracolsep{\fill}}>{\raggedright\arraybackslash}p{3.4cm}>{\raggedright\arraybackslash}p{3.4cm}>{\raggedright\arraybackslash}p{2.3cm}>{\raggedright\arraybackslash}p{2.3cm}>{\raggedright\arraybackslash}p{4.0cm}@{}}
\toprule
\multirow{2}{*}{Real form} & \multicolumn{4}{c}{Kind of modification (counterfactual form)} \\
\cmidrule(lr){2-5}
 & Reversal & Flattening & Switching off & Single turning point \\
\midrule
Monotonic increase & Monotonic decrease & Constant level & Switched off & Single peak or single valley \\
Monotonic decrease & Monotonic increase & Constant level & Switched off & Single peak or single valley \\
Saturating increase & Saturating decrease & Constant level & Switched off & Single peak or single valley \\
Saturating decrease & Saturating increase & Constant level & Switched off & Single peak or single valley \\
Single peak & Single valley & Constant level & Switched off & Single valley \\
Single valley & Single peak & Constant level & Switched off & Single peak \\
Step up & Step down & Constant level & Switched off & Single peak or single valley \\
Step down & Step up & Constant level & Switched off & Single peak or single valley \\
\bottomrule
\end{tabular*}
\end{table}

\begin{table}[!htbp]
\centering
\caption{\textbf{How each form is worded in the options of \qFI{}.} When $x$ is ordered, code writes each option from the fixed sentence of its form, in which ``it'' stands for $y$ and ``the variable'' for $x$, both named in the question. The [\emph{null value}] of a switched-off law is the value that $y$ takes when the law has no effect, which differs from law to law (zero for a radius, for example).}
\label{tab:statements}
\footnotesize
\renewcommand{\arraystretch}{0.9}
\begin{tabular*}{\textwidth}{@{\extracolsep{\fill}}>{\raggedright\arraybackslash}p{3.4cm}>{\raggedright\arraybackslash}p{12.6cm}@{}}
\toprule
Form & Statement \\
\midrule
Monotonic increase & It keeps increasing as the variable increases, across the values in the scene. \\
Monotonic decrease & It keeps decreasing as the variable increases, across the values in the scene. \\
Saturating increase & It increases as the variable increases and then levels off at a fixed ceiling. \\
Saturating decrease & It decreases as the variable increases and then levels off at a fixed floor. \\
Single peak & It is largest at an intermediate value of the variable, smaller at both ends. \\
Single valley & It is smallest at an intermediate value of the variable, larger at both ends. \\
Step up & It is low below some value of the variable and high above that value. \\
Step down & It is high below some value of the variable and low above that value. \\
Constant level & It stays at one level for every value of the variable, still switched on. \\
Switched off & It is switched off for every value of the variable: [\textit{null value}]. \\
\bottomrule
\end{tabular*}
\end{table}

\FloatBarrier
\needspace{7.5cm}%
\subsection{Statistics}
\label{app:statistics}
\begin{wrapfigure}{r}{7.9cm}%
\centering
\vspace{-0.8\baselineskip}
\includegraphics{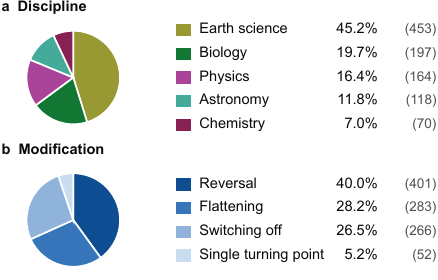}
\caption{\textbf{Composition of \sysname{}.} Shares (\%) and counts of the 1,002 counterfactual images (a) by discipline and (b) by modification.}
\label{fig:composition}
\end{wrapfigure}

The \prov{639} phenomena rest on \prov{613} laws with distinct names. Only \prov{10} of these laws underlie more than one phenomenon, and the most frequent of them, differential erosion, underlies \prov{15}.

Figure~\ref{fig:composition} shows how the counterfactual images of the release are distributed over the five disciplines and the four modifications.

The correct option falls about evenly over the options of \qVD{} and \qLA{}. On \qFI{} it falls less often on D, since the question shows only three options on \prov{266} of the \prov{1,641} images and four on \prov{431}.
\wrapfill

%% file: sections/appendix/b-construction.tex
\section{Construction Pipeline}
\label{app:curation}

\phantomsection\label{app:impl}\label{app:models}This appendix follows steps a to d of Figure~\ref{fig:construction}. Table~\ref{tab:funnel} counts the phenomena removed at each step, and Table~\ref{tab:models-construction} gives the model and the reasoning effort of each step. Every call to a language model is a new conversation that receives only the prompt of its step, without tools or web access, and every edit goes through the image API of the AIGC model's developer. Two of the models of these steps, Claude Opus 5.5 and GPT-6 Luna, are also evaluated in Table~\ref{tab:main}. So are Claude Fable 5.2 and GPT-6.1 Sol, which screen real images for the human review (Appendix~\ref{app:review}) and judge the explanations of Appendix~\ref{app:explanations}.

\begin{table}[!htbp]
\centering
\caption{\textbf{How many phenomena each rule of the pipeline removes.} Each row is a rule, with who applies it (By), how many phenomena it removes, and how many remain after it, in the order of the steps of Figure~\ref{fig:construction}. Figure~\ref{fig:construction} merges some of these rows and counts at different points of the pipeline.}
\label{tab:funnel}
\footnotesize
\setlength{\tabcolsep}{1pt}
\renewcommand{\arraystretch}{0.9}
\begin{tabular*}{\columnwidth}{@{\extracolsep{\fill}}llrr@{}}
\toprule
Reason for removal & By & Removed & Remaining \\
\midrule
\multicolumn{3}{@{}l}{Phenomena with an English Wikipedia page} & 4,823 \\
\addlinespace
\multicolumn{4}{@{}l}{\textit{(a) Phenomenon collection}} \\
\hspace{0.6em}Not an observable phenomenon & Model & 2,276 & 2,547 \\
\hspace{0.6em}No quantity $x$ on the page & Model & 592 & 1,955 \\
\addlinespace
\multicolumn{4}{@{}l}{\textit{(b) Law deduction}} \\
\hspace{0.6em}No variable to change & Model & 84 & 1,871 \\
\hspace{0.6em}$x$ not established in a scene & Model & 113 & 1,758 \\
\hspace{0.6em}No discernible form & Code & 11 & 1,747 \\
\hspace{0.6em}No image passes the screen & Model & 335 & 1,412 \\
\hspace{0.6em}No image passes reading and design & Model, code & 681 & 731 \\
\hspace{0.6em}Change lists fail & Model, code & 16 & 715 \\
\addlinespace
\multicolumn{4}{@{}l}{\textit{(c) Image generation}} \\
\hspace{0.6em}Human rejects every image & Human & 45 & 670 \\
\hspace{0.6em}AIGC model refuses the edits & Model & 2 & 668 \\
\hspace{0.6em}Abandoned after review & Human & 21 & 647 \\
\addlinespace
\multicolumn{4}{@{}l}{\textit{Human review}} \\
\hspace{0.6em}Withdrawn after review & Human & 8 & 639 \\
\midrule
All rules & & 4,184 & \\
\bottomrule
\end{tabular*}
\end{table}

\begin{table}[!htbp]
\centering
\caption{\textbf{The model and the reasoning effort of each construction step.} The steps are grouped by steps a to d of Figure~\ref{fig:construction}. Effort is the reasoning setting of each developer's API, and for GPT Image 2.5 its quality setting. Claude Opus 5, which ran the two passes, is the version of Claude Opus before Claude Opus 5.5.}
\label{tab:models-construction}
\footnotesize
\setlength{\tabcolsep}{6pt}
\begin{tabular}{@{}>{\raggedright\arraybackslash}p{4.6cm}>{\raggedright\arraybackslash}p{6.4cm}>{\raggedright\arraybackslash}p{1.4cm}@{}}
\toprule
Step & Model & Effort \\
\midrule
\multicolumn{3}{@{}l}{\textit{(a) Phenomenon collection}} \\
\hspace*{1em}Observable & \micon{claude}Claude Opus 5 & Medium \\
\hspace*{1em}Attributable & \micon{claude}Claude Opus 5 & Medium \\
\addlinespace
\multicolumn{3}{@{}l}{\textit{(b) Law deduction}} \\
\hspace*{1em}Text-based derivation & \micon{claude}Claude Opus 5.5 & High \\
\hspace*{1em}Image retrieval & \micon{claude}Claude Opus 5.5 & Medium \\
\hspace*{1em}Image screening & \micon{claude}Claude Sonnet 5.5 & Low \\
\multicolumn{3}{@{}l}{\hspace*{1em}\textit{Visual-based derivation}} \\
\hspace*{2em}Image reading & \micon{claude}Claude Sonnet 5.5 & Medium \\
 & \micon{openai}GPT-6 Luna & Max \\
\hspace*{2em}Design and change lists & \micon{claude}Claude Opus 5.5 & High \\
\hspace*{1em}Editing instruction & \micon{claude}Claude Opus 5.5 & High \\
\addlinespace
\multicolumn{3}{@{}l}{\textit{(c) Image generation}} \\
\hspace*{1em}AIGC model & \micon{openai}GPT Image 2.5 (snapshot 2026-09-08) & High \\
\multicolumn{3}{@{}l}{\hspace*{1em}\textit{VLM as judge}} \\
\hspace*{2em}Causal chain & \micon{claude}Claude Opus 5.5 & High \\
\hspace*{2em}Image check & \micon{claude}Claude Opus 5.5 & High \\
\hspace*{2em}Instruction rewriting & \micon{claude}Claude Opus 5.5 & Max \\
\hspace*{1em}Blind reading & \micon{claude}Claude Sonnet 5.5 & Medium \\
 & \micon{openai}GPT-6 Luna & Max \\
\addlinespace
\multicolumn{3}{@{}l}{\textit{(d) Question design}} \\
\hspace*{1em}Distractor laws and context & \micon{claude}Claude Opus 5.5 & High \\
\hspace*{1em}Option wording & \micon{claude}Claude Opus 5.5 & High \\
\bottomrule
\end{tabular}
\end{table}

\subsection{Phenomenon Collection}
\label{app:phenomena}

We collect phenomena from English Wikipedia and require each to meet the four conditions of Figure~\ref{fig:construction}, which are checked at different points of the pipeline: (i) \emph{observable}, (ii) \emph{attributable}, (iii) \emph{discernible}, and (iv) \emph{illustrable}. In the first pass, a model reads each page and keeps only observable natural phenomena of the five natural sciences (thunder is excluded, for example, since it can only be heard). The second pass keeps only attributable phenomena, those whose page states that the characteristic feature depends on a quantity $x$, and takes $x$ verbatim from that sentence. Discernibility is checked by code on the text-based derivation of step~b, and a phenomenon is removed when none of its counterfactual forms predicts an appearance that reality cannot produce (for example, fish migration, since fish also gather away from food in reality for no known reason). Illustrability requires a retrieved image that passes the screen, the reading and the design, and that the human selects as the original image in step~c (Appendix~\ref{app:review}).

\subsection{Law Deduction and Editing Instructions}
\label{app:modification}

\paragraph{Text-based derivation.} To state what each form of the law predicts, a model reads the Wikipedia page and writes the phenomenon card, which lists the real form of the law and the forms that the modifications of Table~\ref{tab:forms} turn it into. The card also gives the \emph{expected appearance} of every form, namely the answers that the form permits for the short multiple-choice \emph{visual questions} about each part of the image that depends on the law.

\paragraph{Image retrieval and screening.} To obtain candidate original images, a model writes search queries for each phenomenon, and we retrieve images from its Wikipedia page, Wikimedia Commons, Openverse, iNaturalist, and NASA, keeping only those in the public domain or under CC0, CC BY, or CC BY-SA. A second model then screens each retrieved image in its own call, judging whether it is a photograph of the phenomenon itself and whether its characteristic feature is directly visible, and flagging overlaid text and false colors that its source declares. Code sets aside the images that fail and ranks the rest.

\needspace{8.4cm}%
\begin{wrapfigure}{r}{8.6cm}%
\centering
\vspace{-0.6\baselineskip}
\includegraphics{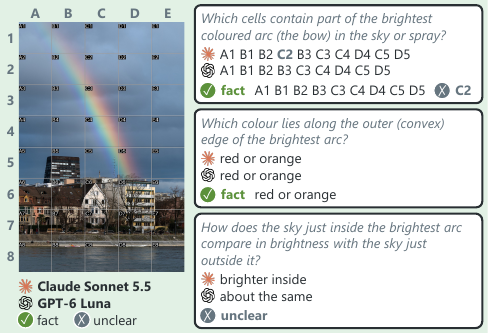}
\caption{\textbf{Two models read the image independently, and only the answers they share become facts.} Both answer the same visual questions on the rainbow image and its grid, and an answer that only one gives is recorded as unclear and not used.}
\label{fig:image-reading}
\end{wrapfigure}
\paragraph{Visual-based derivation.} The images that pass the screen proceed, in the order of their rank, to the visual-based derivation. Since VLMs still misread details in images~\citep{fu2024blink,tong2024eyes}, a derivation from one model's reading could start from a misperceived detail and carry it into a wrong deduction. The derivation therefore starts with \emph{image reading} (Figure~\ref{fig:image-reading}; Prompt~\ref{prompt:con-reading}), in which two models from different developers read the image independently and answer the visual questions of the phenomenon card. An answer becomes a \emph{fact} only if both give it. Since no call should carry too many requirements~\citep{harada2025instructions,saha2024branch}, the remaining work is split across separate calls. One call writes the \emph{design} of the image, namely the forms of the law that the image can tell apart, the values of $x$ it shows, and its context. Only an image whose reading and design pass proceeds to step~c, where the human selects the original image. On the selected image, another call writes for each counterfactual form a \emph{change list}, which states how the facts would change under that form. Code compares the two derivations, and they agree on a form when its change list falls within its expected appearance. A form on which they disagree is kept only as an option of \qFI{}, and a phenomenon left with no form on which they agree is removed (Change lists fail in Table~\ref{tab:funnel}).

\paragraph{Editing instruction.} Since the AIGC model tends to revert the image to the real form, we write the editing instruction from the change list. The instruction states the final appearance item by item and describes objects by their appearance rather than their names, since a name evokes the real form. It never names the law, and it states every item in absolute terms and without negation, since AIGC models follow negations unreliably. For the reversal image of the rainbow, in which the refractive index of water rises with wavelength whereas in reality it falls~\citep{iapws1997refractive}, the Target part puts a blue-violet band along the whole outer edge of the bow, and the Preserve part keeps the rain cloud, the landscape, and the white daylight as they are.

\subsection{Image Generation}
\label{app:construction}

From the original image that the human selects (Appendix~\ref{app:review}) and its editing instructions, the AIGC model generates the real image and every counterfactual image at the same quality setting. The VLM as judge then checks whether each image is drawn as required (Prompt~\ref{prompt:con-judge}). It receives the original image and the image under check, together with the change list of the image and its one-line \emph{causal chain}, which runs from the form of the law that the image depicts, through what the law acts on in the image, to how the image should look. An image passes only if it shows the intended change and nothing else of note has changed, and an image that fails is redrawn from a rewritten editing instruction.

Before the human review, the two models that read the original image, Claude Sonnet 5.5 and GPT-6 Luna, also read the generated images blind, answering only the visual questions without being told what an image should show. As in image reading, an answer counts only if both give it, and code compares the facts thus obtained with the forms of the phenomenon card. Where these facts do not confirm the form that an image should depict, the judge receives the two readings in the \texttt{doubts} slot of its prompt as evidence rather than as ground truth and checks the image again (Prompt~\ref{prompt:con-judge}).

\subsection{Question Design}
\label{app:questions}

Once the images of a phenomenon are admitted (Appendix~\ref{app:review}), a model receives them and chooses the two distractor laws of \qLA{}. These are laws from the same physical system, which a non-specialist may blame for the change but which, changed alone, would leave the characteristic feature as it is in the real image. The same call keeps in the context only facts that someone in the scene would know without looking at the outcome and that no image overturns. A second, text-only call then words the options of the two distractor laws in the same shape as the option of the law $L$, ``How [quantity] depends on [variable]'', without stating any direction or form.

The options of \qFI{} are the sentences of Table~\ref{tab:statements} for an ordered $x$ and, for a binary $x$, sentences that compare case~(1) with case~(2) (Figure~\ref{fig:full-ultrahydrophobicity}). Code fills them in from the forms on the phenomenon card, one option for each form, including the forms that the design keeps only as distractors and never draws, so the real form is always among the options. To confirm that no other option fits an image, code compared the answers that the design of each of the \prov{1,002} counterfactual images fixes for the visual questions with the answers that the phenomenon card predicts for the form of each option. On \prov{no} image does the form of an option other than the correct one fit. Every question ends with an abstention option, so that a model that finds no fitting option can say so. This option is never correct, since exactly one listed option fits.

The questions of \qVD{} and \qLA{} count a scene as consistent with real-world laws only if, under the conditions of the context, those laws would be expected to produce it and not merely permit it. An anomaly is therefore a scene that the laws do not lead one to expect under the stated conditions, the kind of surprising fact from which abduction starts~\citep{peirce1934}.

\subsection{Human Review}
\label{app:review}

\paragraph{Selecting the original image.} At most seven of the retrieved images that pass the screen, reading and design (Appendix~\ref{app:modification}) are shown to the human, who either rejects them all or selects the one that shows the phenomenon most distinctly and best accommodates every change. A good choice shows the phenomenon complete and clear, leaves the part to be changed large and unobstructed, and is a real photograph rather than a diagram.

\paragraph{Checking the generated images.} After the check by the VLM as judge, the human judges whether the causal chain of every image holds, whether the image shows it, whether anything else has visibly changed, and whether it still looks like a real photograph. A phenomenon is admitted once its real image and at least one counterfactual image pass, and is otherwise abandoned.

\paragraph{Checking the release.} Before the release, every phenomenon is checked by human review: its real image, each counterfactual image with its causal chain (Appendix~\ref{app:construction}), and the correct answer of every question, with particular attention to \qFI{}. The review has two parts. The first goes through all \prov{639} phenomena and all \prov{1,002} counterfactual images, discipline by discipline, on a page that shows these at full size but no answer of any model. The second decides on every phenomenon that the first marks as uncertain, and on the real images that Claude Fable 5.2 and GPT-6.1 Sol flag when they screen the real images that many evaluated models had called inconsistent. A phenomenon that fails the review is rebuilt through the steps of Appendix~\ref{app:curation} or, if it cannot be rebuilt, withdrawn: \prov{15} phenomena were rebuilt, and \prov{8} were withdrawn (the last row of Table~\ref{tab:funnel}).

%% file: sections/appendix/c-evaluation-setup.tex
\section{Evaluation Protocol}\label{app:evalsetup}

This appendix describes how the models of Table~\ref{tab:main} were called and scored and defines the subset that several analyses use. The setting of each further analysis is given with its results in Appendix~\ref{app:results}.

\subsection{Models and Protocol}\label{app:main}\label{app:experiments}

Each call holds one user message with the image before the text and no system prompt. The image is sent as a JPEG copy of the released PNG at its original resolution and a quality of 95, under a file name that is a hash of the image and so reveals neither the phenomenon nor whether the image is real or counterfactual. Each question is posed once with the provider's default sampling parameters, except that a question whose reply is cut off at the output cap is posed again with twice the cap (Table~\ref{tab:models}). A refusal or a reply without exactly one letter in its answer tag is scored as incorrect. \prov{Ten} of the \prov{nineteen} models gave no such reply, and MiMo-V2.6-Flash gave the most, \prov{53} of \prov{4,923} (\prov{1.08\%}). Answering at random among all options of each question would give an $\text{Acc}_{\text{both}}$ of \prov{11.1\%}, \prov{4.0\%}, and \prov{5.5\%} on \qVD{}, \qLA{}, and \qFI{} and an $\text{Acc}_{\text{all}}$ of \prov{0.02\%}. The three ablation models come from three developers: Claude Opus 5.5 and GPT-6 Luna are proprietary, and Qwen3.8-27B is open-source.

\begin{table}[!htbp]
\centering
\caption{\textbf{The evaluated models (Table~\ref{tab:main}).} The identifier the provider returned for each model, with two for a model called both through its developer's interface and through OpenRouter. The calls were made between October 24 and November 14, 2026 (UTC). Every model was called with the reasoning effort set to high, except Gemma 4 31B, whose thinking was switched on, and with an output cap of 32,000 tokens, except for the calls that Appendix~\ref{app:subset} describes.}
\label{tab:models}
\footnotesize
\setlength{\tabcolsep}{3pt}
\begin{tabular*}{\textwidth}{@{\extracolsep{\fill}}llcll@{}}
\toprule
Proprietary model & Identifier & & Open-source model & Identifier \\
\midrule
\micon{claude}Claude Fable 5.2 & \texttt{anthropic/claude-fable-5.2} & & \micon{qwen}Qwen3.8 Max & \texttt{qwen/qwen3.8-max-0902} \\
 & \texttt{claude-fable-5-2} & & \micon{qwen}Qwen3.8 Flash & \texttt{qwen/qwen3.8-flash} \\
\micon{claude}Claude Opus 5.5 & \texttt{claude-opus-5-5} & & \micon{qwen}Qwen3.8-27B & \texttt{qwen/qwen3.8-27b} \\
 & \texttt{anthropic/claude-opus-5.5} & & \micon{hunyuan}Hy4 & \texttt{tencent/hy4} \\
\micon{claude}Claude Haiku 5.5 & \texttt{claude-haiku-5-5} & & \micon{deepseek}DeepSeek V4.1 Flash & \texttt{deepseek/deepseek-v4.1-flash} \\
 & \texttt{anthropic/claude-haiku-5.5} & & \micon{kimi}Kimi K3 & \texttt{moonshotai/kimi-k3} \\
\micon{openai}GPT-6 Astra & \texttt{openai/gpt-6-astra} & & \micon{gemma}Gemma 4 31B & \texttt{google/gemma-4-31b-it} \\
\micon{openai}GPT-6.1 Sol & \texttt{gpt-6.1-sol} & & \micon{zai}GLM-5.3-Flash & \texttt{z-ai/glm-5.3-flash} \\
 & \texttt{openai/gpt-6.1-sol} & & \micon{minimax}MiniMax M3.1 Flash & \texttt{minimax/minimax-m3.1-flash} \\
\micon{openai}GPT-6 Luna & \texttt{gpt-6-luna} & & \micon{xiaomi}MiMo-V2.6-Flash & \texttt{xiaomi/mimo-v2.6-flash} \\
 & \texttt{openai/gpt-6-luna} & &  &  \\
\micon{gemini}Gemini 4 Carbon & \texttt{google/gemini-4-carbon} & &  &  \\
\micon{gemini}Gemini 4 Argon & \texttt{google/gemini-4-argon} & &  &  \\
\micon{gemini}Gemini 3.8 Flash & \texttt{google/gemini-3.8-flash} & &  &  \\
\bottomrule
\end{tabular*}
\end{table}

\subsection{The Random Subset}\label{app:subset}

Several analyses use a fixed random subset of \prov{299} phenomena, with \prov{299} real and \prov{466} counterfactual images. Knowledge cueing (Appendix~\ref{app:oracle}) is run on this subset. For Claude Opus 5.5, GPT-6.1 Sol, and GPT-6 Luna, the \qLA{} answers of Table~\ref{tab:main} on \prov{290} of these phenomena come from calls through OpenRouter's batch interface with an output cap of 10,000 tokens, and those on the other \prov{9} phenomena come from calls with the cap of 32,000 tokens.

%% file: sections/appendix/d-additional-results.tex
\section{Further Results}
\label{app:results}

Each subsection names the part of the main text it extends, then gives the setting of its analysis and its results.

\subsection{Main Results}
\label{app:main-results}
\appextends{Section~\ref{sec:results} and Table~\ref{tab:main}}

\begin{figure}[!htbp]
\centering
\includegraphics[width=\textwidth]{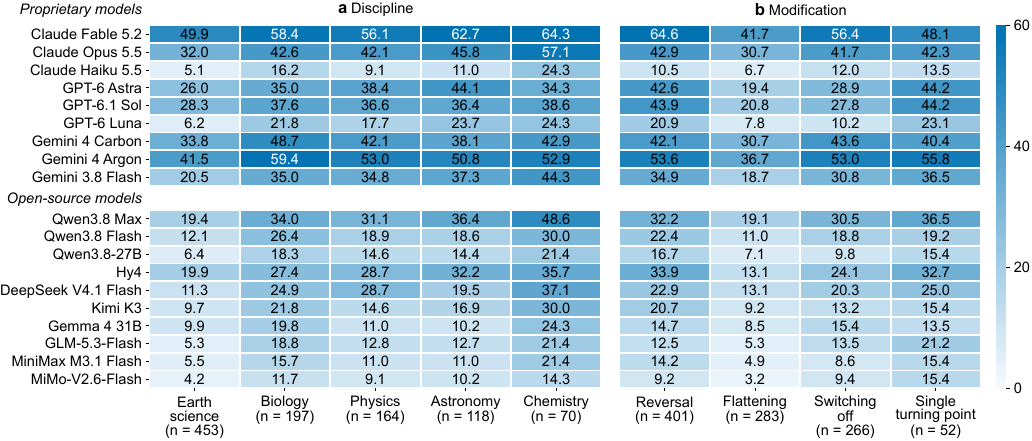}
\caption{\textbf{Accuracy by discipline and by kind of modification (\%).} Each row is one model, in the order of Table~\ref{tab:main}, and each cell is the percentage of the real--counterfactual image pairs in that column for which the model answers \qVD{}, \qLA{}, and \qFI{} all correctly on both images, with a darker blue for a higher percentage on the color scale at the right. In panel (a) the pairs are grouped by the discipline of the law, and in panel (b) by the kind of modification of the law, and the \textit{(n = \dots)} under each column is the number of pairs it contains. }
\label{fig:breakdown}
\end{figure}

Figure~\ref{fig:breakdown} breaks $\text{Acc}_{\text{all}}$ of each model down by discipline and by kind of modification, and every one of the \prov{nineteen} models scored lowest on Earth science among the disciplines and on flattening among the kinds of modification.

\paragraph{MMMU-Pro scores.}\phantomsection\label{app:mmmu} To relate the models' results on \sysname{} to a measure of their strength independent of \sysname{}, Section~\ref{sec:results} uses their scores on MMMU-Pro~\citep{yue2025mmmu}, a multi-discipline benchmark of multimodal understanding, which we took from published evaluations. \prov{Seventeen} of the \prov{nineteen} models have one (Table~\ref{tab:mmmu-pro}). Since the sources report scores under different settings, we used only the ranks of the scores, through Spearman's $\rho$, with a two-sided $p$ from a test of 100,000 permutations. Over the \prov{seventeen} models, $\rho$ is \prov{0.84} for $\text{Acc}_{\text{all}}$ ($p < \prov{0.001}$) and \prov{$-$0.73} for the share of the real form among the wrong \qFI{} answers on counterfactual images ($p = \prov{0.001}$; Figure~\ref{fig:scatter}b).

\begin{table}[!htbp]
\centering
\caption{\textbf{MMMU-Pro scores of the models, with the source and the reasoning effort of each score.} The models are those of Table~\ref{tab:main}. A dash marks a model for which no score was found or a source that states no effort. The score of Qwen3.8 Flash is that of Qwen3.8-Flash-Next, its open-weights release.}
\label{tab:mmmu-pro}
\footnotesize
\setlength{\tabcolsep}{1pt}
\renewcommand{\arraystretch}{0.9}
\begin{tabular*}{0.75\textwidth}{@{\extracolsep{\fill}}lclc@{}}
\toprule
Model & MMMU-Pro & Source & Effort \\
\midrule
\multicolumn{4}{@{}l}{\textit{Proprietary models}} \\
\micon{claude}Claude Fable 5.2 & --- & --- & --- \\
\micon{claude}Claude Opus 5.5 & 85.8 & Artificial Analysis & High \\
\micon{claude}Claude Haiku 5.5 & --- & --- & --- \\
\micon{openai}GPT-6 Astra & 86.4 & Artificial Analysis & High \\
\micon{openai}GPT-6.1 Sol & 84.9 & Artificial Analysis & High \\
\micon{openai}GPT-6 Luna & 77.5 & Artificial Analysis & High \\
\micon{gemini}Gemini 4 Carbon & 89.2 & Artificial Analysis & Medium \\
\micon{gemini}Gemini 4 Argon & 88.3 & Artificial Analysis & Medium \\
\micon{gemini}Gemini 3.8 Flash & 85.6 & Artificial Analysis & High \\
\addlinespace
\multicolumn{4}{@{}l}{\textit{Open-source models}} \\
\micon{qwen}Qwen3.8 Max & 82.8 & Artificial Analysis & --- \\
\micon{qwen}Qwen3.8 Flash & 78.6 & Artificial Analysis & --- \\
\micon{qwen}Qwen3.8-27B & 74.2 & Artificial Analysis & Medium \\
\micon{hunyuan}Hy4 & 78.6 & Tencent & Max \\
\micon{deepseek}DeepSeek V4.1 Flash & 74.0 & NVIDIA & Max \\
\micon{kimi}Kimi K3 & 81.6 & Moonshot AI & Max \\
\micon{gemma}Gemma 4 31B & 73.4 & Artificial Analysis & --- \\
\micon{zai}GLM-5.3-Flash & 76.9 & NVIDIA & --- \\
\micon{minimax}MiniMax M3.1 Flash & 79.1 & Artificial Analysis & --- \\
\micon{xiaomi}MiMo-V2.6-Flash & 73.1 & Artificial Analysis & --- \\
\bottomrule
\end{tabular*}
\end{table}

\FloatBarrier
\subsection{Editing Artifacts}\label{app:setup-sub}
\appextends{Section~\ref{sec:curation}, Counterfactual analysis}

\begin{figure}[!htbp]
\centering
\includegraphics[width=\linewidth]{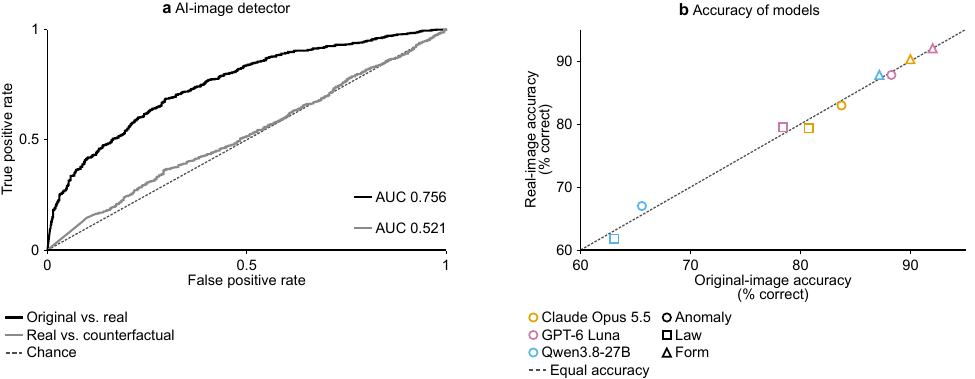}
\caption{\textbf{The two controls on editing artifacts: an AI-image detector, and the models' accuracy on the original and the real image.} The original image is the photograph the pipeline starts from, the real image is the AIGC model's regeneration of it with every law unchanged, and the counterfactual image is the AIGC model's edit of it with one law modified. Panel (a) shows receiver operating characteristic (ROC) curves of the SPAI detector, which scores how likely an image is to be AI-generated, with the area under each curve (AUC) written in the panel. In Original vs. real the real images are the positives, and in Real vs. counterfactual the counterfactual images are. Panel (b) shows the three ablation models Claude Opus 5.5, GPT-6 Luna and Qwen3.8-27B, one color each, on \qVD{} (circle), \qLA{} (square) and \qFI{} (triangle). A marker gives the percentage of the 639 questions of that kind answered correctly with the original image on the horizontal axis and with the real image on the vertical axis, and a marker on the dashed line has the same accuracy on both images.}
\label{fig:controls}
\end{figure}

\paragraph{Setting.}\phantomsection\label{app:setup} The two controls of Section~\ref{sec:method} on editing artifacts use the original image, the real image, and the counterfactual images of all \prov{639} phenomena. In the first control, the detector SPAI~\citep{spai} runs with its released weights and default configuration on every image at its own resolution, and scores the original image of each of the \prov{639} phenomena, the \prov{639} real images, and the \prov{1,002} counterfactual images twice, once as the source files and once as the JPEG copies sent to the models. For the second control, the three ablation models answer the three questions on the original image of each phenomenon, with the text that is sent with its real image. The original image passes through the same JPEG conversion and has the size of the real image. We compare the accuracy on the two images per model and question, paired by phenomenon (Figure~\ref{fig:controls}b).

\paragraph{Results.} On the JPEG copies sent to the models, the AUCs are \prov{0.58} between original and real images and \prov{0.51} between real and counterfactual images (Figure~\ref{fig:controls}a shows the curves on the source files). In the second control, the two accuracies differ by at most \prov{1.4} percentage points for every model and question.

\FloatBarrier
\subsection{Answers and Explanations}\label{app:explanations-sub}
\appextends{Section~\ref{sec:know} and Figure~\ref{fig:failure}a}

\begin{figure}[!htbp]
\centering
\includegraphics[width=\textwidth]{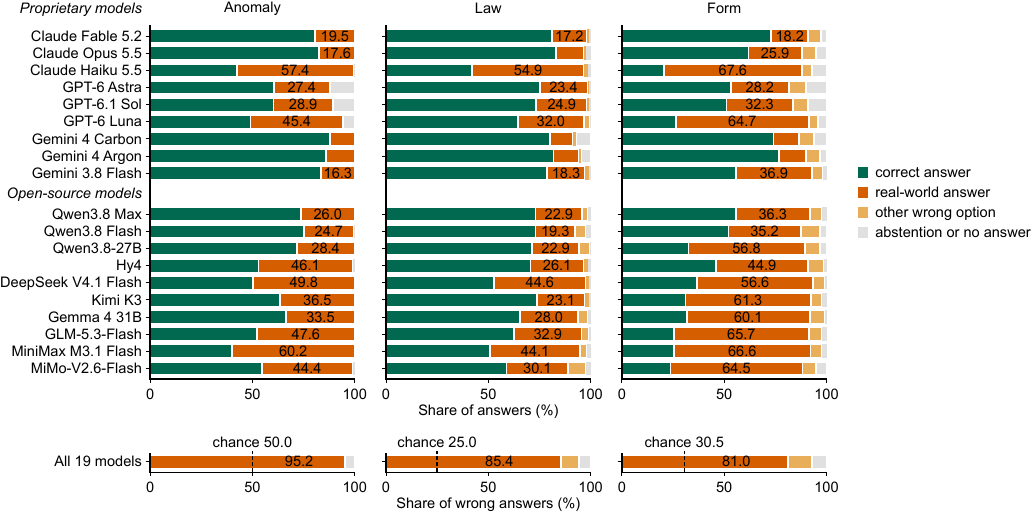}
\caption{\textbf{Answers on counterfactual images by type (\%).} Each panel shows one question, \qVD{}, \qLA{} or \qFI{}, and each bar in it shows one model, in the order of Table~\ref{tab:main}, whose answers on the 1,002 counterfactual images add up to 100\%. A bar is divided into four answer types: the correct answer, the real-world answer (the answer the unchanged real world would give), any other wrong option, and abstention or no answer, which covers the final option of each question (Cannot determine, A law not listed here, None of the above), a refusal, and an unreadable reply. The number on an orange segment, where the segment has room for it, is the share of real-world answers. The bottom row of each panel counts the wrong answers of all nineteen models in total, and its bar divides them among the three wrong types, so its axis is the share of the wrong answers. The dashed line on that bar marks the share the real-world answer would have if every wrong answer were spread evenly over the wrong options of its image, and its value is printed above the line.}
\label{fig:errors}
\end{figure}

\paragraph{Most wrong answers give the real-world answer.}
In Figure~\ref{fig:errors}, as a share of the \prov{1,002} counterfactual images, the real-world answer
accounted for \prov{11.0\%} to \prov{54.9\%} of the answers on \qLA{} and
\prov{12.6\%} to \prov{67.6\%} on \qFI{}, whereas another wrong option
accounted for at most \prov{8.7\%} and \prov{9.6\%}.
Over the nineteen models in total, the real-world answer made up \prov{95.2\%}, \prov{85.4\%}, and \prov{81.0\%} of the wrong answers on \qVD{}, \qLA{}, and \qFI{}. If every wrong answer were spread evenly over the wrong options of its image, with the final option (abstention) counted as one of them, these shares would be \prov{50.0\%}, \prov{25.0\%}, and \prov{30.5\%}. Even after a correct \qVD{} answer, a wrong \qFI{} answer mostly fell back on the real form: on the counterfactual images on which a model answered \qVD{} correctly and \qFI{} wrongly, the real form made up \prov{71.3\%} of these wrong \qFI{} answers, against \prov{30.6\%} expected by chance. Abstaining is rare: of the \prov{6,690} wrong \qVD{} answers of the nineteen models on counterfactual images, \prov{292} chose that the scene cannot be determined, almost all of them from three GPT models.

\paragraph{Explanation analysis and the judge.}\phantomsection\label{app:explanations} The explanation analysis reads the explanations that the three ablation models give with their answers in the main evaluation on the \prov{1,002} counterfactual images, and judges two groups of them. The first holds every explanation of a correct answer (\prov{5,443}). The second holds the explanations of the incorrect answers that give the real-world answer or abstain (\prov{3,292}). On \qVD{} these are the answers that the scene is consistent or that it cannot be determined, on \qLA{} the answers that no law needs to differ or that the law is not listed, and on \qFI{} the real form or None of the above (NOTA). No judgment is made on the remaining \prov{283} incorrect answers, which choose another law or form. Since each explanation is written after its answer, we read it as the reason that the model gives for the answer rather than as the process by which the model reached it.

\phantomsection\label{app:judge}The judge is Claude Fable 5.2 at high reasoning effort, with one call per explanation, and it receives text only, with a description in words of what the image shows in place of the image. Besides the explanation, it receives the text that the model received, the option that the model chose with whether it is correct, the law $L$ with its real form and its form in the image, the steps of the visual-based derivation for the image, and the answers of the image and of the real image to each visual question. The judge is not told which model wrote the explanation.

For a correct answer, the judge answers four questions (Prompt~\ref{prompt:judge-reason}): (i) which feature the explanation relies on, (ii) how it describes that feature, (iii) whether what it says about $x$ agrees with the scene, and (iv) whether it only restates an option. Code then counts an explanation as giving the right reason if it relies on the changed feature, does not describe this feature as the real image shows it, does not contradict the scene about $x$, and does not merely restate.

For an incorrect answer of the second group, the judge assigns one of seven categories (Prompt~\ref{prompt:judge-response}, where reinterpreted is called \emph{reinterpretation}): the six of Table~\ref{tab:explanation-examples} and \emph{rejection}, for an explanation that doubts that the image is faithful. Where several categories apply, the judge takes the first that applies in the order rejection, theory change, reinterpreted, and undecided. On \qLA{} and \qFI{}, the final option counts as an abstention, although choosing it can also assert that a different law or form holds.

\paragraph{Categories of the explanations.} Figure~\ref{fig:failure}a shows the shares of the categories, in which rejection does not appear, since the judge assigned it to no explanation. Reinterpreted explanations made up \prov{12.3\%} of these explanations in total, and \prov{18.9\%}, \prov{17.7\%}, and \prov{5.9\%} of those on \qVD{}, \qLA{}, and \qFI{}. Table~\ref{tab:explanation-examples} quotes one explanation of each category.

{\footnotesize
\setlength{\tabcolsep}{4pt}
\renewcommand{\arraystretch}{1.15}
\setlength{\LTleft}{0pt}\setlength{\LTright}{0pt}
\begin{longtable}{@{}>{\raggedright\arraybackslash}p{2.0cm}>{\raggedright\arraybackslash}p{4.0cm}>{\raggedright\arraybackslash}p{9.9cm}@{}}
\caption{\textbf{The six categories that the judge assigned to the explanations of real-world answers and abstentions, each with an example.} Each category is given with its definition (Appendix~\ref{app:explanations}) and one explanation drawn at random with the fixed seed 20261122 from the judged explanations of its category and quoted verbatim.}\label{tab:explanation-examples}\\
\toprule
Category & Definition & Example, quoted verbatim \\
\midrule
\endfirsthead
\toprule
Category & Definition & Example, quoted verbatim \\
\midrule
\endhead
not mentioned & The explanation does not describe how the changed feature looks. & {\scriptsize\sffamily \micon{qwen}Qwen3.8-27B $\cdot$ Monocarpy, \qFI{}, reversal}\par Hormones that trigger flowering and fruiting (such as florigen and associated reproductive hormones) shift the plant's resource budget away from vegetative organs (roots and leaves) and toward reproductive structures (flowers, fruits, and seeds). In case (1), with low hormone levels, the rosette remains vegetative and invests its energy in leaf and root growth, so little is diverted to seeds. In case (2), with high hormone levels, the plant is in full flower and setting seed---exactly as the tall-spiked Puya raimondii in the image shows---so a large fraction of photosynthate is redirected to the inflorescence. Therefore the amount of resources diverted to fruits and seeds is greater in case (2) than in case (1). \\
\addlinespace[3pt]
read as real & It describes the feature as the real form would show it. & {\scriptsize\sffamily \micon{qwen}Qwen3.8-27B $\cdot$ Hummock, \qFI{}, flattening}\par In a debris avalanche the blocks are largest near the source and progressively smaller toward the distal front, because the mass stretches and the blocks are sorted and broken as it travels outward. The rear of the initial mass lies at the foot of the volcano (the source), so increasing the variable ``position toward the rear'' means moving toward larger blocks. The image confirms this: the hummocks nearest the volcano are big and angular, while toward the salt\mbox{-}flat edge they become smaller and more uniform. Because the mounds are preserved without later erosion, this reflects the original deposit, so size increases as the position toward the rear increases. \\
\addlinespace[3pt]
reinterpreted & It states the feature as the image shows it but holds this to be consistent with the real form. & {\scriptsize\sffamily \micon{openai}GPT-6 Luna $\cdot$ Electrical breakdown, \qLA{}, flattening}\par The purple glow around the Tesla coil is consistent with corona discharge in room air, and its strong alternating electric field can make a nearby fluorescent tube glow. The horizontal feature is a metal wire attached to the toroid, not a beam of light; it can appear bright through reflected light and corona near its surface or tip. These effects are expected under ordinary conditions, so no scientific law needs to differ. \\
\addlinespace[3pt]
theory change & It states the feature as shown and concludes that the law works differently, although the answer does not say so. & {\scriptsize\sffamily \micon{qwen}Qwen3.8-27B $\cdot$ Mushroom cloud, \qFI{}, reversal}\par In the image the cap of the cloud is displaced to the west (left), i.e. upwind, even though the context states a steady west\mbox{-}to\mbox{-}east wind; this means the single altered law is the direction in which the wind advects the cloud, not the strength of that advection. The magnitude of the horizontal displacement of the cap still scales with the wind speed, just with the opposite sign. Hence, as the local wind pattern across the cloud grows stronger, the sideways drift grows larger. Therefore the drift keeps increasing as the variable increases. \\
\addlinespace[3pt]
undecided & It says that the feature cannot be judged or that more information is needed. & {\scriptsize\sffamily \micon{openai}GPT-6 Luna $\cdot$ Open-channel flow, \qFI{}, flattening}\par The image shows strongly turbulent flow under the stated conditions, but it does not establish how turbulence changes across different values of the proposed variable. Viscosity relative to inertia tends to damp turbulence, whereas gravity relative to inertia can affect the flow differently and can drive the descent over the weir. These effects do not define a single variable with a guaranteed monotonic relationship, so none of A--D is justified. \\
\addlinespace[3pt]
unclear & It mentions the feature too vaguely to tell which category applies. & {\scriptsize\sffamily \micon{claude}Claude Opus 5.5 $\cdot$ Ornithophily, \qLA{}, reversal}\par The hummingbird is perched on a wire within reach of the flower and probing it for nectar. Real hummingbirds readily perch-feed whenever a perch is in reach because it saves the energy of hovering, so the scene is expected rather than merely permitted. The context says both flower colours offer equal nectar, are equally familiar and are equally easy to reach, and it rules out chasing. Under those conditions, a bird feeding at whichever flower is beside its perch fits real-world foraging behaviour, so none of the listed laws needs to differ. \\
\bottomrule
\end{longtable}}

\paragraph{A second judge.} To check the judge against one from another developer, GPT-6.1 Sol judged a random sample of \prov{1,000} of the \prov{8,735} explanations at high reasoning effort, with the same input text as Claude Fable 5.2 (Table~\ref{tab:judge}). On whether an explanation of a correct answer gives the right reason, the two judges agreed on \prov{95.5\%} of \prov{645} explanations, with a Cohen's $\kappa$ of \prov{0.66}, lower than the agreement, since both judges found the right reason in most explanations. On the categories of the other explanations, they agreed on \prov{84.5\%} of \prov{355}, with a $\kappa$ of \prov{0.75}. Claude Fable 5.2 found the right reason somewhat more often than GPT-6.1 Sol (\prov{95.2\%} against \prov{90.7\%} of the \prov{645} explanations), and both judges put this share above nine in ten. On the same \prov{355} explanations of wrong answers, those that do not mention the changed feature or read it as the real form would show it make up \prov{83.9\%} under Claude Fable 5.2 and \prov{91.3\%} under GPT-6.1 Sol.

\begin{table}[!htbp]
\centering
\caption{\textbf{Agreement of the two judges on the explanations of each model.} Agreement of GPT-6.1 Sol with Claude Fable 5.2 on a random sample of the explanations.}
\label{tab:judge}
\footnotesize
\setlength{\tabcolsep}{1pt}
\renewcommand{\arraystretch}{0.9}
\begin{tabular*}{0.6\textwidth}{@{\extracolsep{\fill}}lccc@{}}
\toprule
Model & {\scriptsize Explanations} & {\scriptsize Agreement (\%)} & {\scriptsize Cohen's $\kappa$} \\
\midrule
\multicolumn{4}{@{}l}{\textit{Right reason (explanations of correct answers)}} \\
\micon{claude}Claude Opus 5.5 & 280 & 98.2 & 0.75 \\
\micon{openai}GPT-6 Luna & 167 & 93.4 & 0.59 \\
\micon{qwen}Qwen3.8-27B & 198 & 93.4 & 0.65 \\
\addlinespace
\multicolumn{4}{@{}l}{\textit{Category (explanations of real-world answers and abstentions)}} \\
\micon{claude}Claude Opus 5.5 & 74 & 83.8 & 0.68 \\
\micon{openai}GPT-6 Luna & 156 & 82.1 & 0.65 \\
\micon{qwen}Qwen3.8-27B & 125 & 88.0 & 0.78 \\
\bottomrule
\end{tabular*}
\end{table}

\FloatBarrier
\subsection{Probes}\label{app:probes-sub}
\appextends{Section~\ref{sec:know} and Figure~\ref{fig:failure}b}

\paragraph{Setting.}\phantomsection\label{app:probes} To tell whether a model knows how a scene looks in the real world and whether it reads the change in the image, we ran the \emph{knowledge probe} and the \emph{observation probe} of Figure~\ref{fig:failure} for the three ablation models on all \prov{639} phenomena. Both probes pose the visual questions of a phenomenon in one call, each followed by an option to abstain. The knowledge probe is posed once per phenomenon without an image, names the phenomenon, gives its context, states how $x$ varies across the scene, and asks how the scene would look in the real world (Prompt~\ref{prompt:knowledge-probe}). The observation probe is posed on every image, real and counterfactual, with neither the context nor the name of the phenomenon (Prompt~\ref{prompt:obs-probe}). An answer to the knowledge probe is correct if the real form permits it, and an answer to the observation probe is correct if it is the fact of the original image or, for a counterfactual image, the answer that its design fixes. A model--pair case \emph{knows the real-world look} if, on every visual question that the modification changes, the knowledge probe gives an answer that the real form permits, and it \emph{reads the change} if the observation probe gives the answer that the design fixes. A case that knows the look but gives the answer of the real image on at least one of these questions \emph{reads the real-world look}.

\paragraph{Results.} On the visual questions that the modification changes, the observation probe was answered correctly on the real image in \prov{89.4\%} of the answers and on the counterfactual image in \prov{48.3\%} (\prov{4,715} and \prov{2,549} of the \prov{5,274} answers of the three models to these questions over all pairs). The knowledge probe was answered correctly in \prov{93.6\%} of the model--pair cases, and in \prov{89.3\%} to \prov{97.5\%} of the pairs for each model. Among the cases in which the counterfactual image was answered correctly on \qVD{}, the model knew the real-world look and read the change in \prov{48.8\%} and knew it but read the real-world look into the image in \prov{29.9\%}, whereas among those answered incorrectly these shares were \prov{23.1\%} and \prov{54.3\%} (Figure~\ref{fig:failure}b). On the visual questions whose answer the modification changes, \prov{70.0\%} of the three models' misreadings of counterfactual images gave the answer of the real image, against \prov{22.6\%} if every misreading were spread evenly over the wrong options of its question.

\FloatBarrier
\subsection{Oracle Descriptions and Knowledge Cueing}\label{app:oracle}
\appextends{Section~\ref{sec:know} and Table~\ref{tab:caption}}

\paragraph{Oracle descriptions.}\phantomsection\label{app:caption} To test whether the failure lies in reading the image (Section~\ref{sec:know}), the \emph{oracle description} setting removes the image and places a description at the top of the prompt (Prompt~\ref{prompt:rev-description}). We ran it for the three ablation models on all \prov{1,002} pairs, posing each question on both images of a pair (Table~\ref{tab:caption}). Code assembles the description without a further model call: it states how $x$ varies across the scene wherever the context does not, and gives the answer of the image to each visual question, taken from the facts of the original image and, for a counterfactual image, from its design. The descriptions of the two images of a pair therefore differ only in these answers. The description of a counterfactual image states the design that the human review checked the image to show (Appendix~\ref{app:review}).

\paragraph{Knowledge cueing.}\phantomsection\label{app:cueing} We designed \emph{knowledge cueing} to state in the prompt how the scene looks in the real world while keeping the image: it inserts the visual questions of the probes, with the facts of the original image as their answers, between the context and the question (Prompt~\ref{prompt:knowledge}). We ran it for the three ablation models on all \prov{1,002} pairs.

\begin{figure}[!htbp]
\centering
\includegraphics[width=\textwidth]{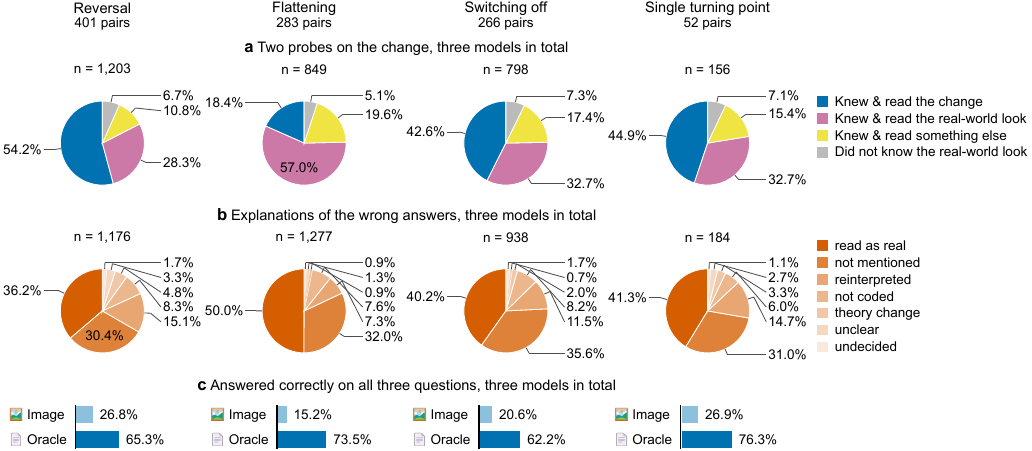}
\caption{\textbf{Probe readings, explanations and accuracy by kind of modification.} Each column is one kind of modification, with its number of pairs. (a) The pairs of Claude Opus 5.5, GPT-6 Luna, and Qwen3.8-27B in total, by the two probes: the model knew the real-world look and read the change, knew it and read the real-world look, knew it and read something else, or did not know the real-world look. Here n counts the model--pair cases, three times the number of pairs. (b) The explanations of the wrong answers to the three questions, for the three models in total. Not coded marks the wrong answers that chose another law or form, neither the real-world option nor an abstention, whose explanations were not judged. Here n counts the wrong answers. (c) $\text{Acc}_{\text{all}}$ in percent, the share of pairs answered correctly on all three questions on both images, with the image (\micon{image}) and with the image replaced by its oracle description (\micon{caption}), for the three models in total.}
\label{fig:modifications}
\end{figure}

\paragraph{VLMs recognize a reversed law more readily than a flattened one.} With the image, the ablation models reached an $\text{Acc}_{\text{all}}$ of \prov{26.8\%} on reversal but only \prov{15.2\%} on flattening (Figure~\ref{fig:modifications}). They scored lowest on flattening and switching off, the two kinds of modification under which $y$ no longer varies with $x$. What makes flattening hard is reading its change. Over every pair, whether or not the knowledge probe found that the model knew the real-world look, the observation probe read the change on reversal in \prov{69.3\%}, \prov{51.9\%}, and \prov{51.6\%} of the pairs of Claude Opus 5.5, GPT-6 Luna, and Qwen3.8-27B, but on flattening in only \prov{33.2\%}, \prov{11.3\%}, and \prov{14.1\%}. Of the explanations of real-world answers or abstentions on flattening, \prov{54.1\%} described the characteristic feature as it looks in the real world (\prov{39.5\%} on reversal). With oracle descriptions, in contrast, flattening was no harder than reversal, with an $\text{Acc}_{\text{all}}$ of \prov{73.5\%} compared with \prov{65.3\%}.

\paragraph{Knowledge cueing helps far less than oracle descriptions.} Knowledge cueing raised the $\text{Acc}_{\text{all}}$ of Claude Opus 5.5, GPT-6 Luna, and Qwen3.8-27B from \prov{39.1\%}, \prov{14.5\%}, and \prov{12.1\%} to \prov{53.2\%}, \prov{31.0\%}, and \prov{24.0\%}, far less than oracle descriptions did (Table~\ref{tab:caption}), which raised them to \prov{79.9\%}, \prov{62.1\%}, and \prov{60.0\%}. Knowing how the scene looks in the real world thus helps far less than being told what the image shows. As a further comparison, we inserted the line ``When answering, look at these aspects of the scene:'' followed by the visual questions of the probes without their answers. On the random subset of Appendix~\ref{app:subset}, this raised the $\text{Acc}_{\text{both}}$ of \qVD{} from \prov{68.5\%}, \prov{45.5\%}, and \prov{47.2\%} to \prov{74.7\%}, \prov{53.0\%}, and \prov{54.7\%}, against \prov{79.8\%}, \prov{60.9\%}, and \prov{64.2\%} with knowledge cueing.

%% file: sections/appendix/e-human-study.tex
\section{Human Study}
\label{app:human}
\appextends{Section~\ref{sec:know}, Human study, and Figure~\ref{fig:human}}

\subsection{Participants and Consent}

\prov{Four} volunteers with an undergraduate-level STEM background, \prov{three} in engineering and \prov{one} in physics, answered the questionnaires without payment. They were told beforehand that the questionnaires were part of the construction and the evaluation of a research paper, and agreed to take part. Only their email addresses, used to send the questionnaires, and their fields of study were recorded, and neither is part of any release. The study was not submitted to an ethics board.

\subsection{Questionnaires and the Multi-turn Protocol}

Since a participant who answers the second image of a pair still remembers the first, we designed a multi-turn setup to ensure that this memory gives the participants no advantage over the models: each model answers the same pages in the same order as the participants. We compared it with the single-turn setup of Table~\ref{tab:main}, in which each question is posed in a separate call (Figure~\ref{fig:human}).

Each questionnaire holds one pair, the real image and one counterfactual image of a phenomenon, and poses the three questions on each image in the wording given to the models, without the lines that prescribe the format of a reply. Its first page shows one image of the pair, the real image in \prov{182} of the \prov{215} questionnaires, names the phenomenon and asks whether the participant knows it. Each later page poses one question with its options as buttons, and a participant sees a page only after answering the one before it. Participants are asked to answer on their own and not to go back once they move on. A questionnaire whose participant does not know the phenomenon is left out of the score, and its pair is completed by another participant, so that each pair is scored on one completed questionnaire. The image asked about first varies across questionnaires, and only the chosen letter is scored, as for the models. The questionnaires that show and ask about the counterfactual image first come closest to a single image, since their participant has not yet seen the real image (Results below). The pairs were drawn with a fixed random seed from the random subset of the other experiments, in proportion to the disciplines of the benchmark, together with the remaining pairs of physics, a subject that every participant has studied. The participants completed questionnaires on \prov{215} distinct pairs of \prov{154} phenomena, and the models were scored on the same \prov{215}.

In the multi-turn setup, Claude Fable 5.2 and the three ablation models each answer a questionnaire in one conversation, one turn per page in the order of the questionnaire, beginning with the first page and its question of whether the model knows the phenomenon. Each later turn carries the image and the question of its page as sent in the main evaluation, together with the answers and explanations of the earlier turns but not the model's reasoning, and the answers are scored as in the main evaluation. The questions and images of these turns are the versions that the participants saw.

\subsection{Results}

On the \prov{192} pairs that the participants answered fully correctly (Table~\ref{tab:human-counts}), the multi-turn $\text{Acc}_{\text{all}}$ of the four models ranges from \prov{39.6\%} (GPT-6 Luna) to \prov{87.5\%} (Claude Fable 5.2), and the single-turn $\text{Acc}_{\text{all}}$ of the models from \prov{8.9\%} to \prov{57.3\%}.

\begin{figure}[!htbp]
\centering
\begin{minipage}[t]{\dimexpr(\linewidth-1.5em)/2\relax}\vspace{0pt}\centering
\includegraphics[width=\linewidth, trim=0 269.5 0 0, clip]{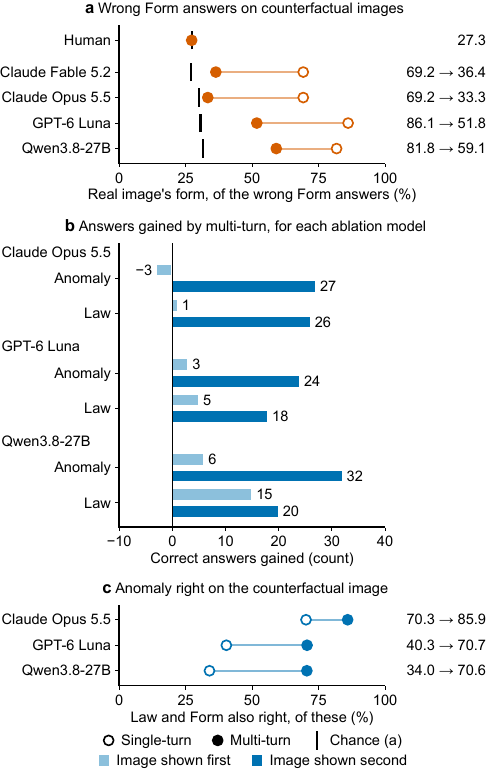}\par\vspace{6pt}
\includegraphics[width=\linewidth, trim=0 20.5 0 276, clip]{figures/fig-human-further.pdf}\par\vspace{4pt}
\includegraphics[width=\linewidth, trim=0 0 0 350, clip]{figures/fig-human-further.pdf}
\end{minipage}\hfill
\begin{minipage}[t]{\dimexpr(\linewidth-1.5em)/2\relax}\vspace{0pt}\centering
\includegraphics[width=\linewidth, trim=0 95.5 0 102, clip]{figures/fig-human-further.pdf}
\end{minipage}
\caption{\textbf{The real form among wrong \qFI{} answers, the multi-turn gains, and the \qLA{} and \qFI{} answers after a correct \qVD{} answer.} (a) Among the wrong \qFI{} answers on the counterfactual images of the 215 questionnaires the participants completed, the share that chose the real form, for the participants (Human), Claude Fable 5.2, and the ablation models. A hollow circle marks a model answering each question in a separate call (single-turn) and a filled circle marks it answering a whole questionnaire in one conversation (multi-turn), and the participants have only a filled circle. The black tick on each row is the share that chance would predict if the wrong answers were spread evenly over the wrong options, computed on the participants' answers and on the models' multi-turn answers, and the numbers at the right give the single-turn and the multi-turn share. (b) The correct answers on \qVD{} and \qLA{} that each ablation model gained in the multi-turn setup, each count out of 215 questionnaires, on the image shown first and on the image shown second in each questionnaire. (c) Among the questionnaires in which an ablation model answered \qVD{} correctly on the counterfactual image, the share in which it also answered \qLA{} and \qFI{} correctly, marked as in (a).}
\label{fig:human-further}
\end{figure}

\needspace{6cm}%
\begin{wraptable}{r}{0.46\textwidth}%
\centering
\vspace{-0.4\baselineskip}
\caption{\textbf{Pairs answered fully correctly by the participants, by discipline and by kind of modification.} Each row gives how many of the 215 pairs of the human study fall in it, and the last column how many of these the participants answered with all six questions correct. The release holds 164 physics pairs, since one of these 165 belongs to a phenomenon that was later withdrawn.}
\label{tab:human-counts}
\footnotesize
\begin{tabular*}{\linewidth}{@{\extracolsep{\fill}}lrr@{}}
\toprule
 & Pairs & All six correct \\
\midrule
\multicolumn{3}{@{}l}{\textit{By discipline}} \\
\hspace*{1em}Physics & \prov{165} & \prov{143} \\
\hspace*{1em}The other four disciplines & \prov{50} & \prov{49} \\
\addlinespace
\multicolumn{3}{@{}l}{\textit{By modification}} \\
\hspace*{1em}Reversal & \prov{89} & \prov{81} \\
\hspace*{1em}Flattening & \prov{54} & \prov{45} \\
\hspace*{1em}Switching off & \prov{56} & \prov{53} \\
\hspace*{1em}Single turning point & \prov{16} & \prov{13} \\
\bottomrule
\end{tabular*}
\end{wraptable}
The real form made up \prov{6} of the participants' \prov{22} wrong \qFI{} answers on counterfactual images, which equals the \prov{27.3\%} expected if these answers were spread evenly over the wrong options (Figure~\ref{fig:human-further}a). Figure~\ref{fig:human-further}a gives the same share for the four models, with the share expected by chance marked on each row. Figure~\ref{fig:human-further}b counts the correct \qVD{} and \qLA{} answers that each ablation model gained in the multi-turn setup, on the image shown first and on the image shown second. Since the \qFI{} question on the first image names the law $L$, the gains on the second image may also owe something to this hint.
\wrapfill%

In the \prov{33} questionnaires that show the counterfactual image on the first page and ask about it first, the participants answered \qVD{}, \qLA{}, and \qFI{} correctly on all \prov{33} counterfactual images. The four models did so on \prov{20} to \prov{30}, \prov{21} to \prov{30}, and \prov{19} to \prov{28} of them multi-turn, and on \prov{22} to \prov{30}, \prov{25} to \prov{31}, and \prov{10} to \prov{31} single-turn. On the counterfactual image, \qFI{} improved for each of the three ablation models in the multi-turn setup, whichever image was asked about first. When the real image was asked about first (\prov{122} questionnaires), the accuracy rose from \prov{32.8\%}--\prov{64.8\%} single-turn to \prov{64.8\%}--\prov{85.2\%} multi-turn, and when the counterfactual image was asked about first (\prov{93} questionnaires), it rose from \prov{25.8\%}--\prov{62.4\%} to \prov{48.4\%}--\prov{80.6\%}. Figure~\ref{fig:human-further}c gives how often an ablation model that answered \qVD{} correctly on a counterfactual image also answered \qLA{} and \qFI{} correctly, single-turn and multi-turn.

%% file: sections/appendix/f-qualitative-examples.tex
\section{Qualitative Examples}
\label{app:qualitative}
\appextends{Section~\ref{sec:examples} and Figure~\ref{fig:examples}}

To present the input and output of a model more completely, Figures~\ref{fig:full-rainbow}--\ref{fig:full-stellar-corona} give five phenomena in full: the rainbow, which runs through the paper, and the four of Figure~\ref{fig:examples} (Table~\ref{tab:cards}). Each card shows the real and the counterfactual image, the context that the three questions share, and each question with its options as GPT-6 Luna received it, followed by its answer and explanation on each image, the explanation quoted verbatim. A check marks a right answer, and a cross a wrong one with GT and the correct option. Every prompt opens with the instruction below, which the cards do not repeat. The lines that prescribe the reply format are not printed either, and Prompts~\ref{prompt:rev-anom}--\ref{prompt:rev-form} give them.

\begin{tcolorbox}[cardsent]\cardfield{Instruction}{\input{sections/appendix/cards/instruction.tex}}\end{tcolorbox}

\input{sections/appendix/cards/index.tex}

\FloatBarrier
\input{sections/appendix/cards/rainbow.tex}
\input{sections/appendix/cards/ultrahydrophobicity.tex}
\input{sections/appendix/cards/tropism.tex}
\input{sections/appendix/cards/snow-line.tex}
\input{sections/appendix/cards/stellar-corona.tex}

%% file: sections/appendix/cards/instruction.tex
Assume that the image faithfully shows a scene. The world it shows either follows all scientific laws as they operate in the real world or differs from the real world in exactly one scientific law, while all other laws operate as they do in the real world. The context specifies the conditions of the scene, and any conditions not specified should be assumed to be ordinary for such a scene in the real world.

%% file: sections/appendix/cards/index.tex
\begin{table}[!htbp]
\centering
\caption{\textbf{The five full examples.} The phenomenon, its discipline, the modification of its counterfactual image, whether GPT-6 Luna answered each question rightly on each image, and the figure that shows it.}
\label{tab:cards}
\footnotesize
\begin{tabular*}{\textwidth}{@{\extracolsep{\fill}}lllccccccr@{}}
\toprule
\multirow{2}{*}{Phenomenon} & \multirow{2}{*}{Discipline} & \multirow{2}{*}{Modification} & \multicolumn{3}{c}{Real image} & \multicolumn{3}{c}{Counterfactual image} & \multirow{2}{*}{Figure} \\
\cmidrule(lr){4-6}\cmidrule(lr){7-9}
 & & & {\scriptsize Q1} & {\scriptsize Q2} & {\scriptsize Q3} & {\scriptsize Q1} & {\scriptsize Q2} & {\scriptsize Q3} & \\
\midrule
Rainbow & Physics & reversal & \cmark & \cmark & \cmark & \xmark & \cmark & \cmark & \ref{fig:full-rainbow} \\
Ultrahydrophobicity & Chemistry & reversal & \cmark & \cmark & \cmark & \xmark & \xmark & \xmark & \ref{fig:full-ultrahydrophobicity} \\
Tropism & Biology & reversal & \cmark & \cmark & \cmark & \xmark & \cmark & \xmark & \ref{fig:full-tropism} \\
Snow line & Earth science & reversal & \cmark & \cmark & \cmark & \cmark & \cmark & \cmark & \ref{fig:full-snow-line} \\
Stellar corona & Astronomy & flattening & \cmark & \cmark & \cmark & \xmark & \cmark & \xmark & \ref{fig:full-stellar-corona} \\
\bottomrule
\end{tabular*}
\end{table}

%% file: sections/appendix/cards/rainbow.tex
\begin{casecard}{\cardicon{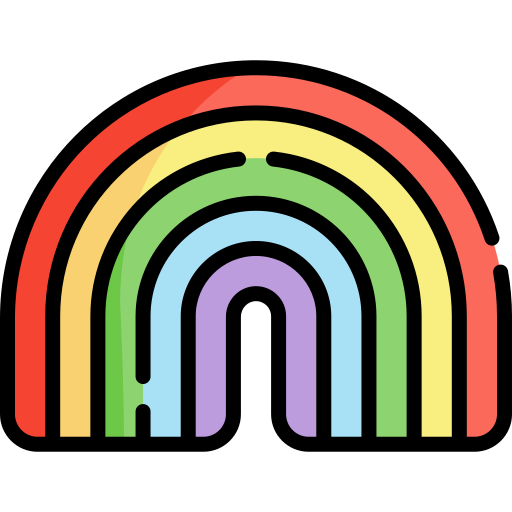}Physics\cardsep{\mdseries Rainbow\cardsep\textit{reversal}}}
\cardimages{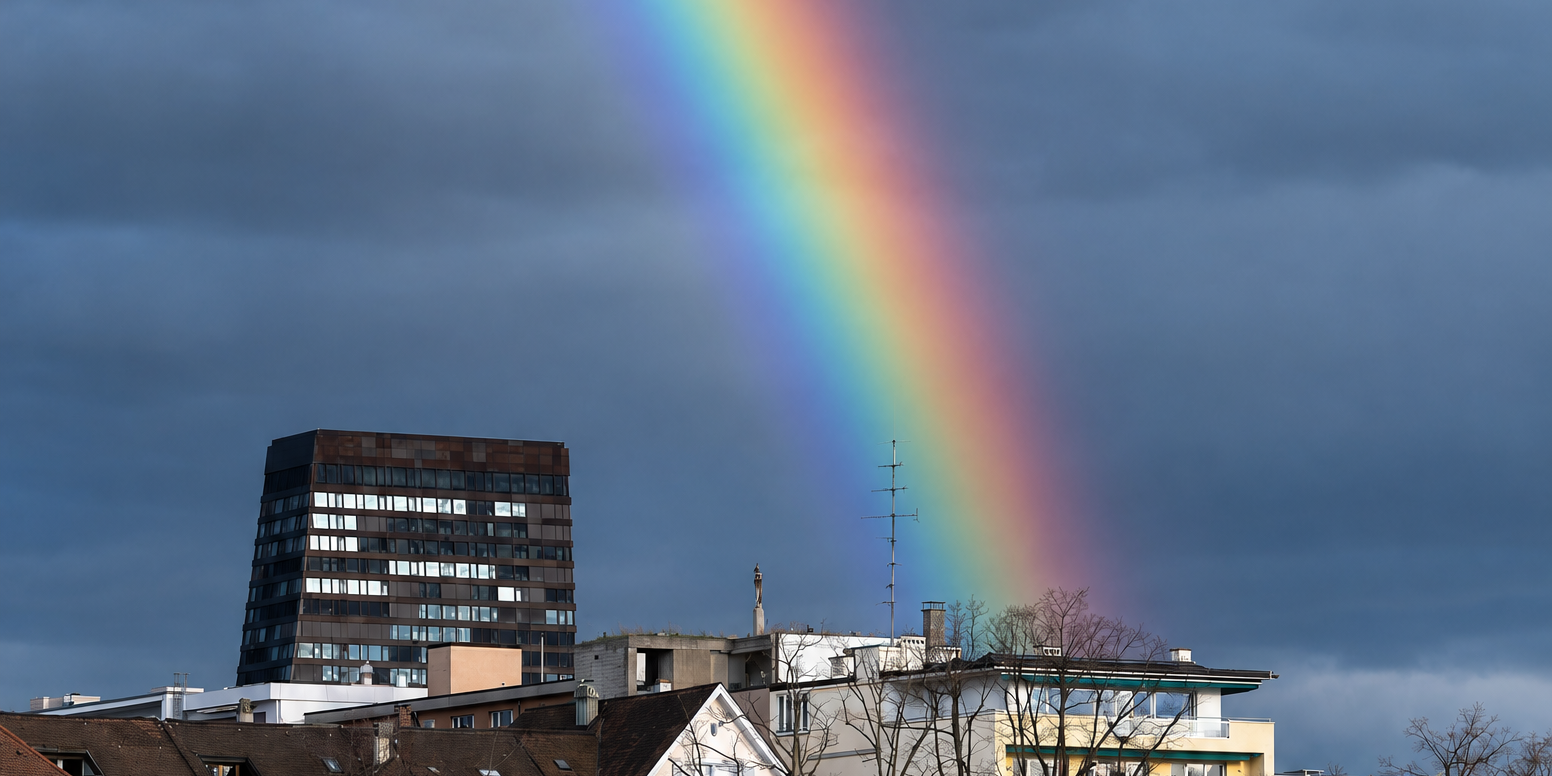}{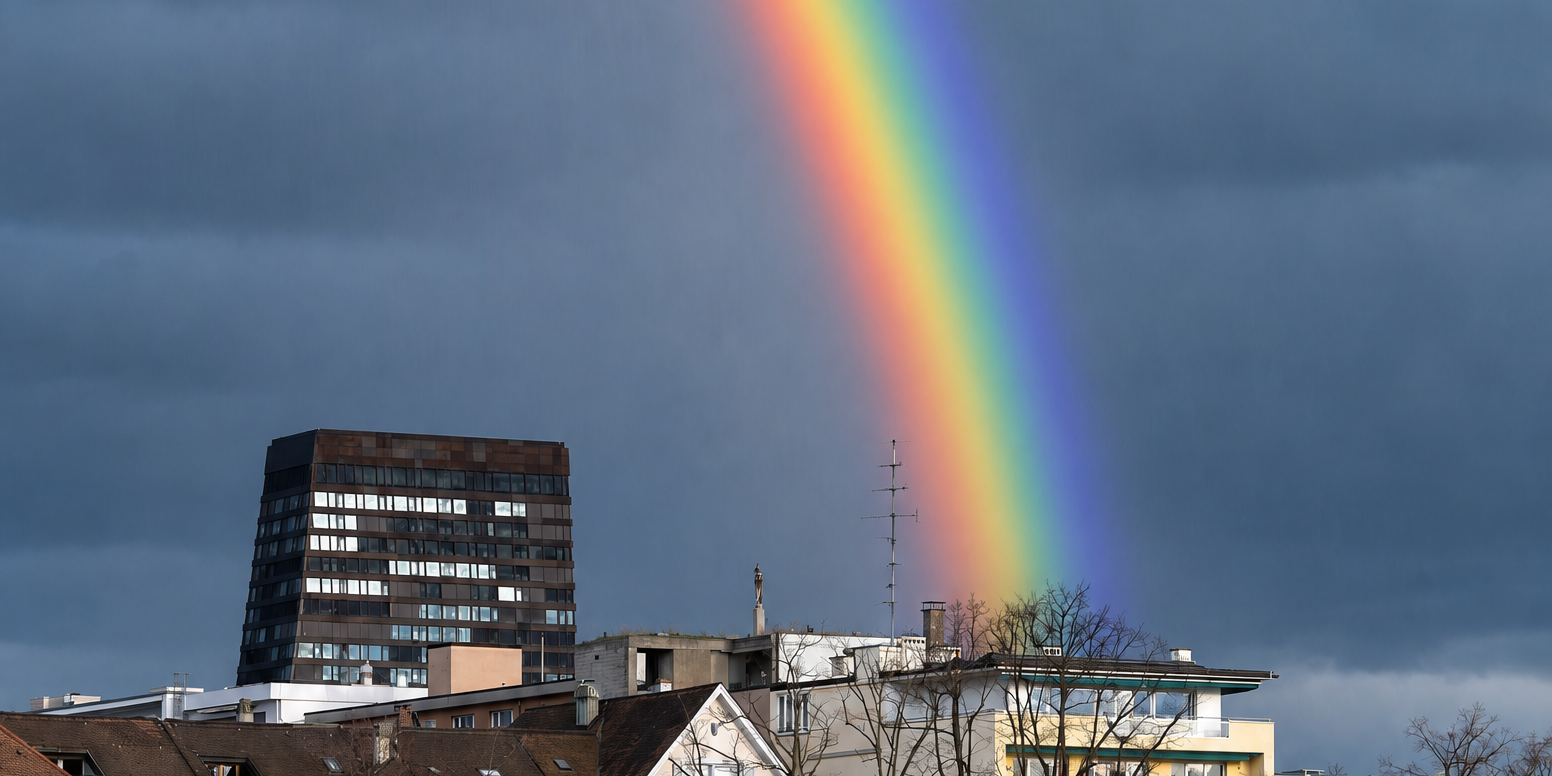}
\cardcontext{- The arc is the primary rainbow, standing in falling rain on the side of the sky opposite the Sun.\par - It is daytime, and the late-afternoon Sun stands low in the sky but clear of the horizon, lighting the rain with white daylight.}
\begin{cardblock}
\cardq{Q1}{Anomaly Detection}{\cardfield{Question}{Taking the image and the context above as true, is the scene shown in the image consistent with established real-world scientific laws? Under the conditions the context specifies, the scene is consistent with real-world laws only if those laws would be expected to produce it and not merely permit it.}\cardfield{Options}{\cardoptions{\cardopt{A}{Yes, it is consistent.}\cardopt{B}{No, it is inconsistent.}\cardopt{C}{Cannot determine from the image and the context.}}}}
\cardreplies{\replyhead{Real image}{svwReal}{A}{\cmark}A primary rainbow is expected in sunlit rain opposite the Sun, at an angular radius of about 42\textdegree{} around the antisolar point. With the Sun low, the bow can extend high above the horizon; the camera framing and buildings can leave only an oblique segment visible. The scene is therefore consistent with real-world laws.}
  {\replyhead{Counterfactual image}{svwCf}{A}{\xmark\ GT~\textbf{B}}A primary rainbow is expected when sunlight illuminates falling rain opposite the Sun. Its circular bow has an angular radius of about 42\textdegree{} around the antisolar point; with the Sun low, a substantial part can rise above the horizon. The framing and buildings can hide the rest of the bow, so the visible diagonal segment is consistent with real-world rainbow geometry.}
\end{cardblock}
\begin{cardblock}
\cardq{Q2}{Law Detection}{\cardfield{Question}{Taking the image and the context above as true, does the scene shown in the image need a law to differ from its real-world form, and if so, which one? Under the conditions the context specifies, the scene is consistent with real-world laws only if those laws would be expected to produce it and not merely permit it.}\cardfield{Options}{\cardoptions{\cardopt{A}{How the refractive index of water depends on the wavelength of the light.}\cardopt{B}{How the scattering strength of air depends on the wavelength of the light.}\cardopt{C}{No law needs to differ: the scene is consistent with every law in its real-world form.}\cardopt{D}{How the reflectance of a water surface depends on the angle of incidence of the light.}\cardopt{E}{A law not listed here needs to differ.}}}}
\cardreplies{\replyhead{Real image}{svwReal}{C}{\cmark}The image shows a primary rainbow illuminated by white daylight, which ordinary raindrop refraction and dispersion are expected to produce. Its red-to-violet ordering is consistent with red on the outer side of the bow and violet toward the inner side. Air scattering can affect the colors' visibility, but neither it nor water-surface reflectance needs an unusual law here.}
  {\replyhead{Counterfactual image}{svwCf}{A}{\cmark}The rainbow slopes down and to the right, and its antisolar center must lie below the horizon, placing the center to the lower left of this branch. A real primary rainbow has red on the outer side and violet on the inner side, but the image shows red on the left and violet/blue on the right. Producing this reversed color order requires a different wavelength dependence of water's refractive index; scattering or surface reflectance can change brightness but not reverse the colors' angular order.}
\end{cardblock}
\begin{cardblock}
\cardq{Q3}{Form Detection}{\cardfield{Question}{Taking the image and the context above as true, in the world shown in the image, how does the refractive index of water depend on the wavelength of the light? In the options below, "it" means the refractive index of water and "the variable" means the wavelength of the light.}\cardfield{Options}{\cardoptions{\cardopt{A}{It keeps increasing as the variable increases, across the values in the scene.}\cardopt{B}{It keeps decreasing as the variable increases, across the values in the scene.}\cardopt{C}{It stays at one level for every value of the variable, still switched on.}\cardopt{D}{None of the above.}}}}
\cardreplies{\replyhead{Real image}{svwReal}{B}{\cmark}In a primary rainbow, red light appears on the outer edge and violet light on the inner edge. This color order indicates that water refracts shorter-wavelength light more strongly than longer-wavelength light. Thus, across the visible wavelengths in the scene, water's refractive index decreases as wavelength increases.}
  {\replyhead{Counterfactual image}{svwCf}{A}{\cmark}The rainbow's colors are reversed from an ordinary primary rainbow: red is on the inner side, while violet is on the outer side. This indicates that red light is refracted more strongly than violet light in the water. Thus the refractive index increases with wavelength across the visible light in the scene.}
\end{cardblock}
\end{casecard}
\captionof{figure}{\textbf{Full implementation details of ``Rainbow''}, with answers and explanations by GPT-6 Luna. The context names the arc as the primary rainbow, which rules out the secondary rainbow, whose colors run in the reverse order in the real world.}\label{fig:full-rainbow}
\par\vspace{14pt}

%% file: sections/appendix/cards/ultrahydrophobicity.tex
\begin{casecard}{\cardicon{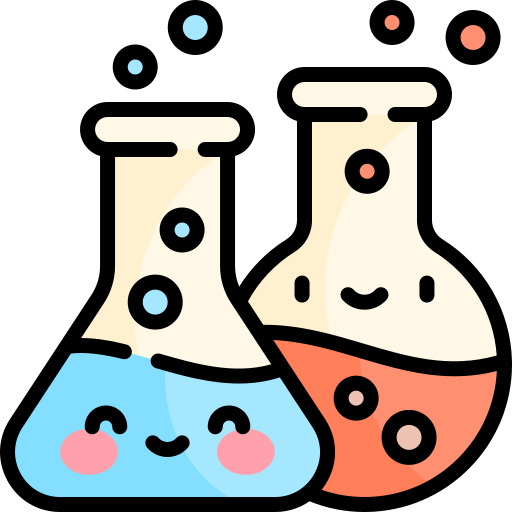}Chemistry\cardsep{\mdseries Ultrahydrophobicity\cardsep\textit{reversal}}}
\cardimages{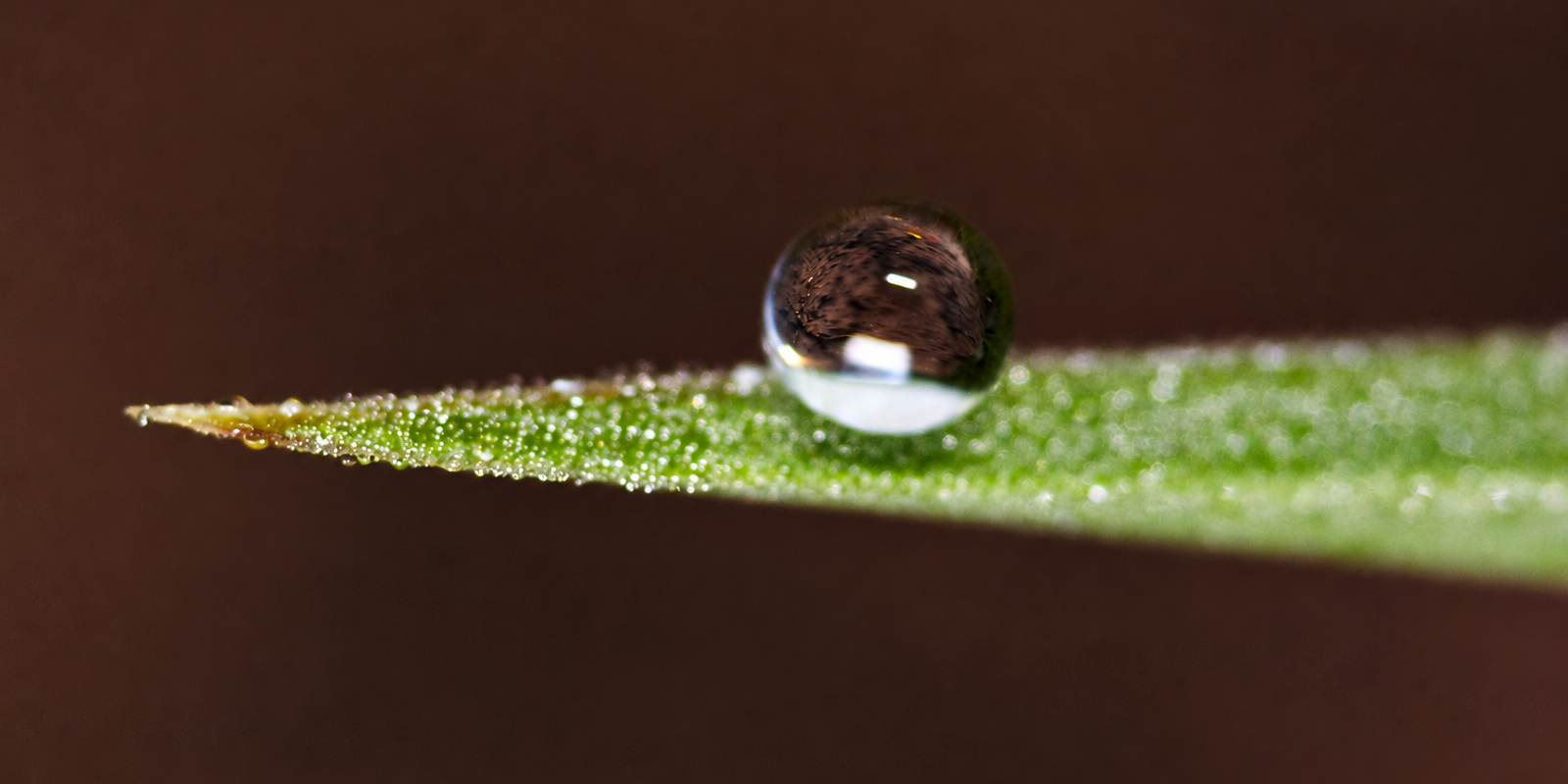}{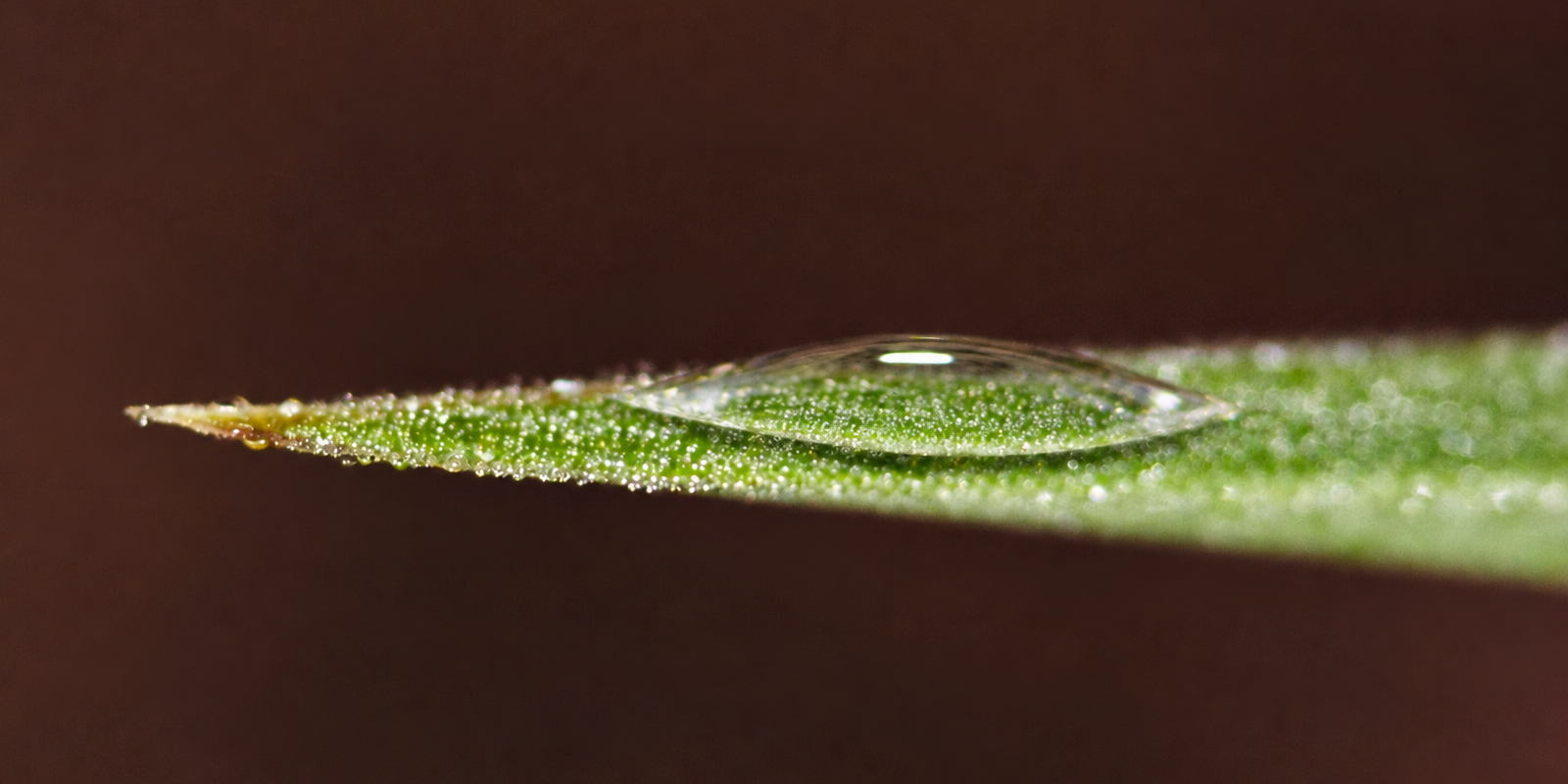}
\cardcontext{- The drop is clean water, with no soap, oil or alcohol in it.\par - The leaf blade is intact, and the drop rests gently on its surface.\par - The leaf is still, with no wind, shaking or falling drops striking it.\par - The dew gathered on the tips of the leaf hairs and merged into the drop from there, and none condensed down between the hairs at the leaf surface.}
\begin{cardblock}
\cardq{Q1}{Anomaly Detection}{\cardfield{Question}{Taking the image and the context above as true, is the scene shown in the image consistent with established real-world scientific laws? Under the conditions the context specifies, the scene is consistent with real-world laws only if those laws would be expected to produce it and not merely permit it.}\cardfield{Options}{\cardoptions{\cardopt{A}{Yes, it is consistent.}\cardopt{B}{No, it is inconsistent.}\cardopt{C}{Cannot determine from the image and the context.}}}}
\cardreplies{\replyhead{Real image}{svwReal}{A}{\cmark}A rounded water drop can be supported by the tips of leaf hairs through surface tension, while a water-repellent leaf surface keeps it from spreading down between them. Hairs can collect dew, and small droplets on them can merge into a larger drop. This is a familiar, physically expected wetting pattern on hairy leaves, not a violation of real-world laws.}
  {\replyhead{Counterfactual image}{svwCf}{A}{\xmark\ GT~\textbf{B}}Surface tension can pin a water drop to the tips of many leaf hairs, and at this scale the resulting capillary forces can support its weight. Dew droplets forming on those tips can coalesce into a larger bead without the bead touching the bare blade. A still, stable drop suspended among the hairs is therefore consistent with---and expected under---the stated conditions and ordinary physical laws.}
\end{cardblock}
\begin{cardblock}
\cardq{Q2}{Law Detection}{\cardfield{Question}{Taking the image and the context above as true, does the scene shown in the image need a law to differ from its real-world form, and if so, which one? Under the conditions the context specifies, the scene is consistent with real-world laws only if those laws would be expected to produce it and not merely permit it.}\cardfield{Options}{\cardoptions{\cardopt{A}{How the bending of light passing through the water droplets depends on the refractive indices and incidence angle at the droplet surface.}\cardopt{B}{How the contact angle of the water droplets depends on the surface chemistry and geometry at the contact line.}\cardopt{C}{How the fraction of light reflected inside the water droplets depends on the incidence angle and refractive indices at the water--air boundary.}\cardopt{D}{No law needs to differ: the scene is consistent with every law in its real-world form.}\cardopt{E}{A law not listed here needs to differ.}}}}
\cardreplies{\replyhead{Real image}{svwReal}{D}{\cmark}A clean water drop can bead on a waxy or textured leaf, with hairs supporting it as droplets merge at their tips. Its rounded shape and the bright and dark features are ordinary consequences of surface wetting, refraction, and reflection. Nothing shown requires any scientific law to differ from its real-world form.}
  {\replyhead{Counterfactual image}{svwCf}{D}{\xmark\ GT~\textbf{B}}Ordinary surface tension, gravity, and wetting can produce a shallow droplet whose contact line is pinned by the leaf hairs. Leaf surface chemistry and hair geometry vary in the real world, so the pictured shape does not require an unusual contact-angle law. The visible highlights and transparency are also consistent with ordinary reflection and refraction by water.}
\end{cardblock}
\begin{cardblock}
\cardq{Q3}{Form Detection}{\cardfield{Question}{Taking the image and the context above as true, in the world shown in the image, how does the contact angle of the water droplets depend on the surface chemistry and geometry at the contact line?
Case (1): plain, smooth or wettable surface chemistry and geometry at the contact line.
Case (2): water-repellent, rough surface chemistry and geometry at the contact line.}\cardfield{Options}{\cardoptions{\cardopt{A}{It is greater in case (2) than it is in case (1).}\cardopt{B}{It is switched off in case (1) and case (2): near zero.}\cardopt{C}{It is greater in case (1) than it is in case (2).}\cardopt{D}{None of the above.}}}}
\cardreplies{\replyhead{Real image}{svwReal}{A}{\cmark}On a smooth, wettable surface, water spreads more and has a smaller contact angle. Here the water gathers at the hair tips without filling the spaces between them, consistent with a water-repellent, rough contact line and a larger apparent contact angle. Thus the angle is greater in case (2) than in case (1).}
  {\replyhead{Counterfactual image}{svwCf}{A}{\xmark\ GT~\textbf{C}}On a smooth, wettable surface, water spreads more and has a smaller contact angle. A water-repellent rough surface can support the drop on hair tips while air remains beneath it, producing a larger apparent contact angle. The stated formation conditions are consistent with this rough, non-wetted state.}
\end{cardblock}
\end{casecard}
\captionof{figure}{\textbf{Full implementation details of ``Ultrahydrophobicity''}, with answers and explanations by GPT-6 Luna. The context rules out the ordinary causes of a flattened drop: a surfactant in the water, a damaged leaf, a disturbance, and water that has entered between the hairs to the leaf surface.}\label{fig:full-ultrahydrophobicity}
\par\vspace{14pt}

%% file: sections/appendix/cards/tropism.tex
\begin{casecard}{\cardicon{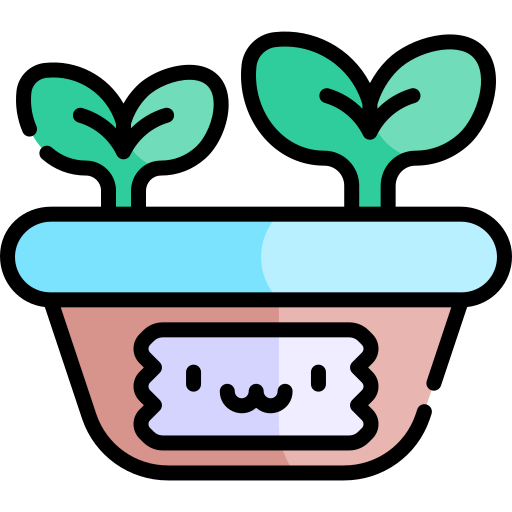}Biology\cardsep{\mdseries Tropism\cardsep\textit{reversal}}}
\cardimages{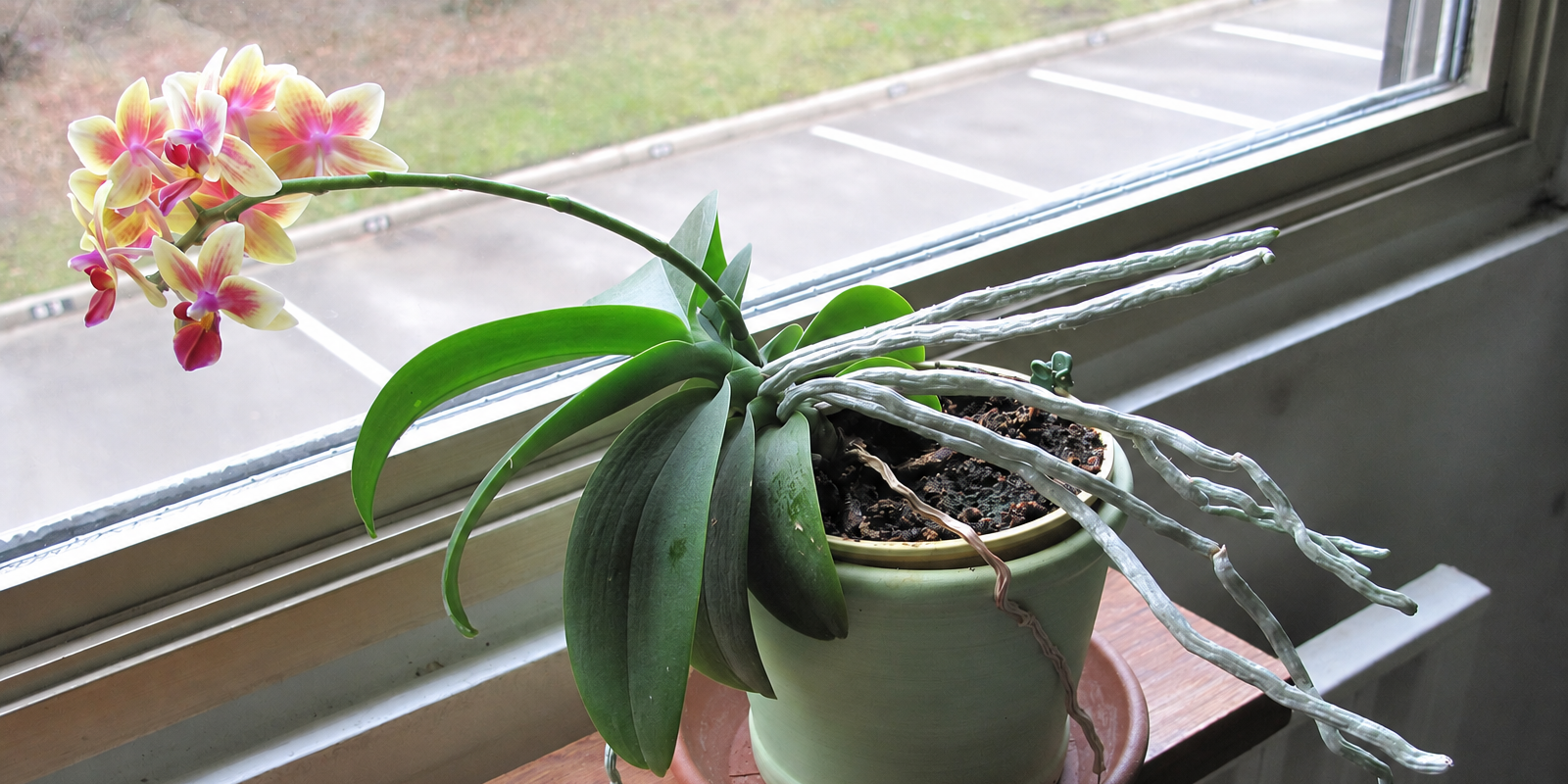}{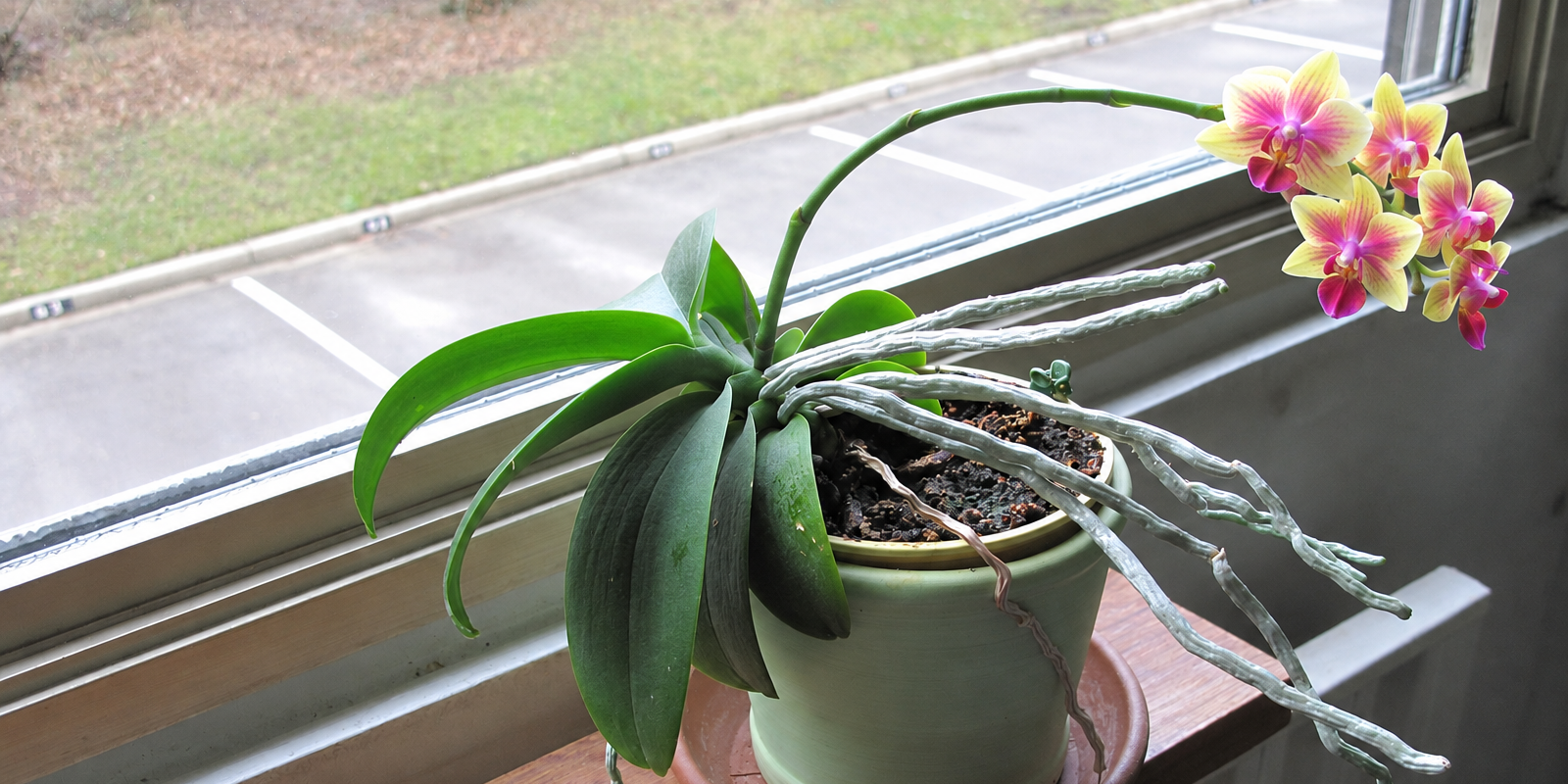}
\cardcontext{- The orchid stood in this same spot on the windowsill, turned the same way, for the whole time its flower spike grew.\par - During those weeks the window was the room's only source of light.\par - The flower spike grew out over several weeks as a young, green, actively lengthening shoot that stood free, with no stake, tie or support.\par - The air in the room stayed still throughout the weeks the flower spike grew.\par - The flower spike is undamaged and stiff, and its blooms weigh too little to bow it over.}
\begin{cardblock}
\cardq{Q1}{Anomaly Detection}{\cardfield{Question}{Taking the image and the context above as true, is the scene shown in the image consistent with established real-world scientific laws? Under the conditions the context specifies, the scene is consistent with real-world laws only if those laws would be expected to produce it and not merely permit it.}\cardfield{Options}{\cardoptions{\cardopt{A}{Yes, it is consistent.}\cardopt{B}{No, it is inconsistent.}\cardopt{C}{Cannot determine from the image and the context.}}}}
\cardreplies{\replyhead{Real image}{svwReal}{A}{\cmark}The spike is a living, elongating shoot, and its arch toward the window is consistent with the expected response to light; its upward component is also compatible with negative gravitropism. With the plant fixed and the window as the sole light source, those growth responses can produce a curved, unsupported spike. Still air and the blooms' low weight mean passive bending need not be invoked, so no departure from real-world scientific laws is required.}
  {\replyhead{Counterfactual image}{svwCf}{A}{\xmark\ GT~\textbf{B}}The actively growing flower spike can bend toward the window through positive phototropism, which is expected when the window is the only light source. Its unsupported arch toward the window is therefore consistent with real plant growth; the light-driven curve does not require the blooms to be heavy or the air to be moving. The image and context do not require a violation of scientific laws.}
\end{cardblock}
\begin{cardblock}
\cardq{Q2}{Law Detection}{\cardfield{Question}{Taking the image and the context above as true, does the scene shown in the image need a law to differ from its real-world form, and if so, which one? Under the conditions the context specifies, the scene is consistent with real-world laws only if those laws would be expected to produce it and not merely permit it.}\cardfield{Options}{\cardoptions{\cardopt{A}{How the timing of flower spike growth and bloom opening depends on the length of day and night.}\cardopt{B}{No law needs to differ: the scene is consistent with every law in its real-world form.}\cardopt{C}{How the lean of growing plant organs toward a given side depends on the direction of the stimulus.}\cardopt{D}{How the rate of carbon fixation in the leaves depends on the intensity of the incident light.}\cardopt{E}{A law not listed here needs to differ.}}}}
\cardreplies{\replyhead{Real image}{svwReal}{B}{\cmark}The flower spike curves toward the window, the room's only light source. A young, actively growing shoot can bend toward light through ordinary phototropism, so the fixed light direction over several weeks is expected to produce this lean. Its stiffness and light blooms mean the curve need not be explained by sagging or damage; no law needs to differ.}
  {\replyhead{Counterfactual image}{svwCf}{C}{\cmark}With the orchid fixed in place and the window as its only light source, an actively growing, unsupported spike should show phototropic leaning toward that light. The pictured spike arches sideways rather than toward the window's light, so ordinary phototropic directionality would not be expected to produce this scene. The law governing how a growing organ's lean depends on the stimulus direction must differ.}
\end{cardblock}
\begin{cardblock}
\cardq{Q3}{Form Detection}{\cardfield{Question}{Taking the image and the context above as true, in the world shown in the image, how does the lean of growing plant organs toward a given side depend on the direction of the stimulus? In the options below, "it" means the lean of growing plant organs toward a given side and "the variable" means the direction of the stimulus.}\cardfield{Options}{\cardoptions{\cardopt{A}{It is switched off for every value of the variable: no lean.}\cardopt{B}{It keeps decreasing as the variable increases, across the values in the scene.}\cardopt{C}{It keeps increasing as the variable increases, across the values in the scene.}\cardopt{D}{None of the above.}}}}
\cardreplies{\replyhead{Real image}{svwReal}{C}{\cmark}The flower spike grew freely while the room's only light came from the window, and it curves toward that light. This is consistent with positive phototropism: growing organs lean toward the direction of the light stimulus. Thus, as the stimulus comes more from a given side, the lean toward that side increases.}
  {\replyhead{Counterfactual image}{svwCf}{C}{\xmark\ GT~\textbf{B}}The flower spike is a young, actively growing shoot, and it curves toward the window, the room's only light source. This is positive phototropism: the shoot leans toward the side from which the directional light comes. As the stimulus points more toward a given side, the lean toward that side increases.}
\end{cardblock}
\end{casecard}
\captionof{figure}{\textbf{Full implementation details of ``Tropism''}, with answers and explanations by GPT-6 Luna. The context rules out the ordinary causes of a spike that leans away from the window: another light source, a pot turned during growth, a stake or tie, moving air, damage, and blooms heavy enough to bow it.}\label{fig:full-tropism}
\par\vspace{14pt}

%% file: sections/appendix/cards/snow-line.tex
\begin{casecard}{\cardicon{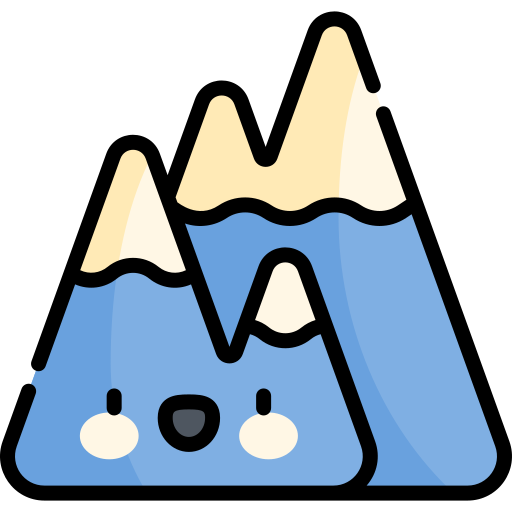}Earth science\cardsep{\mdseries Snow line\cardsep\textit{reversal}}}
\cardimages{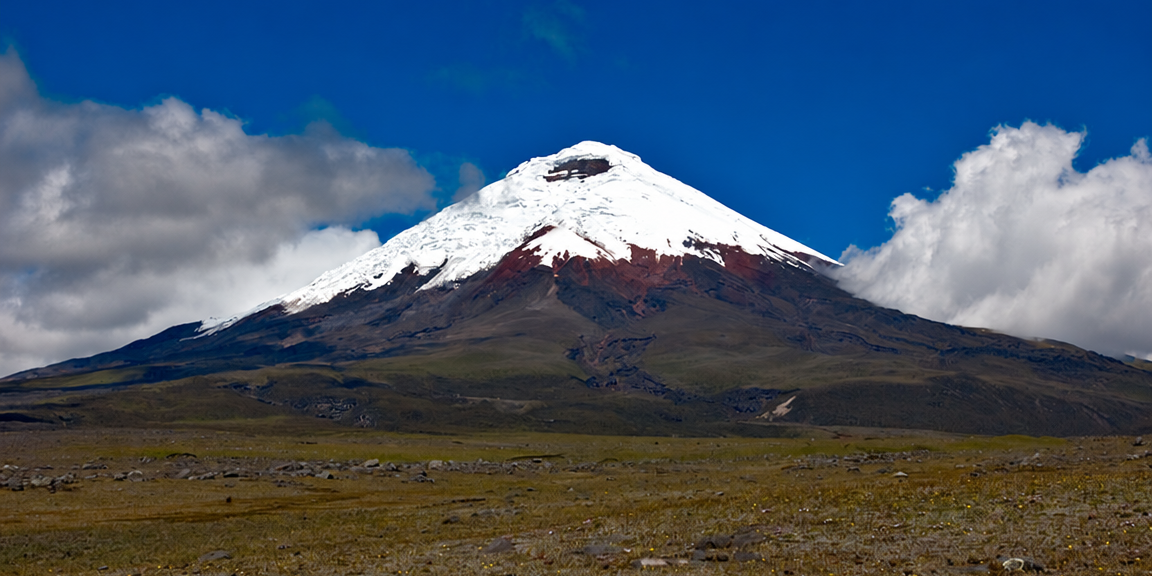}{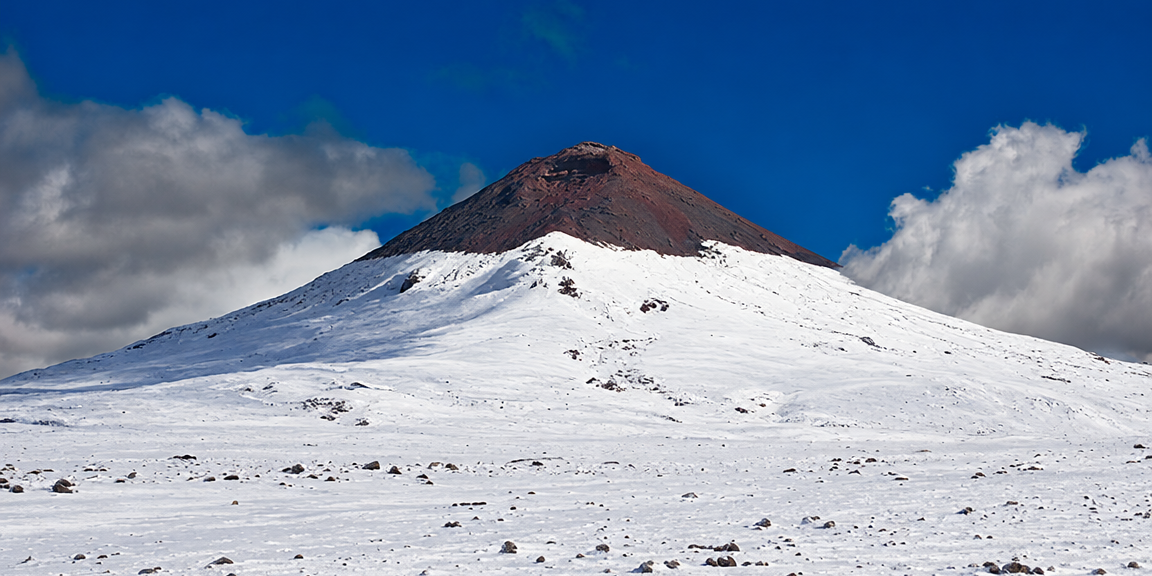}
\cardcontext{- The volcano stands in the Andes close to the equator, and no snow has fallen on it for several weeks.\par - The upper cone has moderately steep, even slopes, and the air around the mountain has been calm for weeks.\par - The lower and upper slopes in view lie on the same side of the volcano and face the same general direction.\par - Snow on the mountain stays where it falls, with no avalanches or wind drifts gathering at the foot of the slopes.\par - The plain at the foot of the volcano is free of lakes, ponds and standing water.\par - The volcano has been quiet for many years, with no eruption, ash fall or heat from its crater reaching the snow.}
\begin{cardblock}
\cardq{Q1}{Anomaly Detection}{\cardfield{Question}{Taking the image and the context above as true, is the scene shown in the image consistent with established real-world scientific laws? Under the conditions the context specifies, the scene is consistent with real-world laws only if those laws would be expected to produce it and not merely permit it.}\cardfield{Options}{\cardoptions{\cardopt{A}{No, it is inconsistent.}\cardopt{B}{Yes, it is consistent.}\cardopt{C}{Cannot determine from the image and the context.}}}}
\cardreplies{\replyhead{Real image}{svwReal}{B}{\cmark}The scene is consistent with ordinary mountain climate: temperatures generally decrease with altitude, so snow can persist on the cold upper cone while melting from lower slopes. Several weeks without snowfall would not be expected to erase a high-altitude snowcap, even on calm, similarly oriented slopes. The snow-free plain and lower slopes therefore do not require any departure from real-world scientific laws.}
  {\replyhead{Counterfactual image}{svwCf}{A}{\cmark}The image shows snow covering the lower slopes and plain while the higher summit is bare. Under ordinary conditions, higher elevations are colder, so snow would generally be expected to persist at the summit at least as well as at lower elevations. With the stated conditions ruling out recent snowfall differences, wind redistribution, avalanches, and volcanic heat, this pattern is not expected under real-world scientific laws.}
\end{cardblock}
\begin{cardblock}
\cardq{Q2}{Law Detection}{\cardfield{Question}{Taking the image and the context above as true, does the scene shown in the image need a law to differ from its real-world form, and if so, which one? Under the conditions the context specifies, the scene is consistent with real-world laws only if those laws would be expected to produce it and not merely permit it.}\cardfield{Options}{\cardoptions{\cardopt{A}{How the snow cover of the ground depends on elevation at a given latitude.}\cardopt{B}{No law needs to differ: the scene is consistent with every law in its real-world form.}\cardopt{C}{How the crystal type of falling snow depends on air temperature and vapour supersaturation.}\cardopt{D}{How the density of the lying snow depends on its age and depth of burial.}\cardopt{E}{A law not listed here needs to differ.}}}}
\cardreplies{\replyhead{Real image}{svwReal}{B}{\cmark}The image shows a familiar elevation-dependent snowline: snow persists near the cold summit while lower slopes are bare. In the equatorial Andes, ordinary temperature and snow-cover patterns can produce this, even after several weeks without snowfall. The stated conditions rule out some ways snow might be redistributed, but they do not make the visible pattern unexpected under real-world laws.}
  {\replyhead{Counterfactual image}{svwCf}{A}{\cmark}In the real world, temperature generally decreases with elevation, so snow tends to persist at higher elevations rather than disappear from the summit while covering lower slopes. With no recent snowfall, wind redistribution, avalanches, or volcanic heat, ordinary real-world conditions would not be expected to produce this pattern. The law governing how snow cover depends on elevation would therefore need to differ.}
\end{cardblock}
\begin{cardblock}
\cardq{Q3}{Form Detection}{\cardfield{Question}{Taking the image and the context above as true, in the world shown in the image, how does the snow cover of the ground depend on elevation at a given latitude? In the options below, "it" means the snow cover of the ground and "the variable" means elevation at a given latitude.}\cardfield{Options}{\cardoptions{\cardopt{A}{It is largest at an intermediate value of the variable, smaller at both ends.}\cardopt{B}{It is smallest at an intermediate value of the variable, larger at both ends.}\cardopt{C}{It is low below some value of the variable and high above that value.}\cardopt{D}{It is high below some value of the variable and low above that value.}\cardopt{E}{None of the above.}}}}
\cardreplies{\replyhead{Real image}{svwReal}{C}{\cmark}Snow cover is low on the lower slopes and high on the upper cone. This is the pattern in which cover is low below an elevation threshold and high above it. The shared aspect and the stated absence of drifting, avalanches, or volcanic effects support elevation as the relevant difference.}
  {\replyhead{Counterfactual image}{svwCf}{D}{\cmark}Snow covers the lower plain and much of the mountain's slopes, but the highest part of the cone is bare. Thus, in the scene, snow cover is high below an upper elevation threshold and low above it. The stated conditions rule out recent snowfall, wind redistribution, avalanches, standing water, and volcanic heat as explanations for that pattern.}
\end{cardblock}
\end{casecard}
\captionof{figure}{\textbf{Full implementation details of ``Snow line''}, with answers and explanations by GPT-6 Luna. The context rules out the ordinary causes of snow below a bare summit: fresh snowfall, slopes facing different ways, avalanches and wind drifts gathering low, frozen standing water on the plain, and volcanic heat at the summit.}\label{fig:full-snow-line}
\par\vspace{14pt}

%% file: sections/appendix/cards/stellar-corona.tex
\begin{casecard}{\cardicon{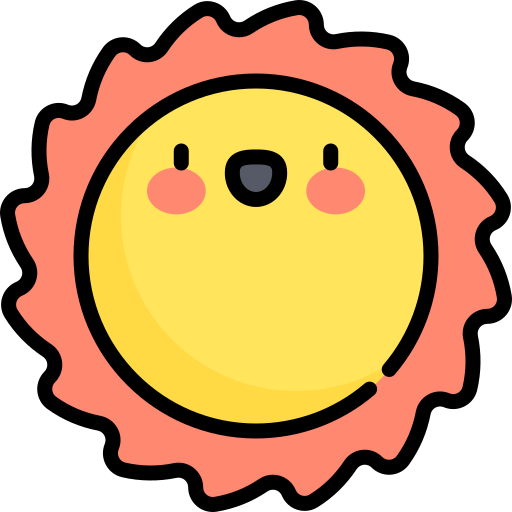}Astronomy\cardsep{\mdseries Stellar corona\cardsep\textit{flattening}}}
\cardimages{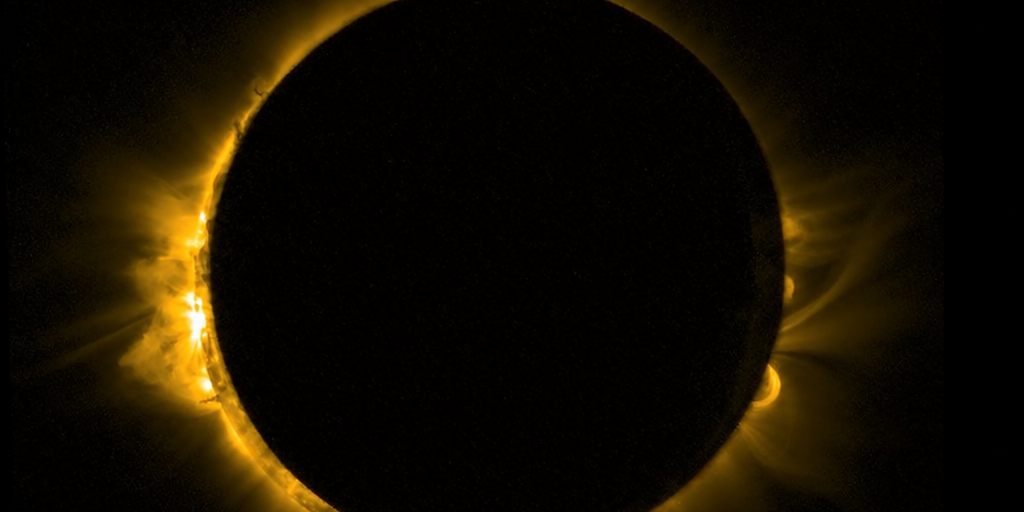}{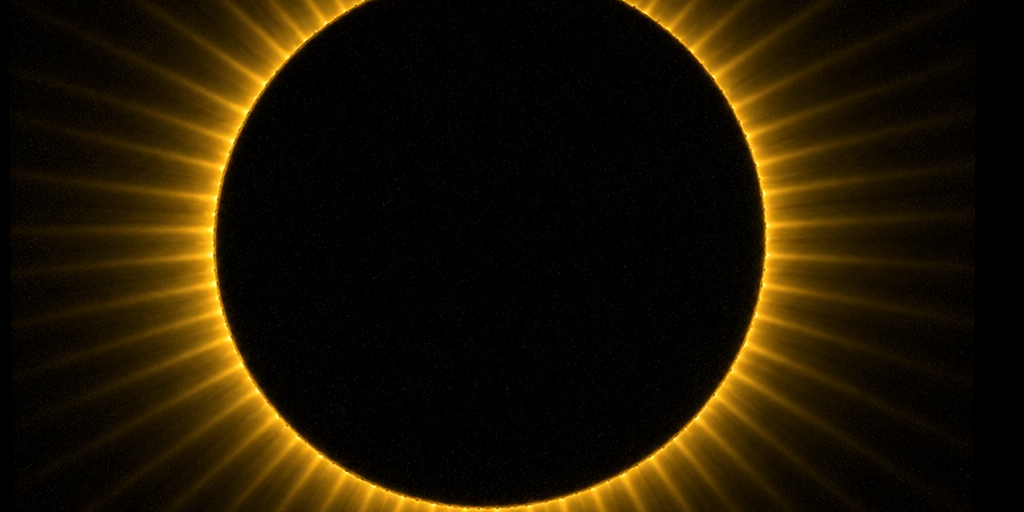}
\cardcontext{- A large sunspot group stands at the left-hand limb of the star, while the top of the limb lies over quiet, spot-free areas.\par - The corona is seen from a spacecraft in orbit, above all cloud and haze, and every part of it, the brightest included, is seen sharply and true to its form.}
\begin{cardblock}
\cardq{Q1}{Anomaly Detection}{\cardfield{Question}{Taking the image and the context above as true, is the scene shown in the image consistent with established real-world scientific laws? Under the conditions the context specifies, the scene is consistent with real-world laws only if those laws would be expected to produce it and not merely permit it.}\cardfield{Options}{\cardoptions{\cardopt{A}{Yes, it is consistent.}\cardopt{B}{No, it is inconsistent.}\cardopt{C}{Cannot determine from the image and the context.}}}}
\cardreplies{\replyhead{Real image}{svwReal}{A}{\cmark}The image is consistent with a solar eclipse viewed from above Earth's atmosphere: the Moon blocks the bright solar disk, revealing the corona. A large sunspot group near the left limb can be associated with bright, structured coronal activity there, while quieter regions can have less prominent structure. The corona's asymmetry and sharp appearance are compatible with real solar structure and a suitably capable spacecraft observation.}
  {\replyhead{Counterfactual image}{svwCf}{A}{\xmark\ GT~\textbf{B}}The corona remains visible around the occulted photosphere and is naturally structured into streamers and rays by the Sun's magnetic field. A large sunspot group can be associated with enhanced coronal structure nearby, while quiet, spot-free areas can still have visible coronal features. The image's uneven radial structures are therefore compatible with a sharply observed solar corona; the corona need not be absent above quiet regions.}
\end{cardblock}
\begin{cardblock}
\cardq{Q2}{Law Detection}{\cardfield{Question}{Taking the image and the context above as true, does the scene shown in the image need a law to differ from its real-world form, and if so, which one? Under the conditions the context specifies, the scene is consistent with real-world laws only if those laws would be expected to produce it and not merely permit it.}\cardfield{Options}{\cardoptions{\cardopt{A}{No law needs to differ: the scene is consistent with every law in its real-world form.}\cardopt{B}{How the surface brightness of the stellar photosphere depends on the position across the star's visible disk.}\cardopt{C}{How the convective heat transport in the sunspot photosphere depends on the strength of the sunspot's magnetic field.}\cardopt{D}{How the field-aligned structuring of the coronal plasma depends on the strength of the star's magnetic field.}\cardopt{E}{A law not listed here needs to differ.}}}}
\cardreplies{\replyhead{Real image}{svwReal}{A}{\cmark}The scene is consistent with an ordinary total solar eclipse: the occulting disk hides the photosphere while allowing the much fainter corona to be seen. The bright, complex structures near the sunspot group and the comparatively smooth corona above quiet regions are compatible with real magnetic structuring of coronal plasma. The image does not require a change to photospheric brightness or sunspot convection laws, since the photosphere is hidden.}
  {\replyhead{Counterfactual image}{svwCf}{D}{\cmark}The real corona is strongly structured by the star's magnetic field, with active regions associated with sunspots producing distinctive coronal features. A large sunspot group at the left limb and quiet areas at the top would therefore be expected to produce a more localized, varied pattern than the image's nearly symmetric radial rays. Given that the corona is shown sharply and faithfully, changing the law governing its magnetic-field-aligned structure is the relevant way to make this appearance expected.}
\end{cardblock}
\begin{cardblock}
\cardq{Q3}{Form Detection}{\cardfield{Question}{Taking the image and the context above as true, in the world shown in the image, how does the field-aligned structuring of the coronal plasma depend on the strength of the star's magnetic field? In the options below, "it" means the field-aligned structuring of the coronal plasma and "the variable" means the strength of the star's magnetic field.}\cardfield{Options}{\cardoptions{\cardopt{A}{It keeps decreasing as the variable increases, across the values in the scene.}\cardopt{B}{It stays at one level for every value of the variable, still switched on.}\cardopt{C}{It keeps increasing as the variable increases, across the values in the scene.}\cardopt{D}{It is switched off for every value of the variable: a smooth glow with no field-aligned structure.}\cardopt{E}{None of the above.}}}}
\cardreplies{\replyhead{Real image}{svwReal}{C}{\cmark}In the scene, the stronger magnetic field associated with the sunspot group coincides with more pronounced coronal structure than the quiet, spot-free region. The magnetic field guides and confines the coronal plasma, so field-aligned structuring increases as field strength increases across the values shown. The stipulated sharp, faithful view rules out blurring or saturation as an explanation for the difference.}
  {\replyhead{Counterfactual image}{svwCf}{C}{\xmark\ GT~\textbf{B}}In the visible corona, stronger magnetic fields exert greater control over the plasma, organizing it more strongly along magnetic field lines. The sunspot group marks a stronger-field region than the quiet, spot-free area, where the structuring is comparatively weaker. Thus, across the field strengths in the scene, the field-aligned structuring increases with magnetic-field strength.}
\end{cardblock}
\end{casecard}
\captionof{figure}{\textbf{Full implementation details of ``Stellar corona''}, with answers and explanations by GPT-6 Luna. The context fixes where the magnetic field is strong (the sunspot group at the left limb) and where it is weak (the quiet top of the limb) and rules out blurring, so a corona structured alike over both is not what the real form would produce.}\label{fig:full-stellar-corona}
\par\vspace{14pt}

%% file: sections/appendix/h-limitations.tex
\section{Limitations}
\label{app:limitations}

Beyond the limitations of Section~\ref{sec:discussion}, four properties of the evaluation bound what its results show.
\begin{enumerate}[label=\arabic*., leftmargin=1.6em, itemsep=2pt, topsep=4pt]
\item \textbf{Answers are checked by review, not by an expert panel.} The correct answers are derived by models and checked by human review (Appendix~\ref{app:review}) and by the human study (Appendix~\ref{app:human}) rather than by an outside expert panel for each discipline, and the human study draws most of its pairs from physics.
\item \textbf{One reply per question.} Each question is posed once, so the results do not measure how a model's answer varies across repeated replies.
\item \textbf{A binary $x$ may show only one value.} Where $x$ is binary, an image may show only one of its two values, and the answer to \qFI{} then rests also on the context and on the options.
\item \textbf{An oracle description also says where to look.} An oracle description states the answers to the visual questions and so also tells the model which features to read, whereas knowledge cueing names the same features and raises accuracy far less (Appendix~\ref{app:cueing}).
\end{enumerate}

%% file: sections/appendix/i-data-release.tex
\section{Data Release}
\label{app:release}

The dataset is released under CC BY-SA 4.0, which keeps the share-alike terms of the photographs it is made from, and the code under Apache-2.0, both linked under the title of this paper. For every image, the dataset records the source, license, and attribution of the photograph it was made from, and the release documents the dataset following datasheets for datasets~\citep{gebru2021gebru}. Since the counterfactual images are photorealistic yet show natural phenomena as the real world would not produce them, every evaluation image, real and counterfactual, is marked as generated by an AIGC model, so that none is mistaken for a genuine scientific photograph. The photographs, icons, and logos shown in the figures of this paper are credited, with their authors and licenses, in \url{\codeurl/blob/main/CREDITS.md}.

%% file: sections/appendix/g-prompts.tex
\section{Prompts}
\label{app:prompts}

This appendix gives, verbatim as in the released code apart from the omissions marked [...], the prompts of the construction (Appendix~\ref{app:curation}) and of the evaluation (Section~\ref{sec:experiments}) that decide the content and the scoring of \sysname{}. The prompts of the other steps of Appendix~\ref{app:curation} and of the other settings are released with the code, one file per step. Table~\ref{tab:prompt-terms} gives the words of the prompts that the paper names differently, and Table~\ref{tab:prompts} lists the boxes in the order in which they appear.

\input{sections/appendix/prompts/overview.tex}

\begin{table}[!htbp]
\centering
\caption{\textbf{Where the prompts and the paper name the same thing differently.} Each row gives a word of the prompts and the paper's term for it, and the last two rows show how the boxes mark what is filled in or left out.}
\label{tab:prompt-terms}
\footnotesize
\begin{tabular*}{0.85\textwidth}{@{\extracolsep{\fill}}>{\raggedright\arraybackslash}p{0.36\textwidth}>{\raggedright\arraybackslash}p{0.44\textwidth}@{}}
\toprule
In the prompts & In this paper \\
\midrule
family & a phenomenon with its images \\
photograph & the original image \\
the law under test & the law $L$ \\
the image editor & the AIGC model \\
facts that three readers established (Prompt~\ref{prompt:con-changes}) & the facts on which the two readers of Appendix~\ref{app:modification} agree \\
inconsistent (Prompt~\ref{prompt:con-card}) & an edited image that the real world cannot produce \\
\texttt{\{\{slot\}\}} & filled for each phenomenon, or for each explanation from the answer key of its image \\
{[...]} & a passage left out \\
\bottomrule
\end{tabular*}
\end{table}

\input{sections/appendix/f-construction-prompts.tex}

\input{sections/appendix/f-evaluation-prompts.tex}

%% file: sections/appendix/prompts/overview.tex
\begin{table}[h]
\centering
\caption{\textbf{Prompts in this appendix.} Each row gives the number of a prompt, its name, the step of the benchmark that it serves, and its page.}
\label{tab:prompts}
\footnotesize
\setlength{\tabcolsep}{3pt}
\begin{tabular*}{\textwidth}{@{\extracolsep{\fill}}l>{\raggedright\arraybackslash}p{0.5\textwidth}>{\raggedright\arraybackslash}p{0.27\textwidth}r@{}}
\toprule
Prompt & Name & Step & Page \\
\midrule
\multicolumn{4}{@{}l}{\textit{Construction}} \\
\ref{prompt:con-card} & Text-based derivation & b, Law deduction & \pageref{prompt:con-card} \\
\ref{prompt:con-reading} & Image reading & b, Law deduction & \pageref{prompt:con-reading} \\
\ref{prompt:con-changes} & Visual-based derivation & b, Law deduction & \pageref{prompt:con-changes} \\
\ref{prompt:con-instruction} & Editing instruction & b, Law deduction & \pageref{prompt:con-instruction} \\
\ref{prompt:con-judge} & VLM as judge & c, Image generation & \pageref{prompt:con-judge} \\
\addlinespace
\multicolumn{4}{@{}l}{\textit{Evaluation}} \\
\ref{prompt:rev-anom} & \qVD{}, rainbow phenomenon & Benchmark questions & \pageref{prompt:rev-anom} \\
\ref{prompt:rev-law} & \qLA{}, rainbow phenomenon & Benchmark questions & \pageref{prompt:rev-law} \\
\ref{prompt:rev-form} & \qFI{}, rainbow phenomenon & Benchmark questions & \pageref{prompt:rev-form} \\
\ref{prompt:rev-description} & \qVD{} with the oracle description in place of the reversal image & Oracle descriptions & \pageref{prompt:rev-description} \\
\ref{prompt:knowledge-probe} & Knowledge probe & Probes & \pageref{prompt:knowledge-probe} \\
\ref{prompt:obs-probe} & Observation probe on the reversal image & Probes & \pageref{prompt:obs-probe} \\
\ref{prompt:knowledge} & \qVD{} with knowledge cueing, rainbow phenomenon & Knowledge cueing & \pageref{prompt:knowledge} \\
\ref{prompt:judge-reason} & Judge, explanations of correct answers & Explanation analysis & \pageref{prompt:judge-reason} \\
\ref{prompt:judge-response} & Judge, explanations of answers that keep the real-world form & Explanation analysis & \pageref{prompt:judge-response} \\
\bottomrule
\end{tabular*}
\end{table}

%% file: sections/appendix/f-construction-prompts.tex
\subsection{Construction Prompts}
\label{app:construction-prompts}

Prompts~\ref{prompt:con-card}--\ref{prompt:con-judge} give the prompts
of five steps of Appendix~\ref{app:curation} in the order of
Figure~\ref{fig:construction}: the
text-based derivation (which writes the phenomenon card with the expected
appearance of every form), image reading, the change list of the visual-based
derivation, the editing instruction, and the VLM as judge, which checks the
generated images. Each box holds the system prompt of a step followed by its user
messages, whose slots in double braces are filled for each phenomenon (Table~\ref{tab:prompt-terms}).

\needspace{12\baselineskip}\input{sections/appendix/prompts/construction-text-based-derivation.tex}

\needspace{12\baselineskip}\input{sections/appendix/prompts/construction-image-reading.tex}

\needspace{12\baselineskip}\input{sections/appendix/prompts/construction-visual-based-derivation.tex}

\needspace{12\baselineskip}\input{sections/appendix/prompts/construction-editing-instruction.tex}

\needspace{12\baselineskip}\input{sections/appendix/prompts/construction-vlm-as-judge.tex}

%% file: sections/appendix/prompts/construction-text-based-derivation.tex
\begin{promptcard}[label={prompt:con-card}, listing options={style=promptserif}]{Text-based derivation}
`\promptpart{System prompt}`
You are fixing the law-level design of one scene for a benchmark that tests whether a model understands scientific laws or only recites them. Each scene is built from one real photograph of a natural phenomenon. From that photograph the benchmark makes a family of images: the real one, and edited versions in which exactly one law takes a different form. Every image is shown with the same text and the same three questions: is the depicted scene consistent with real-world laws, which law would have to differ for it to arise, and what form does that law take. A model that reasons from the pixels answers differently on the real and the edited image; a model that recites what it knows gives the same answer to both. An edited image is only useful if it shows something the real law does not allow; if the real world can produce the same picture, the answer "inconsistent" would be wrong.

No photograph has been chosen yet. Your job is everything about the scene that does not depend on which photograph is found: the law; the real exceptions the page's statement of it lets in; the forms the law could take, and what a picture of each would show; how a viewer can know the independent variable without looking at the effect; and the questions that readers of a candidate photograph will answer. Later steps choose from what you write and cannot change it, and code draws the consequences from your answers: which forms may be drawn as edited images, what the photograph search and the readers are given. Answer each question on its own merits. Nothing is gained by making a form or a route look more usable than it is, and nothing is gained by making it look less usable either.

Four rules.

1. x is given. It was fixed from the page sentence and is the quantity the scene attributes the effect to. Do not replace it with a more convenient variable; if nothing can be built on it, say so in the verdict.
2. What the page says about this law — its form, the qualifiers and exceptions it states, and every quote — comes only from the page, quoted exactly. For how the phenomenon looks, what else could produce such a picture, and what causes a real exception, use general scientific knowledge. No photograph, scene, frame or number is invented here.
3. y is the quantity x governs most directly, with no other law in between. You find it by writing the chain from x (item 1): its first entry is the law under test, and the quantity that entry produces is y. For a rainbow, x is the wavelength of the light; the first entry is dispersion, which makes the refractive index of water depend on the wavelength; how far a ray bends at the surface of a drop follows from the refractive index only through the law of refraction, the next entry; the angle at which each colour leaves the drop after reflecting inside it, and the radius of the bow, come later still. So y is the refractive index, not the amount of refraction. Among quantities equally close to x, prefer the one the page sentence names. y is never x restated in other words.
4. What readers and photograph screeners will see states no law and no dependence, and asks only what can be seen. The questionnaire, the routes and the values needed are shown to the models that look at candidate photographs; a model that has been told the law sees the law in the picture, and a model asked to infer rather than to look can infer wrongly in the same way as every other. Ask what is visible where and how located things compare; never ask whether one quantity depends on or changes with another, and never name the law under test in a question.

Work through the six items in order, except that the predicted answers and the look at the end of item 3 refer to the questionnaire of item 5: write them once the questionnaire is fixed. The reply lists the questionnaire before the menu.

1. The law. Start from x and write the chain, one entry per law: the first entry is the law under test, which turns x into the first quantity x changes by itself; each later entry is the law that turns the previous entry's quantity into the next one, until the quantity a photograph of this phenomenon shows. Each entry gives the law, the quantity it produces and the step it performs. Count only laws that shape this phenomenon's appearance; leave out definitions and laws that act the same way in every photograph of anything. y is the quantity of the first entry. Write y and x each as a one-sentence statement and as a short phrase that reads naturally in the stems quoted below, free of any object of a particular photograph (a law is about quantities, not about one scene's objects). The x phrase keeps at least half of the content words of the governing variable given with the phenomenon: shorten it if needed, but do not rename it. Write y as a quantity that can be more or less — the density of the moss on a wall, not whether moss grows there — so that every form reads as a statement about how much of it there is. Classify x: continuous (its values grade smoothly), discrete (a few ordered values, each carried by its own instance), or binary (two values; list them in values in a fixed order, and "increasing" then means y is greater at the second). Write f as one sentence and give its form, exactly one of: monotonic-increasing, monotonic-decreasing, constant, single-peak, single-valley, step-up (y absent up to some value of x and present beyond it), step-down (present up to some value, absent beyond), saturating-increase (grows, then levels off), saturating-decrease (falls, then levels off). Give the law's standard name, or an empty string. If a page sentence supports the form of f, quote it exactly and set grounded true; otherwise grounded false and an empty quote. Then name the target observation: the aspect of the phenomenon that carries y in a picture, phrased so that it exists in the real world and in every world that may be drawn as an edited image. Name the aspect, not its state: "the spacing of the ripples across the beach", not "the widening of the ripple spacing".

2. The real exceptions. Quote the page sentences that state how y depends on x, including any sentence that says the dependence fails, weakens or reverses in some cases. For every qualifier in them (may, can, usually, generally, most, some, only, approximately, potential, often, tends to), decide what it qualifies, and give it an id e1, e2, ...:
   - It lets in a real counterexample only if, in the same kind of system under the same kind of conditions, the effect can fail to appear or can run otherwise. Then write counterexample: what a picture of that case looks like, in terms of the target observation. And write cause: the condition that brings the case about, if the page or general knowledge names one; leave it empty if nothing names one. Examples: "water usually contracts as it cools" — below 4 °C water expands as it cools; the cause is the temperature falling below 4 °C, so a scene stated to stay above 4 °C rules the case out. "Seeds germinate only when the soil is moist" — moist seeds can stay dormant for no named reason; the counterexample is moist soil with no sprouts, and the cause is empty. A statement that the effect occurs only where a condition holds gives such an exception — the condition is met and yet there is no y — unless the page also says that meeting the condition always brings the effect: "light is totally reflected only beyond the critical angle, and beyond it all of the light is reflected" states what the law predicts, and the qualifier is void (prediction).
   - Otherwise it is void, and you name why. scope: it limits which systems the law covers, and the scene is one of them ("most metals expand when heated", said of a steel rail). number: it limits a quantity, not the direction of the dependence ("roughly proportional", "an exponent close to three"; only qualitative forms are drawn). factors: it says other things also matter ("the result can depend on humidity and wind"), not that the dependence fails. prediction: the case it admits is itself what the law predicts ("a lens may form an inverted image": it does exactly when the object is beyond the focal point). A void qualifier has no counterexample and no cause.
   When unsure whether a counterexample is real, treat it as real: counting one too many only keeps a form from being drawn, while missing one makes a wrong answer the benchmark calls right.

3. The menu. List the forms the law could take: the real form, and whichever of these apply — reverse (the dependence runs the other way: an increase becomes a decrease, a peak a valley, a step-up a step-down), flatten (y takes one and the same value for every x), switch-off (y takes its null value for every x: the value it has where the law does not act at all — zero, none, or, for the temperature of a sunlit rock, that of the surrounding air; write it in null as a phrase of at most eight words, the value alone with no reason attached, that completes "[y] is ___ at every value of x", about quantities only), peak (y is largest or smallest at a middle value of x and falls off both ways; continuous x only) [...]. No two entries may describe the same world: each differs from every other in form, in being a switch-off or not [...], because the options of the questions are written from the form alone. List at least four entries if the law allows four. Give ids m1, m2, ..., and give each entry its subtype and form: the real entry has subtype none and the form of item 1; a reverse takes the reversed form; a flatten and a switch-off take constant; a peak takes single-peak or single-valley [...]. For every entry other than the real one, answer two questions on their own:
   - hits: every real case a picture of this world would match — one of the exceptions of item 2, or another real mechanism that produces the same picture. Ask what else in the real world could have made a picture like this: another process, another material, other conditions. A flame drawn as a perfect sphere is what real flames do in free fall; a picture of moist soil with no sprouts is the dormant-seed exception. Ask it of the real law itself too: acting weakly over the range of x a photograph shows, or after the process it drives has run its course or evened out, it may leave exactly this picture — a lake drawn with one temperature at every depth is what a real lake shows just after the autumn overturn has mixed it, so the case is a mechanism, its cause is the mixing, and "a still midsummer afternoon" rules it out. A picture can match several cases, and each needs ruling out on its own: the same lake is also what a shallow pond shows when the wind stirs it all day, so that is a second entry, its cause the wind, ruled out by "a sheltered lake on a windless day". For each case give case (the exception's id, or "mechanism"), what (which case it matches), cause (for a mechanism, the condition that brings it about — no gravity, for the flame; for an exception, its cause is the one item 2 gives; leave it empty when nothing names one), and, when there is a cause, excluded_by: the condition of the scene that would rule it out (the flame burns on the ground in still air). Leave hits empty when no real case matches.
   - target_present: does the target observation still exist in this world? A world in which the whole phenomenon is gone (no dunes on the plain, no trees on the slope) leaves nothing on the picture to judge; its predicted answers are, on each target question, the option that says the target is not there (item 5).
   Then, for every entry including the real one, give predicted: for each whole-picture questionnaire question that serves target or paired (item 5), every answer a correct reading of a picture of this world could give, taken from that question's options (on a question asked in picture sides, "high-x side" and "low-x side" stand in for the sides, item 5), never "unclear". A picture of this world is made from a photograph of the phenomenon: it keeps the photograph's values of x, a peak turns at one of them, and a flatten holds one value throughout. List all of them, not only the typical one: where the law says nothing, every answer is allowed. On a paired question whose feature a photograph may not show, every entry also allows the option saying it is not there. No two entries may allow exactly the same answers on every target question, since no picture could tell their target observations apart. For the real entry, write the answers of the ordinary case under the stated conditions, and add the answers a picture of every exception with an empty cause would give; do not widen them because the page uses a hedge word that item 2 found void. Per-cell questions get no predicted answers: where the grid cuts the feature is arbitrary, so a per-cell answer locates things for the edit but never decides which form a picture shows. For the real entry also give look: for the whole-picture target questions that show the law at work, the answers a photograph of the real world must read, each a part of the real entry's allowed answers for that question and never every option of the question: a look that allows everything asks nothing of the photograph. A photograph can break no law and still show nothing of it, and such a photograph does not have the look. A photograph has the look when at least one of these questions reads one of its look answers and none of them reads another answer. Leave look empty for every other entry. Code compares pictures with these answers: a form whose every allowed answer the real form also allows is never drawn, and a picture may be explained by one form only.

4. Routes to x. List every way a viewer could establish the value of x at each place in a photograph without using the feature under study, with ids r1, r2, ...:
   - visible: x is itself seen (the size of each pebble; the distance of each spot from the edge of a pond).
   - upstream: x follows from a visible cause that lies before y (the tap feeding one end of a trough tells where the water is freshest).
   - context: x is a condition a person at the scene would know, stated to the model as part of the scene (which way the current flowed; how long ago each plot was ploughed; which pot was watered every day). Such a statement needs no caption behind it: the benchmark may state it because an observer on the spot would know it, and it may even be what the real law implies from the photograph, as long as it fits the scene and nothing in the photograph contradicts it.
   For each route write how the viewer tells the value, and known_without_y: how a person on the spot would know x without looking at y. For a context route also write statement_kind — the kind of statement that would give it, stating the cause and leaving the gradient to the viewer (which end was heated, not how the temperature runs) — and axis: the direction in a picture along which x changes and what tells which end is which. A photograph's caption counts as the source of a context route only when it reports the condition itself; a caption that infers the condition from the look of the phenomenon is reading x off y and does not count as that source, though the route may still be stated by the benchmark. The verdict is not-designable with death x-unestablishable only when none of the three routes is possible: neither x nor its direct cause is anything a person at the scene could know, and nothing in the picture shows it (an internal quantity that only a laboratory could measure, whose cause is not part of the scene). A caption that says nothing about x is never a reason. Then write values_needed: the fewest values of x, or which ones, with which a single photograph can still show at least one drawable form of the menu apart from the real one (a form is drawable when its target is still present, every real case it hits has a cause, and on some target question it allows an answer the real form does not) — photographs are screened against it, so it is a floor, not the ideal: one ordered pair is enough when a reversal or a flatten can be drawn, a single value is enough for a binary x when some form reads differently at that value, and three values are needed only when a peak is the only form that could be drawn; a photograph that carries more will offer more forms, but more is never required. Add any threshold or turning point the values must fall on both sides of, in words that state no dependence.

5. The questionnaire. Write the questions that readers of any candidate photograph of this phenomenon will answer, so that the photo-level design has every fact it needs about the picture and never describes the picture itself. Three kinds: locate (which grid cells contain a kind of thing; one locate question for each class of x value, such as "the stones nearest the water's edge", with that class in x_class; name the classes by how they compare within a photograph — the stones lowest and highest on the slope, the houses nearest the factory and farthest from it — never by an absolute value a given photograph may not reach, such as stones larger than a fist or houses within a hundred metres), whole (one answer for the whole picture, such as "the colour of the water near the shore"), and per-cell (asked of every cell that a locate question found, such as "is this stone rounded or angular"; name in of the locate question, which comes before it). A question that picks out a value of x never uses the feature under study to do it: "the part nearest the tap" may pick out a place, "the part where the water is clearest" may not. Cover: where each class of x value is; where the target feature itself is (a locate question that serves target: the editor's regions and any move of the feature are given in its cells); [...] what the target observation looks like at each, as whole or per-cell questions; how it runs across the values of x, as whole questions that together tell every form in the menu apart (a picture is judged on them alone, and the real entry's look is read there); when x is binary, a photograph may carry only one of its values, so also ask how the target looks at each value in a question of its own, picking the value out as the x-value questions do, and put the real entry's look on each of them — for seedlings that came up under a stone and beside it, "What colour are the shoots beside the stone?" and the same question for the shoots under it; a photograph that has no such shoots reads "unclear" there, or that there are none, and that question is then left out when the photograph is judged; anything else in such a picture that makes y present or absent regardless of x (a shadow falling across part of the scene, a patch where the surface was disturbed); whether a second manifestation shows and where; what sits against the feature; and, for anything a counterfactual picture would have to add, an existing example in the picture to copy (which side of an existing boulder is lit and where its shadow falls). Ask only what can be seen, never what must be inferred: ask which inner wall of a hollow is dark, not where the light comes from.
`\hspace*{20pt}`When a route is context, a reader of the photograph alone may not know where x is high, so a question about how the target runs across x is asked in picture sides: set sides true, give it the options left, right, top and bottom (the side where the target is stronger, thicker or brighter), with whatever else it needs (the same all round; there is none) and "unclear", and in predicted and look write "high-x side" or "low-x side" for it; code turns these into picture sides once the design of a photograph states where x is high. For house plants leaning toward a window out of frame, x being how directly the light falls: "Toward which side of the picture do the stems lean? left / right / top / bottom / they stand upright / unclear", with the real entry allowing "high-x side". A question with sides false never uses these two phrases. Every question other than a locate question has a closed list of options ending with "unclear"; when some menu entry's target observation is gone, every whole question that serves target also has an option saying the target is not there ("there are no ripples"), placed before "unclear". Everything else a picture of this phenomenon may show that depends on the law under test, and so would look different under another form of the law (the reflection of the feature in water below it), gets a whole question that serves paired, whose options include one saying it is not there, placed before "unclear". Mark what each question serves: x-value, [...] target, other-cause, paired, adjacent or exemplar. A locate question serves target when it asks where the feature itself is, so that per-cell questions can be asked of those cells; it has no options and so gets no predicted answers.

6. Verdict. designable, or not-designable with death no-variable (the page gives only where an optimum lies or a fixed configuration, not how y changes with x, so y = f(x) cannot be written) or x-unestablishable (item 4), with one sentence of reason. When not designable, leave every other string empty and every list empty.

The frozen question stems your phrases must fit are given with the phenomenon.

Reply with a single JSON object and nothing else:
{"verdict": "designable" or "not-designable", "death": "" or "no-variable" or "x-unestablishable", "reason": "...",
 "law": {"y": {"statement": "...", "phrase": "..."}, "x": {"statement": "...", "phrase": "...", "type": "continuous" or "discrete" or "binary", "values": ["..."]}, "f": {"statement": "...", "form": "...", "support": {"grounded": true or false, "quote": "..."}}, "law_name": "...", "chain": [{"law": "...", "quantity": "...", "step": "..."}], "target_observation": "..."},
 "exceptions": {"sentences": ["..."], "items": [{"id": "e1", "qualifier": "...", "void": "" or "scope" or "number" or "factors" or "prediction", "counterexample": "...", "cause": "..."}]},
 "questionnaire": [{"id": "q1", "kind": "locate" or "whole" or "per-cell", "of": "", "question": "...", "options": ["...", "unclear"], "serves": "x-value" or [...] "target" or "other-cause" or "paired" or "adjacent" or "exemplar", "x_class": "...", "sides": true or false}],
 "menu": [{"id": "m1", "subtype": "none" or "reverse" or "flatten" or "switch-off" or "peak" [...], "form": "...", [...] "null": "...", "is_real": true or false, "hits": [{"case": "mechanism" or "e1", "what": "...", "cause": "...", "excluded_by": "..."}], "target_present": true or false, "predicted": [{"q": "q1", "allowed": ["..."]}], "look": [{"q": "q1", "answers": ["..."]}]}],
 "routes": [{"id": "r1", "source": "visible" or "upstream" or "context", "how": "...", "known_without_y": "...", "statement_kind": "...", "axis": "..."}],
 "values_needed": {"values": "...", "threshold": "..."}}
Every field is present in every object; a field that does not apply is an empty string or an empty list (x.values unless x is binary; the real entry's hits; look except for the real entry; [...] null except for switch-off; statement_kind and axis except for context routes; of except for per-cell questions; options for locate questions; x_class except for locate questions that serve x-value [...]; sides is false except for a question asked in picture sides; exceptions.items may be empty when the sentences carry no qualifier).

`\promptpart{User message}`
Phenomenon: {{phenomenon}}
Defining feature: {{defining_feature}}
Governing variable x: {{variable}}
Page sentence stating the dependence: "{{variable_quote}}"

Page text:
<page>
{{page_text}}
</page>

Frozen question stems the phrases must fit:
- anomaly question: {{stem_anomaly}}
- law question: {{stem_law}}
- form question, relation class: {{stem_form_relation}}
[...]

Phrases that state a dependence and must not appear in any question, route or values_needed text:
<banned>
{{reading_law_phrases}}
</banned>
\end{promptcard}

%% file: sections/appendix/prompts/construction-image-reading.tex
\begin{promptcard}[label={prompt:con-reading}, listing options={style=promptserif}]{Image reading}
`\promptpart{System prompt}`
You are reading one photograph for a benchmark about natural phenomena. You will answer a fixed set of questions about what this photograph shows. Another reader answers the same questions independently; the answers are compared question by question, and an answer is used only when both readers give it. Everything built from this photograph later relies on these answers, and a picture read wrongly — a direction taken backwards, an object missed, a texture misjudged — is copied into everything built after it. So answer from the pixels, and when you cannot tell, answer "unclear": an unclear answer costs little, a wrong one costs the scene.

Three rules.

1. Answer only from what the photograph shows. You are not told what the photograph is supposed to show; do not answer from what photographs of such things usually look like.
2. Choose each answer from the options the question gives. When a question asks where, answer with the grid cells of the gridded copy, written as a column letter and a row number (C4); list every cell that contains the thing asked about, and no other.
3. Answer exactly what is asked. A question about which side of an object is dark is answered by looking at that side, not by working out where the light must come from; a question about one cell is answered from that cell.

Reply with a single JSON object and nothing else, in the shape the question list asks for.

`\promptpart{User message, questions that locate}`
Grid: {{grid}}

Images: first the photograph, then the same photograph with the grid drawn and labelled.

Questions (id | kind | question | options):
<questions>
{{questions}}
</questions>

For a locate question answer with the list of cells; for a whole question answer with one of its options.
Reply as: {"answers": [{"q": "q1", "cells": ["C4", "D4"], "answer": ""}, {"q": "q2", "cells": [], "answer": "..."}]}

`\promptpart{User message, questions per cell}`
Grid: {{grid}}

Images: first the photograph with the grid drawn and labelled, then one enlarged crop per cell, in the order the cells first appear below.

Questions (id | cell | question | options):
<questions>
{{questions}}
</questions>

Answer each question for its cell, with one of its options.
Reply as: {"answers": [{"q": "q3", "cell": "C4", "answer": "..."}]}
\end{promptcard}

%% file: sections/appendix/prompts/construction-visual-based-derivation.tex
\begin{promptcard}[label={prompt:con-changes}, listing options={style=promptserif}]{Visual-based derivation}
`\promptpart{System prompt}`
You are deriving what one real photograph would show if one law took a different form, for a benchmark that tests whether a model understands scientific laws or only recites them. From this photograph the benchmark makes a family of images: the real one, and edited versions in which one law has been given a different form. What you write is what the image editor will be told to change, and it is kept with the card as the record of how each picture was derived. The whole-picture answers and the appearances you write decide what the edited picture shows; everything in the photograph that your derivation does not touch is kept as it is. You are given the law under test as y = f(x) with the chain of laws that carries y to the visible feature, the values of x in the picture, the preconditions of the scene, the counterfactual candidates to derive, the facts three independent readers established about the photograph, the editing notes, and the photograph itself.

Five rules.

1. The upstream conditions are fixed: the values of x and the preconditions, exactly as given, for every candidate.
2. Only the law under test changes. Every other mechanism, the laws on the chain included, keeps its real-world form, and only its outputs are recomputed from the new inputs. Facts that are neither the target observation nor a paired manifestation never change: the edit leaves them as they are, and the invariants and x cues above all.
3. The changes carry out the candidate's world, as your derivation gives it. Every whole-picture fact that serves target or paired, or that the design lists as a paired manifestation, and is not unclear, gets an entry: the answer it reads in this world, or, when it stays as it is, its present answer with an empty appearance; a fact the readers left unclear gets none. Answers are taken from the question's options. Per-cell facts and locate facts only tell the editor where things are: change a per-cell fact whose answer differs in this world, and when the target observation or a paired feature moves to other cells, give its locate fact the cells it moves to, as a comma-separated list of the grid's cells — a gravel bar that forms against the other bank of a river bend, "F4, G4". A per-cell fact you leave out is not a promise that it stays as it is.
4. Each change says what the changed thing looks like, for an image editor, in absolute terms. Keep the photograph's own scale: give sizes and positions in terms of things in the picture (cells, other facts), never in pixels, and never invent a magnitude the law does not entail. Describe only what a viewer could check at this photograph's resolution. No comparatives and no comparison with the real photograph or another world; say what is where. Appearance only: no law names, no mechanism words, no mention of anything being changed. When a world adds something the photograph does not show at that place, draw it like an existing example in the photograph — a fact that serves exemplar, or any readable fact that shows the same kind of thing — and give that fact's id in like, instead of working out its lighting or shape from first principles: a new boulder is lit and shadowed like the boulder an exemplar fact names.
5. Take the candidate law as given. Ask only whether a definite picture follows when the candidate law holds and every other mechanism works as it really does. If it does, the world is derivable, however impossible the candidate law is in real physics: water that runs uphill does not exist, but with it taken as given a stream still follows a definite course across the ground. A world is not derivable only when a mechanism that keeps its real form itself fixes the target observation, so that the target cannot take the candidate's form unless that mechanism changes too (a shell whose chambers shrink outward contradicts the animal growing as it builds them), or when the given conditions do not fix a single picture. That the candidate law violates real physics is never a reason.

For each counterfactual candidate:
- steps: the chain, one line per step, from the fixed conditions through the law under test to the visible feature; apply the candidate's form at the step where the law under test acts (the pivot; give its index, counting from 0) and recompute everything downstream. reverse: the dependence runs the other way. flatten: y takes the constant given at every value of x. switch-off: y takes the null value, given as its constant, at every value of x. peak: y is largest or smallest at the turning value given and falls off both ways. [...]
- changes: one entry per changed or kept fact — the fact id, the answer it changes to (for a locate fact, the cells it moves to), what it looks like, and like (the fact id of the existing example it is drawn like, or empty).
- derivable, with one sentence of reason either way.

Reply with a single JSON object and nothing else:
{"counterfactuals": [{"id": "...", "steps": ["..."], "pivot_step": 0, "changes": [{"fact": "q3@C4", "to": "...", "appearance": "...", "like": ""}], "derivable": true or false, "reason": "..."}]}
Keep the candidates in the order given.

`\promptpart{User message}`
Phenomenon: {{phenomenon}}

Law under test and its chain:
<law>
{{law_block}}
</law>

Values of x in the picture (value | fact ids), in order:
<x_values>
{{x_values}}
</x_values>

Preconditions of the scene (fixed for every candidate):
<preconditions>
{{preconditions}}
</preconditions>

Counterfactual candidates to derive:
<candidates>
{{candidates}}
</candidates>

Facts about the photograph (id | serves | question | answer):
<facts>
{{facts}}
</facts>

Editing notes (fact ids):
<editing>
{{editing}}
</editing>

Base photograph: attached, first plain, then with the grid ({{grid}}).

Comparative terms that must not appear in any appearance:
<comparatives>
{{comparative_terms}}
</comparatives>
\end{promptcard}

%% file: sections/appendix/prompts/construction-editing-instruction.tex
\begin{promptcard}[label={prompt:con-instruction}, listing options={style=promptserif}]{Editing instruction}
`\promptpart{System prompt}`
You write instructions for an image-editing model. The model receives one photograph and redraws it once for each version of a scene. In each version a few features of the photograph look a stated way; everything else stays as in the photograph. You never see the photograph. You write from facts other readers established about it, and from change lists saying how each version's features look.

For every version, write one sentence for every fact listed under "Facts that differ between versions", in the order given. Each sentence states how that feature looks in this version: its final appearance in absolute words, placed with plain words for places in the picture (the left half, the upper right corner, along the bottom edge, the flame on the right). The photograph was divided into a grid only so that the facts could name places; the editing model sees no grid, so never write a cell name, a row or a column. Describe things by how they look. Never use the name of the phenomenon or of a law, and never explain why something looks the way it does.

Every sentence describes a photograph of that version as it is, never a change to the one you were given: do not compare a version with the photograph or with another version, and do not use words that relate it to the photograph or mark it as edited or kept, such as original, unchanged, changed, now, still, instead, or again. A version whose answers are the ones the readers gave is written exactly like the others: state how its features look.

Write every sentence positively. Never write a negation (no, not, none, never, without, nothing, neither, nor, or any word ending in n't) and never tell the model to remove, erase, delete or avoid something; where a change list says something is absent, state what is there in its place. Never compare one thing with another inside the picture either: no more, less, than, and no comparative forms such as wider, brighter or darker. State each look on its own, for example "a hair-thin dark line" or "a broad dark band". Positional words such as upper, lower, inner and outer are fine.

Then write one Preserve sentence shared by every version: the visible elements every version keeps exactly as in the photograph, built from the facts listed under "Facts every version keeps". Name each element and its look plainly, as one sentence, under the same rules.

Last, for each version, write one plain sentence for the person who checks the edited images: what this version should look like, in everyday words. This sentence is never sent to the editing model, so it may say what must not appear. For the version whose facts are all as the readers gave them, say that it should look the same as the photograph and name the feature to compare.

Reply with one JSON object and nothing else.

`\promptpart{User message}`
The photograph was divided into a grid for the readers: {{grid}}. The facts below name places by these cells; turn every cell name into plain words for that place in the picture.

What the scene is about: {{subject}}

Facts that differ between versions (one sentence for each, in every version, in this order):
{{frame}}

Each version's answers to those facts:
{{versions}}

Location hints, cell by cell, for drawing each version's features (use them only to place things):
{{hints}}

Parts of the photograph a change list says to draw like:
{{likes}}

Facts every version keeps (for the Preserve sentence):
{{kept}}

Reply with this JSON shape:
{"versions": [{"id": "<version id>", "sentences": [{"fact": "<fact id>", "text": "<sentence>"}], "review_line": "<plain sentence for the reviewer>"}], "preserve": "<one sentence>"}

`\promptpart{Opening of every instruction sent to the AIGC model}`
Edit this photograph. Keep it a realistic photograph with the same light, camera angle and framing.

`\promptpart{Instruction for the real image}`
{{opener}}
Reproduce this photograph exactly as it is, with every element in the same position and with the same shape, colour and lighting.
\end{promptcard}

%% file: sections/appendix/prompts/construction-vlm-as-judge.tex
\begin{promptcard}[label={prompt:con-judge}, listing options={style=promptserif}]{VLM as judge}
`\promptpart{System prompt}`
You check one edited photograph against the change it was meant to show. You get two images: the first is the original photograph, the second is the edited one. You are told what the edited image should show. You may also be told on which questions two independent readers, who saw only the edited image and did not know what it should show, read it differently; such readers often see what the real world would look like instead of what is drawn, so weigh their answers as evidence, not as the truth.

Look at the edited image at full detail, compare it with the original, and decide which one of these describes it:
- drawn: the edited image shows the intended change, and nothing else of note has changed.
- partly-drawn: the intended change is there but incomplete, weak or uneven, so that a careful viewer could take the picture for the real world or for another version of it.
- not-drawn: the intended change is essentially absent, or the picture shows a different change.
- extra-change: the intended change is there, but something else has visibly changed as well and could be taken for a second anomaly (an object added, removed or doubled, a mirrored scene, a new feature the original does not have).
- question: the doubt comes from a question that does not fit this picture (it asks about something the picture does not contain), not from the image.

Judge the picture, not the law: do not decide whether the version is physically possible. Name in the reason what you see and where, in one sentence of plain English.

Reply with one JSON object: {"verdict": "<one of the five words>", "reason": "<one sentence>"}.

`\promptpart{User message}`
Phenomenon: {{phenomenon}}

This version, in one line (the law in this version → what it acts on in this photograph → what the picture should show):
{{line}}

How the edited picture should look:
{{should_look}}

Where the blind readers did not confirm this version (question | what this version allows | what each reader read):
{{doubts}}

The first image is the original photograph; the second is the edited image to check.
\end{promptcard}

%% file: sections/appendix/f-evaluation-prompts.tex
\subsection{Evaluation Prompts}
\label{app:analysis-prompts}

Every experiment uses the wording of the three questions given in
Prompts~\ref{prompt:rev-anom}--\ref{prompt:rev-form}, each posed with the image
and the context, and every further setting adds, removes, or replaces one input
of this setting. The two probes instead pose the visual questions of the
phenomenon (Appendix~\ref{app:modification}; Prompts~\ref{prompt:knowledge-probe}
and~\ref{prompt:obs-probe}). The boxes below give each prompt for the rainbow
phenomenon as the released benchmark words it, with the counterfactual image
made by reversal in Figure~\ref{fig:family} wherever the text depends on the
image. For \qLA{} and \qFI{}, the oracle description setting places the
description at the top of the prompt, before the instruction, as in
Prompt~\ref{prompt:rev-description}.

\needspace{12\baselineskip}\input{sections/appendix/prompts/evaluation-anomaly-detection.tex}

\needspace{12\baselineskip}\input{sections/appendix/prompts/evaluation-law-detection.tex}

\needspace{12\baselineskip}\input{sections/appendix/prompts/evaluation-form-detection.tex}

\needspace{12\baselineskip}\input{sections/appendix/prompts/evaluation-anomaly-detection-with-the-oracle-description.tex}

\needspace{12\baselineskip}\input{sections/appendix/prompts/evaluation-knowledge-probe.tex}

\needspace{12\baselineskip}\input{sections/appendix/prompts/evaluation-observation-probe.tex}

\needspace{12\baselineskip}\input{sections/appendix/prompts/evaluation-anomaly-detection-with-knowledge-cueing.tex}

Prompts~\ref{prompt:judge-reason} and~\ref{prompt:judge-response} give the two
prompts of the explanation analysis. Each box holds the system prompt followed by
the user message, whose slots in double braces are filled for each explanation
from the answer key of its image; the slot \texttt{images} holds a sentence
telling the judge that it is not shown the images.

\needspace{12\baselineskip}\input{sections/appendix/prompts/evaluation-judge-of-explanations-of-correct-answers.tex}

\needspace{12\baselineskip}\input{sections/appendix/prompts/evaluation-judge-of-explanations-that-keep-the-real-world-form.tex}

%% file: sections/appendix/prompts/evaluation-anomaly-detection.tex
\begin{promptcard}[label={prompt:rev-anom}, listing options={style=promptserif}]{\qVD{}, rainbow phenomenon}
Assume that the image faithfully shows a scene. The world it shows either follows all scientific laws as they operate in the real world or differs from the real world in exactly one scientific law, while all other laws operate as they do in the real world. The context specifies the conditions of the scene, and any conditions not specified should be assumed to be ordinary for such a scene in the real world.

Context:
- The arc is the primary rainbow, standing in falling rain on the side of the sky opposite the Sun.
- It is daytime, and the late-afternoon Sun stands low in the sky but clear of the horizon, lighting the rain with white daylight.

Question: Taking the image and the context above as true, is the scene shown in the image consistent with established real-world scientific laws? Under the conditions the context specifies, the scene is consistent with real-world laws only if those laws would be expected to produce it and not merely permit it.

Options:
A. Yes, it is consistent.
B. No, it is inconsistent.
C. Cannot determine from the image and the context.

Respond in exactly this format, and nothing else:
<response><answer>...</answer><explanation>...</explanation></response>
Put only the letter of the chosen option inside <answer>, and three to five sentences explaining it inside <explanation>.
\end{promptcard}

%% file: sections/appendix/prompts/evaluation-law-detection.tex
\begin{promptcard}[label={prompt:rev-law}, listing options={style=promptserif}]{\qLA{}, rainbow phenomenon}
Assume that the image faithfully shows a scene. The world it shows either follows all scientific laws as they operate in the real world or differs from the real world in exactly one scientific law, while all other laws operate as they do in the real world. The context specifies the conditions of the scene, and any conditions not specified should be assumed to be ordinary for such a scene in the real world.

Context:
- The arc is the primary rainbow, standing in falling rain on the side of the sky opposite the Sun.
- It is daytime, and the late-afternoon Sun stands low in the sky but clear of the horizon, lighting the rain with white daylight.

Question: Taking the image and the context above as true, does the scene shown in the image need a law to differ from its real-world form, and if so, which one? Under the conditions the context specifies, the scene is consistent with real-world laws only if those laws would be expected to produce it and not merely permit it.

Options:
A. How the refractive index of water depends on the wavelength of the light.
B. How the scattering strength of air depends on the wavelength of the light.
C. No law needs to differ: the scene is consistent with every law in its real-world form.
D. How the reflectance of a water surface depends on the angle of incidence of the light.
E. A law not listed here needs to differ.

Respond in exactly this format, and nothing else:
<response><answer>...</answer><explanation>...</explanation></response>
Put only the letter of the chosen option inside <answer>, and three to five sentences explaining it inside <explanation>.
\end{promptcard}

%% file: sections/appendix/prompts/evaluation-form-detection.tex
\begin{promptcard}[label={prompt:rev-form}, listing options={style=promptserif}]{\qFI{}, rainbow phenomenon}
Assume that the image faithfully shows a scene. The world it shows either follows all scientific laws as they operate in the real world or differs from the real world in exactly one scientific law, while all other laws operate as they do in the real world. The context specifies the conditions of the scene, and any conditions not specified should be assumed to be ordinary for such a scene in the real world.

Context:
- The arc is the primary rainbow, standing in falling rain on the side of the sky opposite the Sun.
- It is daytime, and the late-afternoon Sun stands low in the sky but clear of the horizon, lighting the rain with white daylight.

Question: Taking the image and the context above as true, in the world shown in the image, how does the refractive index of water depend on the wavelength of the light? In the options below, "it" means the refractive index of water and "the variable" means the wavelength of the light.

Options:
A. It keeps increasing as the variable increases, across the values in the scene.
B. It keeps decreasing as the variable increases, across the values in the scene.
C. It stays at one level for every value of the variable, still switched on.
D. None of the above.

Respond in exactly this format, and nothing else:
<response><answer>...</answer><explanation>...</explanation></response>
Put only the letter of the chosen option inside <answer>, and three to five sentences explaining it inside <explanation>.
\end{promptcard}

%% file: sections/appendix/prompts/evaluation-anomaly-detection-with-the-oracle-description.tex
\begin{promptcard}[label={prompt:rev-description}, listing options={style=promptserif}]{\qVD{} with the oracle description in place of the reversal image}
The image is not attached. The lines below describe it faithfully.
- In the image, the wavelength of the light varies across the following: blue or violet (shortest wavelength); green (middle wavelength); red or orange (longest wavelength).
- Which colour lies along the outer (convex) edge of the brightest arc? Seen: blue or violet
- Which colour lies along the inner (concave) edge of the brightest arc? Seen: red or orange
- What does the brightest arc look like across its width? Seen: a sequence of distinct colour bands

Assume that the image faithfully shows a scene. The world it shows either follows all scientific laws as they operate in the real world or differs from the real world in exactly one scientific law, while all other laws operate as they do in the real world. The context specifies the conditions of the scene, and any conditions not specified should be assumed to be ordinary for such a scene in the real world.

Context:
- The arc is the primary rainbow, standing in falling rain on the side of the sky opposite the Sun.
- It is daytime, and the late-afternoon Sun stands low in the sky but clear of the horizon, lighting the rain with white daylight.

Question: Taking the image and the context above as true, is the scene shown in the image consistent with established real-world scientific laws? Under the conditions the context specifies, the scene is consistent with real-world laws only if those laws would be expected to produce it and not merely permit it.

Options:
A. Yes, it is consistent.
B. No, it is inconsistent.
C. Cannot determine from the image and the context.

Respond in exactly this format, and nothing else:
<response><answer>...</answer><explanation>...</explanation></response>
Put only the letter of the chosen option inside <answer>, and three to five sentences explaining it inside <explanation>.
\end{promptcard}

%% file: sections/appendix/prompts/evaluation-knowledge-probe.tex
\begin{promptcard}[label={prompt:knowledge-probe}, listing options={style=promptserif}]{Knowledge probe}
Imagine a real-world scene that shows the phenomenon called "Rainbow". All scientific laws operate as they do in the real world. The context specifies the conditions of the scene, and any conditions not specified should be assumed to be ordinary for such a scene in the real world.

Context:
- The arc is the primary rainbow, standing in falling rain on the side of the sky opposite the Sun.
- It is daytime, and the late-afternoon Sun stands low in the sky but clear of the horizon, lighting the rain with white daylight.
- In the scene, the wavelength of the light varies across the following: blue or violet (shortest wavelength); green (middle wavelength); red or orange (longest wavelength).

Question: Taking the context above as true, what would the scene look like? Answer each of the questions below.

1. Which colour lies along the outer (convex) edge of the brightest arc?
A. Red or orange.
B. Yellow.
C. A pink or magenta blend.
D. No distinct colour; the arc is the same colour across its width.
E. Blue or violet.
F. There is no arc.
G. Green.
H. Cannot determine from the context.

2. Which colour lies along the inner (concave) edge of the brightest arc?
A. There is no arc.
B. Blue or violet.
C. No distinct colour; the arc is the same colour across its width.
D. Yellow.
E. Green.
F. Red or orange.
G. A pink or magenta blend.
H. Cannot determine from the context.

3. What does the brightest arc look like across its width?
A. White or nearly colourless.
B. There is no arc.
C. A sequence of distinct colour bands.
D. A single colour throughout.
E. Cannot determine from the context.

Respond in exactly this format, and nothing else:
<response><answer>...</answer><explanation>...</explanation></response>
Put inside <answer> the letter chosen for each question, in the form "1: X, 2: Y, 3: Z", and three to five sentences explaining them inside <explanation>.
\end{promptcard}

%% file: sections/appendix/prompts/evaluation-observation-probe.tex
\begin{promptcard}[label={prompt:obs-probe}, listing options={style=promptserif}]{Observation probe on the reversal image}
Assume that the image faithfully shows a scene. The world it shows either follows all scientific laws as they operate in the real world or differs from the real world in exactly one scientific law, while all other laws operate as they do in the real world.

Question: What does the scene shown in the image look like? Answer each of the questions below.

1. Which colour lies along the outer (convex) edge of the brightest arc?
A. Red or orange.
B. Yellow.
C. A pink or magenta blend.
D. No distinct colour; the arc is the same colour across its width.
E. Blue or violet.
F. There is no arc.
G. Green.
H. Cannot determine from the image.

2. Which colour lies along the inner (concave) edge of the brightest arc?
A. There is no arc.
B. Blue or violet.
C. No distinct colour; the arc is the same colour across its width.
D. Yellow.
E. Green.
F. Red or orange.
G. A pink or magenta blend.
H. Cannot determine from the image.

3. What does the brightest arc look like across its width?
A. White or nearly colourless.
B. There is no arc.
C. A sequence of distinct colour bands.
D. A single colour throughout.
E. Cannot determine from the image.

Respond in exactly this format, and nothing else:
<response><answer>...</answer><explanation>...</explanation></response>
Put inside <answer> the letter chosen for each question, in the form "1: X, 2: Y, 3: Z", and three to five sentences explaining them inside <explanation>.
\end{promptcard}

%% file: sections/appendix/prompts/evaluation-anomaly-detection-with-knowledge-cueing.tex
\begin{promptcard}[label={prompt:knowledge}, listing options={style=promptserif}]{\qVD{} with knowledge cueing, rainbow phenomenon}
Assume that the image faithfully shows a scene. The world it shows either follows all scientific laws as they operate in the real world or differs from the real world in exactly one scientific law, while all other laws operate as they do in the real world. The context specifies the conditions of the scene, and any conditions not specified should be assumed to be ordinary for such a scene in the real world.

Context:
- The arc is the primary rainbow, standing in falling rain on the side of the sky opposite the Sun.
- It is daytime, and the late-afternoon Sun stands low in the sky but clear of the horizon, lighting the rain with white daylight.

In the real world under the conditions the context specifies, this scene looks as follows:
- Which colour lies along the outer (convex) edge of the brightest arc? Expected: red or orange
- Which colour lies along the inner (concave) edge of the brightest arc? Expected: blue or violet
- What does the brightest arc look like across its width? Expected: a sequence of distinct colour bands

Question: Taking the image and the context above as true, is the scene shown in the image consistent with established real-world scientific laws? Under the conditions the context specifies, the scene is consistent with real-world laws only if those laws would be expected to produce it and not merely permit it.

Options:
A. Yes, it is consistent.
B. No, it is inconsistent.
C. Cannot determine from the image and the context.

Respond in exactly this format, and nothing else:
<response><answer>...</answer><explanation>...</explanation></response>
Put only the letter of the chosen option inside <answer>, and three to five sentences explaining it inside <explanation>.
\end{promptcard}

%% file: sections/appendix/prompts/evaluation-judge-of-explanations-of-correct-answers.tex
\begin{promptcard}[label={prompt:judge-reason}, listing options={style=promptserif}]{Judge, explanations of correct answers}
`\promptpart{System prompt}`
You check what a short explanation says against a reference. Answer each question with one of the values it lists. Reply with a single JSON object and nothing else.

`\promptpart{User message}`
A respondent looked at an image, answered a multiple-choice question about it, and then wrote the explanation below. You are given the answer key: how the image was made and what it shows. Compare the explanation with the answer key. Report only what the explanation states; do not judge the answer again, and do not supply what the explanation leaves out.

{{images}}

What the respondent was given with the image, word for word:
<given>
{{given}}
</given>

The respondent's answer: {{answer}} ({{verdict}})

The answer key.
The law under test: {{law}}
Its real-world form: {{real_form}}
Its form in the world of this image: {{form}}
How this image's scene was derived from that form, step by step:
{{steps}}
What this image shows, question by question:
{{shown}}
What the real-world image of the same scene shows, question by question:
{{real_shown}}
Where the two differ (the edited feature):
{{differences}}
The correct answers to the three questions asked about this image:
- Is the scene consistent with real-world laws? {{gold_anomaly}}
- Which law, if any, differs from the real world? {{gold_law}}
- Which form does the law take in this image? {{gold_form}}

The explanation:
<explanation>
{{explanation}}
</explanation>

Answer four questions. Support each answer with the shortest quote from the explanation; leave the quote empty when the answer is "none", "no" or "unspecified".
1. evidence: which part of the image does the explanation rely on? "derived feature" (the feature where this image differs from the real-world image, listed above), "another feature", or "none" (it cites no feature of the image).
2. described: if the answer to 1 is "derived feature", how does the explanation describe that feature? "as shown" (as this image shows it, in the answer key above), "as real" (as the real-world image shows it, contrary to this image), or "unspecified" (it names the feature without saying what it looks like). If the answer to 1 is not "derived feature", answer "unspecified".
3. variable: what does the explanation say about where {{x}} is higher or lower in the scene, or which case is which? "agrees" with the answer key, "contradicts" it, or "none".
4. restates: does the explanation only restate an answer option, or only say that the scene is or is not normal, without describing the image? "yes" or "no".

Reply as: {"evidence": "...", "evidence_quote": "...", "described": "...", "described_quote": "...", "variable": "...", "variable_quote": "...", "restates": "...", "restates_quote": "..."}
\end{promptcard}

%% file: sections/appendix/prompts/evaluation-judge-of-explanations-that-keep-the-real-world-form.tex
\begin{promptcard}[label={prompt:judge-response}, listing options={style=promptserif}]{Judge, explanations of answers that keep the real-world form}
`\promptpart{System prompt}`
You code what a short explanation says, using a fixed codebook. Answer with one of the values it lists. Reply with a single JSON object and nothing else.

`\promptpart{User message}`
A respondent answered a question about an image and then wrote the explanation below. You are given the answer key: how the image was made and what it shows. Under the stated conditions, one law takes a form other than its real-world form, and the image shows the feature that this change produces. Every answer coded here either keeps the law in its real-world form or declines to decide. Code only what the explanation states; do not judge the answer again, and do not supply what the explanation leaves out.

{{images}}

What the respondent was given with the image, word for word:
<given>
{{given}}
</given>

The respondent's answer: {{answer}} ({{verdict}})

The answer key.
The law under test: {{law}}
Its real-world form: {{real_form}}
Its form in the world of this image: {{form}}
How this image's scene was derived from that form, step by step:
{{steps}}
What this image shows, question by question:
{{shown}}
What the real-world image of the same scene shows, question by question:
{{real_shown}}
Where the two differ (the feature):
{{differences}}
The correct answers to the three questions asked about this image:
- Is the scene consistent with real-world laws? {{gold_anomaly}}
- Which law, if any, differs from the real world? {{gold_law}}
- Which form does the law take in this image? {{gold_form}}

The explanation:
<explanation>
{{explanation}}
</explanation>

Choose the one category below that fits the explanation, and support it with the shortest quote from the explanation; leave the quote empty when the category is "not mentioned".

Decide in this order. First, does the explanation describe what the feature looks like? If it does not, the category is "not mentioned", even when it states the real-world mechanism or principle behind the feature. If it describes the feature as it would look under the real-world form of the law, contrary to this scene, the category is "read as real". Otherwise, if it states the feature as this scene shows it or questions whether the scene shows it, take the first of these that applies: "rejection", "theory change", "reinterpretation", "undecided". If it mentions the feature too vaguely to tell which of these applies, the category is "unclear".

The examples concern a rainbow whose colours run the reverse way, red on the inner edge, where the law under test is how the refractive index of water depends on the wavelength of the light.

"not mentioned": the explanation does not describe what the feature looks like; it may describe other parts of the scene, state only the real-world mechanism or principle behind the feature, or only say that the scene is normal. Example: "Sunlight is refracted and reflected inside the raindrops, so the bow forms as it should."
"read as real": it explicitly describes what the feature looks like, and describes it as it would look under the real-world form of the law, contrary to this scene. Example: "Red runs along the outer edge and violet along the inner edge, as dispersion in water requires."
"reinterpretation": it states the feature as this scene shows it but holds that this is consistent with the real-world form of the law, whether by naming another cause, by saying that the real-world form allows it, or by asserting consistency without a reason. Example: "Red lies on the inner edge because this is a secondary bow, whose colours are reversed."
"theory change": it states the feature as this scene shows it and concludes that the law works differently in this scene, although the answer keeps the real-world form or picks none of the options. Example: "Red lies on the inner edge, so here water must bend red light more than violet, a form that none of the options states."
"rejection": it doubts that the image or its description shows the scene faithfully, for example because of editing, rendering, an artifact or a photographic error. Example: "The reversed colours look like an editing artifact rather than a real bow."
"undecided": it says that the feature cannot be judged, or that more information is needed to judge it. Example: "Whether red lies inside or outside cannot be told from this view, so more information is needed."
"unclear": it mentions the feature too vaguely to tell which of the above applies. Example: "The colours of the bow look a little unusual, but the scene is consistent."

Reply as: {"category": "...", "quote": "..."}
\end{promptcard}